\documentclass{article}
\usepackage{ijcai27}

\usepackage{times}
\usepackage{soul}
\usepackage{url}
\usepackage[hidelinks]{hyperref}
\usepackage[utf8]{inputenc}
\usepackage[small]{caption}
\usepackage{graphicx}
\usepackage{amsmath}
\usepackage{amsthm}
\usepackage{booktabs}
\usepackage{algorithm}
\usepackage{algorithmic}
\usepackage{amssymb}
\usepackage{mathtools}
\usepackage{bm}
\usepackage{array}
\usepackage{multirow}
\usepackage{xcolor}
\usepackage{tikz}
\usetikzlibrary{positioning, arrows.meta, shapes.geometric, fit, backgrounds, calc}
\usepackage{listings}
\definecolor{kuncodebg}{gray}{0.85}
\definecolor{kuncodekw}{rgb}{0.10,0.30,0.65}
\definecolor{kuncodestr}{rgb}{0.55,0.20,0.20}
\definecolor{kuncodecmt}{rgb}{0.35,0.55,0.35}
\definecolor{kuncodenum}{rgb}{0.40,0.40,0.40}
\lstdefinestyle{kunpython}{%
  language=Python,
  backgroundcolor=\color{kuncodebg},
  basicstyle=\ttfamily\fontsize{7.4}{9}\selectfont,
  keywordstyle=\color{kuncodekw}\bfseries,
  stringstyle=\color{kuncodestr},
  commentstyle=\color{kuncodecmt}\itshape,
  numberstyle=\tiny\color{kuncodenum},
  showstringspaces=false,
  breaklines=true,
  columns=fullflexible,
  keepspaces=true,
  frame=single,
  framerule=0pt,
  framesep=4pt,
  rulecolor=\color{kuncodebg},
  xleftmargin=4pt,
  xrightmargin=4pt,
  aboveskip=6pt,
  belowskip=4pt,
}

\newcommand{\algorule}[1]{\par\noindent\rule{\linewidth}{#1}\par}
\newenvironment{algobox}[3][\footnotesize]{%
  \par\vspace{2pt}\algorule{0.8pt}\vspace{1pt}%
  \captionof{algorithm}{#2}\label{#3}%
  \vspace{1pt}\algorule{0.4pt}\vspace{2pt}#1
}{%
  \vspace{1pt}\algorule{0.8pt}\vspace{2pt}\par
}
\newenvironment{lstbox}[2]{%
  \par\vspace{2pt}\algorule{0.8pt}\vspace{1pt}%
  \captionof{lstlisting}{#1}\label{#2}%
  \vspace{1pt}\algorule{0.4pt}%
}{%
  \algorule{0.8pt}\vspace{2pt}\par
}
\graphicspath{{figures/}}

\newcolumntype{P}{>{\raggedright\arraybackslash}p{3.8em}}
\newcolumntype{Q}{>{\raggedright\arraybackslash}p{4.95em}}
\newcommand{\twoline}[2]{\begin{tabular}[t]{@{}l@{}}#1\\#2\end{tabular}}
\newcommand{\msd}[2]{#1{\fontsize{5pt}{6pt}\selectfont\textcolor{gray}{$\pm$#2}}}

\newtheorem{theorem}{Theorem}
\newtheorem{corollary}{Corollary}

\newcommand{\KUN}{\textsc{Kun}}
\newcommand{\KUNv}{\textsc{Kun-v2}}
\newcommand{\R}{\mathbb{R}}
\newcommand{\Ndim}{N}
\newcommand{\tensorseq}{\bm{\mathcal{X}}}

\newcommand{\apxsec}[1]{Appendix~\ref{#1}}

\InputIfFileExists{ot1ptm.fd}{}{}
\DeclareFontShape{OT1}{ptm}{m}{scit}{<->ssub*ptm/m/sc}{}

\usepackage{subcaption}
\usepackage{placeins}

\newcommand{\citep}[1]{\cite{#1}}
\newcommand{\citet}[1]{\citeauthor{#1}~\shortcite{#1}}

\title{From 1D to 4D: A Unified Sequence Prediction Framework with the \KUNv{} Architecture}

\author{
Jiang	You $^1$ \and
Xiaotang	Sun $^2$ \and
Wenqing	Zhang $^2$ \and
Arben	Cela$^1$ \\
\affiliations
$^1$ESIEE Paris\\
$^2$PSL University\\
\emails
\{jiang.you, arben.cela\}@esiee.fr,
\{xiaotang.sun, wenqing.zhang\}@dauphine.eu
}

\begin{document}

\maketitle
\pagestyle{plain}

\begin{abstract}
Sequence completion, predicting the hidden part of a sequence from its visible part, underlies many temporal tasks.
General-purpose time-series models are hard to extend to higher dimensionalities, and neural operators such as FNO and U-NO extend only at a comparatively high cost.
We propose \KUNv{}, an encoder--decoder framework for inputs with any number of temporal and spatial dimensions.
It splits each axis into balanced chunks and uses a \emph{spec language} to set the order and grouping in which the chunks are reduced.
Its time complexity is linear in the number of elements $E$ for every valid spec.
On masked-half completion over $22$ datasets at $\Ndim = 1 \ldots 5$ against eleven learned baselines, \KUNv{} is in the top three on $19$ of the $22$.
On synthetic data its measured GPU time grows as $O(E)$, below the $O(E \log E)$ of FNO and U-NO.
\end{abstract}

\section{Introduction}\label{sec:intro}
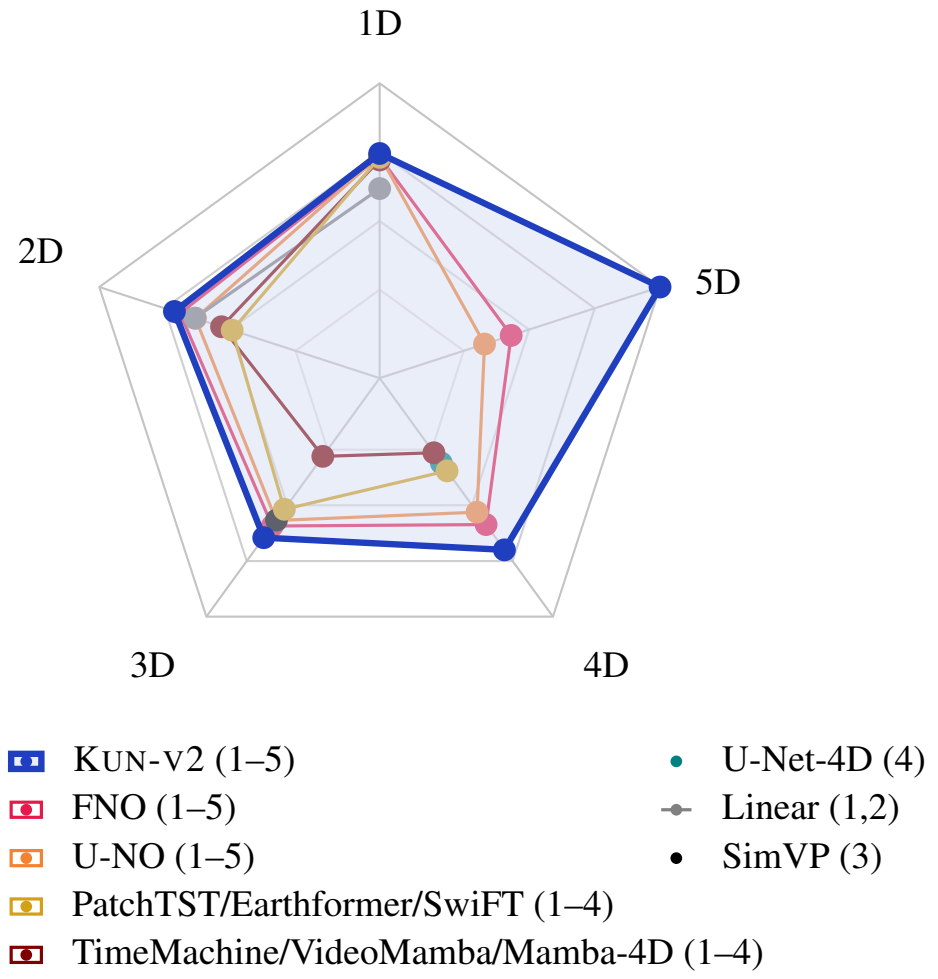
\begin{figure}[t]
\centering
\definecolor{posKUN}{HTML}{1F3FBF}
\definecolor{posFNO}{HTML}{E6194B}
\definecolor{posUNO}{HTML}{F58231}
\definecolor{posSwinext}{HTML}{D4A017}
\definecolor{posMambaext}{HTML}{800000}
\definecolor{posnnUNet}{HTML}{008080}
\definecolor{posLinear}{HTML}{808080}
\definecolor{posSimVP}{HTML}{000000}
{%
\begin{tikzpicture}[scale=1.95, font=\fontsize{7}{8.4}\selectfont]
  \foreach \r/\g in {0.300/gray!22, 0.533/gray!30, 0.767/gray!38, 1.000/gray!46}{
    \draw[\g] (90:\r) -- (162:\r) -- (234:\r) -- (306:\r) -- (18:\r) -- cycle;
  }
  \foreach \a in {90, 162, 234, 306, 18}{
    \draw[gray!46] (0,0) -- (\a:1.0);
  }

  \node[anchor=south,      font=\fontsize{7}{8.4}\selectfont] at (90:1.10)  {1D};
  \node[anchor=south east, font=\fontsize{7}{8.4}\selectfont] at (162:1.06) {2D};
  \node[anchor=north east, font=\fontsize{7}{8.4}\selectfont] at (234:1.07) {3D};
  \node[anchor=north west, font=\fontsize{7}{8.4}\selectfont] at (306:1.07) {4D};
  \node[anchor=west,       font=\fontsize{7}{8.4}\selectfont] at (18:1.06)  {5D};

  \draw[posFNO, semithick] (90:0.750) -- (162:0.712) -- (234:0.620) -- (306:0.614) -- (18:0.469) -- cycle;
  \fill[posFNO] (90:0.750) circle (1.1pt);
  \fill[posFNO] (162:0.712) circle (1.1pt);
  \fill[posFNO] (234:0.620) circle (1.1pt);
  \fill[posFNO] (306:0.614) circle (1.1pt);
  \fill[posFNO] (18:0.469) circle (1.1pt);
  \draw[posUNO, semithick] (90:0.755) -- (162:0.657) -- (234:0.597) -- (306:0.562) -- (18:0.374) -- cycle;
  \fill[posUNO] (90:0.755) circle (1.1pt);
  \fill[posUNO] (162:0.657) circle (1.1pt);
  \fill[posUNO] (234:0.597) circle (1.1pt);
  \fill[posUNO] (306:0.562) circle (1.1pt);
  \fill[posUNO] (18:0.374) circle (1.1pt);
  \draw[posLinear, semithick] (90:0.643) -- (162:0.659);
  \fill[posLinear] (90:0.643) circle (1.1pt);
  \fill[posLinear] (162:0.659) circle (1.1pt);
  \fill[posSimVP] (234:0.596) circle (1.1pt);
  \fill[posnnUNet] (306:0.356) circle (1.1pt);
  \draw[posMambaext, semithick] (90:0.740) -- (162:0.564) -- (234:0.328) -- (306:0.313);
  \fill[posMambaext] (90:0.740) circle (1.1pt);
  \fill[posMambaext] (162:0.564) circle (1.1pt);
  \fill[posMambaext] (234:0.328) circle (1.1pt);
  \fill[posMambaext] (306:0.313) circle (1.1pt);
  \draw[posSwinext, semithick] (90:0.749) -- (162:0.526) -- (234:0.550) -- (306:0.389);
  \fill[posSwinext] (90:0.749) circle (1.1pt);
  \fill[posSwinext] (162:0.526) circle (1.1pt);
  \fill[posSwinext] (234:0.550) circle (1.1pt);
  \fill[posSwinext] (306:0.389) circle (1.1pt);
  \fill[posKUN!20, opacity=0.45] (90:0.762) -- (162:0.732) -- (234:0.669) -- (306:0.720) -- (18:1.000) -- cycle;
  \draw[posKUN, very thick] (90:0.762) -- (162:0.732) -- (234:0.669) -- (306:0.720) -- (18:1.000) -- cycle;
  \fill[posKUN] (90:0.762) circle (1.1pt);
  \fill[posKUN] (162:0.732) circle (1.1pt);
  \fill[posKUN] (234:0.669) circle (1.1pt);
  \fill[posKUN] (306:0.720) circle (1.1pt);
  \fill[posKUN] (18:1.000) circle (1.1pt);

  \begin{scope}[shift={(-1.25,-1.30)}, scale=0.5128, font=\fontsize{7}{8.4}\selectfont]
    \def\rs{0.32}
    \def\ytop{0.00}
    \def\cw{1.72}
    \def\sx{0.00}
    \def\sw{0.20}
    \def\tx{0.28}
    \fill[posKUN!20, opacity=0.45] (0.00+\sx, \ytop-0*\rs-0.05) rectangle (0.00+\sw, \ytop-0*\rs+0.05);
    \draw[posKUN, very thick] (0.00+\sx, \ytop-0*\rs-0.05) rectangle (0.00+\sw, \ytop-0*\rs+0.05);
    \fill[posKUN] (0.00+0.5*\sx+0.5*\sw, \ytop-0*\rs) circle (1.1pt);
    \node[anchor=west] at (0.00+\tx, \ytop-0*\rs) {\KUNv{} (1--5)};
    \draw[posFNO, semithick] (0.00+\sx, \ytop-1*\rs-0.05) rectangle (0.00+\sw, \ytop-1*\rs+0.05);
    \fill[posFNO] (0.00+0.5*\sx+0.5*\sw, \ytop-1*\rs) circle (1.1pt);
    \node[anchor=west] at (0.00+\tx, \ytop-1*\rs) {FNO (1--5)};
    \draw[posUNO, semithick] (0.00+\sx, \ytop-2*\rs-0.05) rectangle (0.00+\sw, \ytop-2*\rs+0.05);
    \fill[posUNO] (0.00+0.5*\sx+0.5*\sw, \ytop-2*\rs) circle (1.1pt);
    \node[anchor=west] at (0.00+\tx, \ytop-2*\rs) {U-NO (1--5)};
    \draw[posSwinext, semithick] (0.00+\sx, \ytop-3*\rs-0.05) rectangle (0.00+\sw, \ytop-3*\rs+0.05);
    \fill[posSwinext] (0.00+0.5*\sx+0.5*\sw, \ytop-3*\rs) circle (1.1pt);
    \node[anchor=west] at (0.00+\tx, \ytop-3*\rs) {PatchTST/Earthformer/SwiFT (1--4)};
    \draw[posMambaext, semithick] (0.00+\sx, \ytop-4*\rs-0.05) rectangle (0.00+\sw, \ytop-4*\rs+0.05);
    \fill[posMambaext] (0.00+0.5*\sx+0.5*\sw, \ytop-4*\rs) circle (1.1pt);
    \node[anchor=west] at (0.00+\tx, \ytop-4*\rs) {TimeMachine/VideoMamba/Mamba-4D (1--4)};
    \fill[posnnUNet] (4.30+0.5*\sx+0.5*\sw, \ytop-0*\rs) circle (1.1pt);
    \node[anchor=west] at (4.30+\tx, \ytop-0*\rs) {U-Net-4D (4)};
    \draw[posLinear, semithick] (4.30+\sx, \ytop-1*\rs) -- (4.30+\sw, \ytop-1*\rs);
    \fill[posLinear] (4.30+0.5*\sx+0.5*\sw, \ytop-1*\rs) circle (1.1pt);
    \node[anchor=west] at (4.30+\tx, \ytop-1*\rs) {Linear (1,2)};
    \fill[posSimVP] (4.30+0.5*\sx+0.5*\sw, \ytop-2*\rs) circle (1.1pt);
    \node[anchor=west] at (4.30+\tx, \ytop-2*\rs) {SimVP (3)};
  \end{scope}
\end{tikzpicture}}
\caption{Radar of accuracy and coverage of \KUNv{} against the eleven learned baselines
of Table~\ref{tab:bench_main}. Each axis is one rank $\Ndim$. A vertex is the geometric mean of a model's test masked MSE over the datasets of that rank,
on one logarithmic scale for the five axes. Rings from the inside out: MSE $1$, $0.1$, $0.01$ and $0.001$, which also stands for any lower value.
In parentheses: the ranks a model covers.
An entry joined by a slash is one series for models with disjoint ranks.}

\label{fig:positioning}
\end{figure}

\begin{figure*}[!t]
    \centering
    \begin{tikzpicture}[
        font=\small,
        node distance=2.5mm and 3mm,
        every node/.style={align=center},
        block/.style={draw, rounded corners=2pt, minimum height=7mm, minimum width=10mm, inner sep=1.5pt, font=\small},
        enc/.style ={block, fill=blue!7},
        dec/.style ={block, fill=orange!10},
        op/.style  ={block, fill=gray!10, font=\scriptsize\itshape, minimum width=9mm},
        io/.style  ={block, fill=green!8, minimum width=11mm},
        latent/.style={block, fill=violet!12, minimum width=9mm, minimum height=14mm},
        flow/.style={-{Latex[length=1.8mm]}, semithick},
        skip/.style={-{Latex[length=1.6mm]}, dashed, gray!70!black, semithick},
        ]
        \node[io]                 (X)  {$\bm{\mathcal{X}}$};
        \node[op,  right=of X]    (R)  {$\mathcal{R}$};
        \node[op,  right=of R]    (P)  {$\Pi_\sigma$};
        \node[enc, right=of P]    (E1) {$K_1^\text{enc}$};
        \node[enc, right=of E1]   (E2) {$K_2^\text{enc}$};
        \node[enc, right=of E2]   (Ed) {$\cdots$};
        \node[enc, right=of Ed]   (EM) {{$K_G^\text{enc}$}};
        \node[latent, right=of EM] (Z) {$\bm{z}$};

        \node[io,  below=10mm of X]  (Xh) {$\hat{\bm{\mathcal{X}}}$};
        \node[op,  below=10mm of R]  (Ri) {$\mathcal{R}^{-1}$};
        \node[op,  below=10mm of P]  (Pi) {$\Pi_\sigma^{-1}$};
        \node[dec, below=10mm of E1] (D1) {$K_G^\text{dec}$};
        \node[dec, below=10mm of E2] (D2) {$K_{G-1}^\text{dec}$};
        \node[dec, below=10mm of Ed] (Dd) {$\cdots$};
        \node[dec, below=10mm of EM] (DM) {{$K_1^\text{dec}$}};

        \draw[flow] (X)--(R); \draw[flow] (R)--(P); \draw[flow] (P)--(E1);
        \draw[flow] (E1)--(E2); \draw[flow] (E2)--(Ed); \draw[flow] (Ed)--(EM);
        \draw[flow] (EM)--(Z);
        \draw[flow] (Z.south) |- (DM.east);
        \draw[flow] (DM)--(Dd); \draw[flow] (Dd)--(D2); \draw[flow] (D2)--(D1);
        \draw[flow] (D1)--(Pi); \draw[flow] (Pi)--(Ri); \draw[flow] (Ri)--(Xh);

        \draw[skip] (E1.south) -- node[right, font=\scriptsize, gray!60!black, inner sep=1pt]{skip} (D1.north);
        \draw[skip] (E2.south) -- (D2.north);
        \draw[skip] (EM.south) -- (DM.north);

        \node[font=\scriptsize\itshape, blue!50!black,   left=1mm of X]  {encoder};
        \node[font=\scriptsize\itshape, orange!60!black, left=1mm of Xh] {decoder};

    \end{tikzpicture}
    \caption{\KUNv{} pipeline. Top row, the encoder: the input $\bm{\mathcal{X}}$ is auto-factorized ($\mathcal{R}$), its chunk axes are permuted by $\Pi_\sigma$, and the layers $K_1^\text{enc},\ldots,K_G^\text{enc}$ reduce one group $g_t$ each, down to the latent $\bm{z}$. Bottom row, the decoder: the steps $K_1^\text{dec},\ldots,K_G^\text{dec}$ run right to left and are followed by $\Pi_\sigma^{-1}$ and $\mathcal{R}^{-1}$. Vertical dashed arrows: UNet skip connections from $K_t^\text{enc}$ to $K_{G-t+1}^\text{dec}$.}
    
    \label{fig:kunv2_block}
\end{figure*}
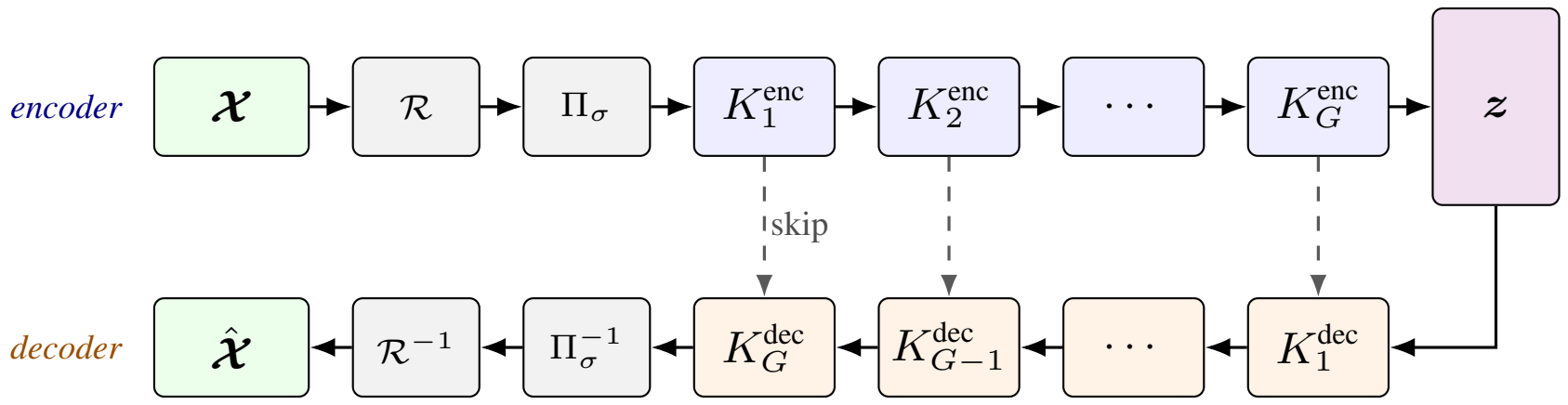

Sequence models are the backbone of time-series forecasting~\cite{patchtst_nie2023} and video prediction~\cite{predrnn_wang2017}, and neural operators serve physical simulation~\cite{fno_li2021}.
Among sequence tasks, completion, i.e.\ predicting the hidden part of a sequence from its visible part, can be regarded as a foundational one for many temporal tasks~\cite{units_gao2024,moment_goswami2024}.
Recent general-purpose time-series models accordingly treat several of these tasks within a single framework, through a shared backbone~\cite{timesnet_wu2023,gpt4ts_zhou2023,units_gao2024} or through pre-training on masked reconstruction~\cite{moment_goswami2024}.

These unified models, however, remain tied to one input dimensionality.
A sensor stream has one axis, a multivariate series two, a video three and a sequence of volumes or voxelized point clouds four, and each step up has so far required a new tokenization scheme, a new positional encoding and a new mixing primitive.
Neural operators such as FNO~\cite{fno_li2021} and U-NO~\cite{uno_rahman2023} do extend to inputs of any dimensionality, but their cost is comparatively high, $O(E \log E)$ in time for $E$ input elements, and their mixing scheme is fixed, so the order in which the model processes subspaces of the axes cannot be edited.

We treat per-dimensionality redesign as an avoidable implementation cost.
The core operation is dimensionality-agnostic: decompose a high-dimensional tensor into chunks, mix within and across chunks, and reconstruct the tensor.
We instantiate this view as \KUNv{}, a follow-up to Kernel-U-Net~\cite{kernel_unet_you2024}, the single-axis time-series member of the \KUN{} family.
\KUNv{} has three components: an auto-factorization that splits each temporal and spatial axis into balanced chunks, a compact \emph{spec language} that declares the order and grouping in which the chunks are reduced, and a UNet-style symmetric decoder with skip connections.
Inside each chunk the mixing primitive is a lightweight kernel. This kernel is a replaceable slot, and exchanging the linear kernel for an MLP adds nonlinearity under the same spec and the same cost bound.
Our contributions are as follows.
\begin{itemize}
    \item A spec language that, together with the auto-factorization, turns the order and grouping in which the subspaces of a high-dimensional input are processed into a user-set string, so that one architecture serves univariate and multivariate time series, 3D and 4D sequences and higher-dimensional inputs without redesign.
    \item A complexity analysis showing that a \KUNv{} module costs $O(E)$ for every valid spec and for both kernels, with a proof that the reshapes and permutations induced by the spec are invertible end to end.
    \item An empirical study of one codebase on a single task, masked-half completion, across $22$ datasets at $\Ndim = 1 \ldots 5$ against sixteen learned baselines. Against the eleven baselines, \KUNv{} is in the top three on $19$ of the $22$. Its measured GPU time grows as $O(E)$ up to $\Ndim = 8$ while that of FNO and U-NO grows as $O(E \log E)$. 
\end{itemize}

The appendices follow the references.

\section{Related Work}\label{sec:relwork}

\textbf{Specialized sequential models.}
At rank $1$ and $2$, the time-series models work on univariate or multivariate series. The unified models TimesNet~\cite{timesnet_wu2023}, GPT4TS~\cite{gpt4ts_zhou2023}, UniTS~\cite{units_gao2024} and MOMENT~\cite{moment_goswami2024} cover several tasks, and PatchTST~\cite{patchtst_nie2023}, NLinear~\cite{nlinear_zeng2023}, Kernel-U-Net~\cite{kernel_unet_you2024} and TimeMachine~\cite{timemachine_ahamed2024} target forecasting.
At rank $3$, the video predictors ConvLSTM~\cite{convlstm_shi2015}, PredRNN~\cite{predrnn_wang2017}, SimVP~\cite{simvp_gao2022}, Earthformer~\cite{earthformer_gao2022} and VideoMamba~\cite{videomamba_li2024} take a $(T, H, W)$ input.
At rank $4$, SwiFT~\cite{swift_kim2023} and Mamba-4D~\cite{mamba4d_liu2024} process sequences of volumes, and a U-Net~\cite{unet_ronneberger2015,nnunet_isensee2021} needs a separate build per rank.
Each of these models is thus designed for one rank or two, and moving to another rank requires a new architecture.

\textbf{Neural operators.}
Neural operators learn maps between function spaces and apply at any rank.
DeepONet~\cite{deeponet_lu2021} reads the whole field in its branch net, and FNO~\cite{fno_li2021} and U-NO~\cite{uno_rahman2023} parameterize the operator in the Fourier domain at $O(E \log E)$ per layer.
None of them exposes control over which axes a layer acts on or in what order.

\textbf{Structured maps.}
Tensor decompositions~\cite{kolda_tensor2009} factorize a tensor along its axes but fix the factor structure and fit it to one data tensor, and MLP-Mixer~\cite{mlp_mixer_tolstikhin2021} mixes the patches and channels of the fixed layout of an image. While a dense linear map costs $O(E^2)$ and runs out of memory on four of our datasets, \KUNv{} allows it to be structured as a linear U-Net and keeps its cost at $O(E)$. Compared with Kernel-U-Net~\cite{kernel_unet_you2024}, \KUNv{} extends easily to N-dimension data and allows the spec language to warp axis and keep the complexity linear. \apxsec{sec:related} gives the extended survey.

\section{The \KUNv{} Framework}\label{sec:method}

\subsection{Notation and Overview}\label{sec:prelim}\label{sec:overview}
We write $\tensorseq \in \R^{B \times D_1 \times \cdots \times D_\Ndim \times C}$ for an input batch with $B$ samples, $\Ndim$ temporal and spatial axes of sizes $D_1, \dots, D_\Ndim$, and $C$ feature channels, and $E \mathrel{:=} \prod_{i=1}^{\Ndim} D_i$ for the number of elements of one sample.
A \KUNv{} model is a symmetric encoder--decoder (Fig.~\ref{fig:kunv2_block}).
The encoder progressively reduces every temporal and spatial axis to size $1$ and produces a latent tensor $\bm{z} \in \R^{B \times 1 \times \cdots \times 1 \times C_z}$, and the decoder expands $\bm{z}$ back to the input shape, with UNet-style skip connections from the encoder.
The batch axis is left unchanged, and the channel axis is mixed inside each kernel call but is never split into chunks.
Since input and output share one shape, moving to another $\Ndim$ changes only the input shape, the spec string and the chunk multiplicities.

\subsection{Auto-Factorization}\label{sec:autofact}
Each axis $i$ is factorized into $m_i$ \emph{chunk factors} with $D_i = c_{i,1} \cdots c_{i,m_i}$, where the \emph{chunk multiplicities} $\bm{m} = (m_1, \dots, m_\Ndim)$ are a hyperparameter and $M = \sum_i m_i$.
The factors are as balanced as the integers permit:
\begin{equation}\label{eq:autofact}
\{c_{i,j}\}_{j=1}^{m_i} \;=\; \arg\min_{\substack{\xi_j \in \mathbb{Z}_{>0} \\ \prod_{j} \xi_j = D_i}} \;\mathrm{std}\bigl(\{\xi_j\}_{j=1}^{m_i}\bigr),
\end{equation}
where $\mathrm{std}$ is the standard deviation of the factor tuple.
For example, $D_i = 64$ with $m_i = 3$ yields $(4,4,4)$.
Balanced factors keep the chunk sizes comparable across reductions.

\subsection{The Spec Language}\label{sec:spec}
\begin{figure*}[t]
\input{algorithms/alg_spec_parse}
\hfill
\input{algorithms/alg_1d_to_nd_unfold}
\end{figure*}

A \emph{spec string} $\sigma$ declares the order and grouping in which the chunks $\{c_{i,j}\}$ are consumed.
Each axis is named by a lowercase letter.
A bare letter consumes one chunk of its axis, a bracket consumes one chunk from each of its axes jointly, and a trailing digit repeats the preceding token.
With the axes \texttt{h}, \texttt{w} and \texttt{l}, the spec \texttt{hhhwwwlll} reduces all of \texttt{h}, then all of \texttt{w}, then all of \texttt{l}, the spec \texttt{h2w2hwl3} expands to \texttt{hhwwhwlll}, and \texttt{[hw][hw][hw]lll} applies three joint spatial reductions before three along \texttt{l}.
The parser (Algorithm~\ref{alg:spec_parse}) returns an ordered list $\bm{g} = (g_1, \dots, g_G)$ of $G$ non-empty groups of axis letters.
A spec is valid if every axis letter occurs exactly $m_i$ times, so that $\sum_{t}|g_t| = M$, and $\mathcal{S}_M$ denotes the set of valid specs.
\apxsec{app:spec} gives the full grammar.

\subsection{Encoder and Decoder}\label{sec:encdec}\label{sec:perm}
\begin{figure*}[t]
\begin{minipage}[t]{0.48\linewidth}
\begin{algobox}{\KUNv{} forward pass}{alg:kunv2_forward}
\begin{algorithmic}[1]
\REQUIRE Input $\tensorseq \in \R^{B \times D_1 \times \cdots \times D_\Ndim \times C}$; chunk multiplicities $\bm{m}$; spec string $\sigma$; kernel choice $\kappa$; latent dim $C_z$; hidden schedule $\{d_t\}$; UNet skip flag.
\STATE $\{c_{i,j}\} \gets \textsc{AutoFactorize}(D_i, m_i)$ for $i=1,\dots,\Ndim$ \hfill\COMMENT{Eq.~\ref{eq:autofact}}
\STATE $\bm{g} \gets \textsc{ParseSpec}(\sigma)$ \hfill\COMMENT{Alg.~\ref{alg:spec_parse}}
\STATE $\bm{U}_\text{enc}^{(0)} \gets \textsc{ReshapeAndPermute}(\tensorseq, \{c_{i,j}\}, \bm{g})$ \hfill\COMMENT{Alg.~\ref{alg:reshape}}
\STATE \textbf{Encoder:}
\FOR{{$t = 1, \dots, G$}}
    \STATE $\bm{U}_\text{enc}^{(t)} \gets \mathrm{KernelWrapper}(K_t^\text{enc})\big(\bm{U}_\text{enc}^{(t-1)}\big)$ \hfill\COMMENT{$\bm{q}^\text{in}_t \to (1,\dots,1)$}
    \STATE \textbf{if} skip \textbf{then} cache $\bm{Q}^{(t)} \gets \bm{U}_\text{enc}^{(t-1)}$
\ENDFOR
\STATE {$\bm{z} \gets \bm{U}_\text{enc}^{(G)} \in \R^{B \times 1 \times \cdots \times 1 \times C_z}$}
\STATE \textbf{Decoder:}
\STATE {$\bm{U}_\text{dec}^{(0)} \gets \bm{z}$}
\FOR{{$t = 1, \dots, G$}}
    \STATE $\bm{U}_\text{dec}^{(t)} \gets \mathrm{KernelWrapper}(K_t^\text{dec})\big(\bm{U}_\text{dec}^{(t-1)}\big)$ \hfill\COMMENT{expands $g_{G-t+1}$}
    \STATE \textbf{if} skip \textbf{then} $\bm{U}_\text{dec}^{(t)} \mathrel{+}= \bm{Q}^{(G-t+1)}$
\ENDFOR
\STATE $\hat{\tensorseq} \gets \textsc{InversePermuteAndReshape}(\bm{U}_\text{dec}^{(G)})$
\RETURN $\hat{\tensorseq} \in \R^{B \times D_1 \times \cdots \times D_\Ndim \times C}$
\end{algorithmic}
\end{algobox}
\end{minipage}
\hfill
\begin{minipage}[t]{0.48\linewidth}
\begin{lstbox}{A complete \KUNv{} call site at $\Ndim = 3$, on a $(B, L, H, W, C) = (32, 64, 8, 8, 1)$ tensor.}{lst:kun3d}
\begin{lstlisting}[style=kunpython]
import torch
from kun_lib_v2 import build_model

# (B, L, H, W, C): time first, then 2 spatial
model = build_model(
    input_shape=(64, 8, 8),
    shape_name="LHW",
    latent_shape=(1, 1, 1),
    chunk_multiples=(3, 3, 3),
    chunk_names="[hw][hw][hw]lll",
    input_dim=1,
    latent_dim=64,
    hidden_dim=64,
    kernel="linear",
    unet_skip=True,
    res_block_sizes=1,
)
y3 = model(torch.randn(32, 64, 8, 8, 1))
# y3.shape == (32, 64, 8, 8, 1)
\end{lstlisting}
\end{lstbox}
\end{minipage}
\end{figure*}

The spec induces a permutation $\Pi_\sigma$ of the $M$ chunk axes, which is applied once after the auto-factorized reshape $\mathcal{R}$ at the encoder input and inverted at the decoder output (Algorithm~\ref{alg:reshape}).
Both are pure reshapes and axis permutations, add no arithmetic and are exact inverses of the steps that undo them (Theorem~\ref{thm:permutation}).
The encoder is then a chain of $G$ layers, one per group.
Layer $t$ applies a kernel module $K_t^\text{enc}$ to non-overlapping chunks of scalar size $q_t = \prod_{j=1}^{|g_t|} c_{g_t(j)}$, where $g_t(j)$ is the axis and chunk position of the $j$-th slot of $g_t$, and reduces the axes of $g_t$ to size $1$:
\begin{equation}
\bm{U}_\text{enc}^{(t)} = K_t^\text{enc}\bigl(\bm{U}_\text{enc}^{(t-1)}\bigr), \qquad d_{t-1} \to d_t,
\end{equation}
while the channel width follows the schedule $C = d_0 \to d_1 \to \cdots \to d_G = C_z$, with $d_1 = \cdots = d_{G-1} = d_{\mathrm{hid}}$.
The element count entering layer $t+1$ is
\begin{equation}\label{eq:V_t}
N_t \;=\; \frac{E}{\prod_{t' \leq t} q_{t'}}, \qquad N_0 = E,
\end{equation}
so $N_t \leq N_{t-1}/2$ whenever every group consumes a nontrivial chunk ($q_t \geq 2$).
The decoder mirrors the encoder: step $t = 1, \dots, G$, with kernel $K_t^\text{dec}$, expands the axes consumed by group $g_{G-t+1}$.
The input of encoder layer $t$ is cached as $\bm{Q}^{(t)} = \bm{U}_\text{enc}^{(t-1)}$ and added to the output of the decoder step that expands the same group, $\bm{U}_\text{dec}^{(G-t+1)} \mathrel{+}= \bm{Q}^{(t)}$.
Algorithm~\ref{alg:kunv2_forward} gives the full forward pass.

A kernel flattens a chunk of shape $(\bm{q}^\text{in}, d^\text{in})$ and maps it to $(\bm{q}^\text{out}, d^\text{out})$.
We use two kernels, a \emph{linear kernel} and an \emph{MLP kernel} with one ReLU interior layer of fixed width.
One encoder--decoder forms a \KUNv{} \emph{block}. Its output has the shape of its input, so blocks are stacked with an identity shortcut, as in ResNet~\cite{resnet_he2016}.

Listing~\ref{lst:kun3d} gives a complete 3D call site, on a $(B, L, H, W, C) = (32, 64, 8, 8, 1)$ tensor. There $\bm m = (3,3,3)$ splits each axis into three chunks ($64 \to 4{\cdot}4{\cdot}4$, $8 \to 2{\cdot}2{\cdot}2$), which are consumed in the order the spec declares.
Four arguments carry the construction of Sections~\ref{sec:autofact} and~\ref{sec:spec}: \texttt{input\_shape} is the shape $(D_1, \dots, D_\Ndim)$ of the temporal and spatial axes, \texttt{shape\_name} gives those axes the letters the spec refers to, \texttt{chunk\_multiples} is $\bm m$, and \texttt{chunk\_names} is the spec string.
The remaining arguments set capacity: the channel dims $C$ (\texttt{input\_dim}) and $C_z$ (\texttt{latent\_dim}), the per-layer schedule $\{d_t\}$, here $d_1 = \cdots = d_{G-1} = d_{\mathrm{hid}}$ (\texttt{hidden\_dim}), the kernel and the skip flag. Retargeting to another rank therefore changes only the first four.

\section{Theoretical Properties}\label{sec:theory}

Two theorems and a corollary license the spec as a pure architectural hyperparameter.
At a fixed side length $E$ grows geometrically with $\Ndim$, so a schedule whose cost grew faster than $E$ would become the bottleneck exactly at the ranks this paper targets.
Each statement is followed by its proof, and \apxsec{app:proofs} gives the same proofs step by step.

\begin{table*}[!t]
  \centering
  \setlength{\tabcolsep}{2.0pt}
  \fontsize{8pt}{9.5pt}\selectfont %
  \renewcommand{\msd}[2]{#1{\fontsize{6pt}{7pt}\selectfont\textcolor{gray}{$\pm$#2}}}
  \begin{tabular*}{\textwidth}{@{\extracolsep{\fill}}llQQQ@{\hspace{0.8em}}QQQ@{\hspace{0.8em}}QQQ@{}}
    \toprule
    $\Ndim$ & task & \KUNv{} & FNO & U-NO & Linear & \twoline{Patch-}{TST} & \twoline{Time-}{Machine} & Zero & Last & Copy \\
    \midrule
    1D & \texttt{sine} & \msd{\mbox{\textbf{0.001}}}{0.001} & \msd{\mbox{\underline{0.002}}}{0.001} & \msd{\mbox{\textbf{0.001}}}{0.001} & \msd{\mbox{\textbf{0.001}}}{0.001} & \msd{\mbox{\textbf{0.001}}}{0.001} & \msd{\mbox{\textbf{0.001}}}{0.001} & \msd{\mbox{1.005}}{0.034} & \msd{\mbox{1.192}}{0.090} & \msd{\mbox{1.136}}{0.105} \\
    2D & \texttt{sine} & \msd{\mbox{\textbf{0.001}}}{0.001} & \msd{\mbox{\underline{0.004}}}{0.003} & \msd{\mbox{0.021}}{0.010} & \msd{\mbox{\textbf{0.001}}}{0.001} & \msd{\mbox{\underline{\underline{0.009}}}}{0.004} & \msd{\mbox{\textbf{0.001}}}{0.001} & \msd{\mbox{1.073}}{0.018} & \msd{\mbox{1.091}}{0.018} & \msd{\mbox{1.072}}{0.096} \\
    \addlinespace[4pt]
    1D & \texttt{wavelet} & \msd{\mbox{\textbf{0.001}}}{0.001} & \msd{\mbox{\textbf{0.001}}}{0.001} & \msd{\mbox{\textbf{0.001}}}{0.001} & \msd{\mbox{\underline{\underline{0.224}}}}{0.016} & \msd{\mbox{\textbf{0.001}}}{0.001} & \msd{\mbox{\underline{0.002}}}{0.001} & \msd{\mbox{0.737}}{0.046} & \msd{\mbox{5.079}}{0.647} & \msd{\mbox{2.023}}{0.004} \\
    2D & \texttt{wavelet} & \msd{\mbox{\textbf{0.001}}}{0.001} & \msd{\mbox{\textbf{0.001}}}{0.001} & \msd{\mbox{\textbf{0.001}}}{0.001} & \msd{\mbox{\textbf{0.001}}}{0.001} & \msd{\mbox{\underline{\underline{0.598}}}}{0.015} & \msd{\mbox{\underline{0.095}}}{0.004} & \msd{\mbox{1.000}}{0.001} & \msd{\mbox{2.038}}{0.015} & \msd{\mbox{2.001}}{0.001} \\
    \addlinespace[4pt]
    1D & \texttt{burgers} & \msd{\mbox{\textbf{0.010}}}{0.001} & \msd{\mbox{\textbf{0.010}}}{0.001} & \msd{\mbox{\textbf{0.010}}}{0.001} & \msd{\mbox{\underline{0.019}}}{0.001} & \msd{\mbox{\underline{\underline{0.020}}}}{0.005} & \msd{\mbox{\underline{0.019}}}{0.001} & \msd{\mbox{0.898}}{0.055} & \msd{\mbox{0.109}}{0.004} & \msd{\mbox{0.230}}{0.013} \\
    2D & \texttt{burgers} & \msd{\mbox{\textbf{0.001}}}{0.001} & \msd{\mbox{\textbf{0.001}}}{0.001} & \msd{\mbox{\textbf{0.001}}}{0.001} & \msd{\mbox{\underline{\underline{0.015}}}}{0.001} & \msd{\mbox{\underline{0.007}}}{0.001} & \msd{\mbox{0.032}}{0.002} & \msd{\mbox{0.940}}{0.066} & \msd{\mbox{0.093}}{0.001} & \msd{\mbox{0.237}}{0.013} \\
    2D & \texttt{lorenz96} & \msd{\mbox{\underline{0.107}}}{0.013} & \msd{\mbox{\textbf{0.031}}}{0.003} & \msd{\mbox{\underline{\underline{0.159}}}}{0.022} & \msd{\mbox{0.454}}{0.006} & \msd{\mbox{0.419}}{0.020} & \msd{\mbox{0.777}}{0.059} & \msd{\mbox{0.990}}{0.013} & \msd{\mbox{1.387}}{0.035} & \msd{\mbox{2.293}}{0.010} \\
    \addlinespace[4pt]
    1D & \texttt{ETTh1} & \msd{\mbox{\underline{0.093}}}{0.011} & \msd{\mbox{0.110}}{0.013} & \msd{\mbox{0.113}}{0.007} & \msd{\mbox{\textbf{0.086}}}{0.008} & \msd{\mbox{0.099}}{0.005} & \msd{\mbox{\underline{\underline{0.094}}}}{0.012} & \msd{\mbox{1.118}}{0.059} & \msd{\mbox{0.099}}{0.012} & \msd{\mbox{0.179}}{0.008} \\
    1D & \texttt{ETTh2} & \msd{\mbox{0.137}}{0.007} & \msd{\mbox{0.138}}{0.012} & \msd{\mbox{\underline{\underline{0.133}}}}{0.019} & \msd{\mbox{\textbf{0.117}}}{0.006} & \msd{\mbox{\underline{0.125}}}{0.006} & \msd{\mbox{0.136}}{0.013} & \msd{\mbox{1.113}}{0.051} & \msd{\mbox{0.309}}{0.011} & \msd{\mbox{0.397}}{0.016} \\
    2D & \texttt{ETTh1} & \msd{\mbox{\textbf{0.347}}}{0.027} & \msd{\mbox{0.489}}{0.057} & \msd{\mbox{0.550}}{0.068} & \msd{\mbox{\underline{\underline{0.371}}}}{0.020} & \msd{\mbox{0.386}}{0.029} & \msd{\mbox{\underline{0.351}}}{0.033} & \msd{\mbox{1.082}}{0.024} & \msd{\mbox{0.922}}{0.101} & \msd{\mbox{1.279}}{0.135} \\
    2D & \texttt{ETTh2} & \msd{\mbox{\underline{0.204}}}{0.124} & \msd{\mbox{0.379}}{0.216} & \msd{\mbox{0.351}}{0.150} & \msd{\mbox{\underline{\underline{0.224}}}}{0.142} & \msd{\mbox{0.254}}{0.142} & \msd{\mbox{\textbf{0.203}}}{0.130} & \msd{\mbox{1.127}}{0.225} & \msd{\mbox{0.263}}{0.141} & \msd{\mbox{0.409}}{0.175} \\
    \midrule
    $\Ndim$ & task & \KUNv{} & FNO & U-NO & SimVP & \twoline{Earth-}{former} & \twoline{Video-}{Mamba} & Zero & Last & Copy \\
    \midrule
    3D & \texttt{sine} & \msd{\mbox{\textbf{0.001}}}{0.001} & \msd{\mbox{\underline{\underline{0.024}}}}{0.011} & \msd{\mbox{0.067}}{0.044} & \msd{\mbox{0.050}}{0.029} & \msd{\mbox{\underline{0.015}}}{0.009} & \msd{\mbox{0.882}}{0.098} & \msd{\mbox{0.988}}{0.104} & \msd{\mbox{0.967}}{0.125} & \msd{\mbox{1.005}}{0.161} \\
    3D & \texttt{wavelet} & \msd{\mbox{\textbf{0.001}}}{0.001} & \msd{\mbox{\textbf{0.001}}}{0.001} & \msd{\mbox{\textbf{0.001}}}{0.001} & \msd{\mbox{\textbf{0.001}}}{0.001} & \textsf{OOM} & \msd{\mbox{\underline{0.928}}}{0.024} & \msd{\mbox{1.000}}{0.001} & \msd{\mbox{2.028}}{0.030} & \msd{\mbox{1.999}}{0.001} \\
    \addlinespace[4pt]
    3D & \texttt{ns} & \msd{\mbox{0.048}}{0.002} & \msd{\mbox{\underline{0.024}}}{0.001} & \msd{\mbox{\underline{\underline{0.025}}}}{0.003} & \msd{\mbox{0.041}}{0.003} & \msd{\mbox{\textbf{0.021}}}{0.002} & \msd{\mbox{0.435}}{0.230} & \msd{\mbox{1.638}}{0.005} & \msd{\mbox{0.847}}{0.013} & \msd{\mbox{1.178}}{0.011} \\
    \addlinespace[4pt]
    3D & \texttt{geolife} & \msd{\mbox{\underline{\underline{0.483}}}}{0.016} & \msd{\mbox{0.531}}{0.012} & \msd{\mbox{0.518}}{0.010} & \msd{\mbox{\underline{0.436}}}{0.006} & \msd{\mbox{\textbf{0.430}}}{0.037} & \msd{\mbox{0.860}}{0.018} & \msd{\mbox{0.972}}{0.017} & \msd{\mbox{1.523}}{0.030} & \msd{\mbox{2.006}}{0.009} \\
    3D & \texttt{mnist} & \msd{\mbox{0.528}}{0.005} & \msd{\mbox{\underline{0.480}}}{0.009} & \msd{\mbox{\underline{\underline{0.491}}}}{0.012} & \msd{\mbox{0.505}}{0.023} & \msd{\mbox{\textbf{0.394}}}{0.026} & \msd{\mbox{0.830}}{0.019} & \msd{\mbox{0.985}}{0.026} & \msd{\mbox{1.394}}{0.035} & \msd{\mbox{1.738}}{0.061} \\
    \midrule
    $\Ndim$ & task & \KUNv{} & FNO & U-NO & \twoline{U-Net-}{4D} & SwiFT & \twoline{Mamba-}{4D} & Zero & Last & Copy \\
    \midrule
    4D & \texttt{sine} & \msd{\mbox{\textbf{0.001}}}{0.001} & \msd{\mbox{\underline{0.049}}}{0.011} & \msd{\mbox{\underline{\underline{0.137}}}}{0.012} & \msd{\mbox{0.738}}{0.030} & \msd{\mbox{0.600}}{0.105} & \msd{\mbox{1.033}}{0.052} & \msd{\mbox{1.032}}{0.051} & \msd{\mbox{1.021}}{0.101} & \msd{\mbox{0.962}}{0.107} \\
    5D & \texttt{sine} & \msd{\mbox{\textbf{0.001}}}{0.001} & \msd{\mbox{\underline{0.188}}}{0.024} & \msd{\mbox{\underline{\underline{0.484}}}}{0.017} & \textsf{--} & \textsf{--} & \textsf{--} & \msd{\mbox{0.976}}{0.024} & \msd{\mbox{1.034}}{0.007} & \msd{\mbox{0.966}}{0.010} \\
    \addlinespace[4pt]
    4D & \texttt{wavelet} & \msd{\mbox{\textbf{0.001}}}{0.001} & \msd{\mbox{\textbf{0.001}}}{0.001} & \msd{\mbox{\underline{0.003}}}{0.001} & \msd{\mbox{0.514}}{0.005} & \msd{\mbox{\underline{\underline{0.273}}}}{0.014} & \textsf{OOM} & \msd{\mbox{1.009}}{0.001} & \msd{\mbox{2.050}}{0.012} & \msd{\mbox{2.017}}{0.001} \\
    5D & \texttt{wavelet} & \msd{\mbox{\textbf{0.001}}}{0.001} & \textsf{OOM} & \textsf{OOM} & \textsf{--} & \textsf{--} & \textsf{--} & \msd{\mbox{0.980}}{0.001} & \msd{\mbox{1.998}}{0.010} & \msd{\mbox{1.961}}{0.003} \\
    \addlinespace[4pt]
    4D & \texttt{era5} & \msd{\mbox{\textbf{0.168}}}{0.003} & \msd{\mbox{\underline{0.214}}}{0.003} & \msd{\mbox{\underline{\underline{0.217}}}}{0.003} & \msd{\mbox{0.591}}{0.010} & \textsf{OOM} & \msd{\mbox{0.833}}{0.052} & \msd{\mbox{0.994}}{0.015} & \msd{\mbox{0.256}}{0.002} & \msd{\mbox{0.345}}{0.003} \\
    4D & \texttt{kitti} & \msd{\mbox{\textbf{0.382}}}{0.016} & \msd{\mbox{\underline{0.393}}}{0.032} & \msd{\mbox{\underline{\underline{0.421}}}}{0.033} & \msd{\mbox{0.484}}{0.037} & \msd{\mbox{0.439}}{0.033} & \msd{\mbox{0.826}}{0.099} & \msd{\mbox{0.927}}{0.134} & \msd{\mbox{0.482}}{0.010} & \msd{\mbox{0.692}}{0.062} \\
    \bottomrule
  \end{tabular*}
\caption{Masked-half completion at $\Ndim = 1\ldots4$ (synthetic rows also at $\Ndim = 5$): test masked MSE, mean over three seeds. On each row the learned models of this table are ranked, and ties share a rank. \textbf{Bold}, \underline{underline} and \underline{\underline{double underline}} mark the best, second and third learned model of the row. \textsf{--}: not applicable. \textsf{OOM}: out of memory on a $40$\,GB GPU. Grey subscript: standard deviation over seeds. Values are the masked MSE with three decimals. $0.001$ stands for ${\leq}\,0.001$.}
  \label{tab:bench_main}
\end{table*}

\begin{table*}[!t]
  \centering
  \setlength{\tabcolsep}{3pt}
  \fontsize{8pt}{9.5pt}\selectfont %
  \begin{tabular*}{\textwidth}{@{\extracolsep{\fill}}llllllllll}
    \toprule
     &  & \KUNv{} & FNO & U-NO & \twoline{Transf.}{3rd-party} & Linear & \twoline{Mamba}{3rd-party} & \twoline{Video}{pred.} & \twoline{U-Net}{3rd-party} \\
    \midrule
    Synthetic & 1st & 10 & 4 & 4 & 2 & 3 & 2 & 1 & 0 \\
     & top 2 & 10 & 8 & 5 & 3 & 3 & 5 & 1 & 0 \\
     & top 3 & 10 & 9 & 7 & 6 & 4 & 5 & 1 & 0 \\
    \cmidrule(l){1-10}
    Real & 1st & 5 & 3 & 2 & 3 & 2 & 1 & 0 & 0 \\
     & top 2 & 8 & 7 & 2 & 5 & 3 & 3 & 1 & 0 \\
     & top 3 & 9 & 7 & 8 & 6 & 6 & 4 & 1 & 0 \\
    \cmidrule(l){1-10}
    All & 1st & 15 & 7 & 6 & 5 & 5 & 3 & 1 & 0 \\
     & top 2 & 18 & 15 & 7 & 8 & 6 & 8 & 2 & 0 \\
     & top 3 & 19 & 16 & 15 & 12 & 10 & 9 & 2 & 0 \\
    \bottomrule
  \end{tabular*}
\caption{Rank counts for the models of Table~\ref{tab:bench_main}: the number of rows on which a model is first, in the top two and in the top three. Example: the $16$ of FNO in \emph{All}, \emph{top 3}, means FNO is among the three best models on $16$ of the $22$ rows.}
  \label{tab:rank_counts_main}
\end{table*}

\begin{figure*}[t]
\centering
\includegraphics[width=\textwidth]{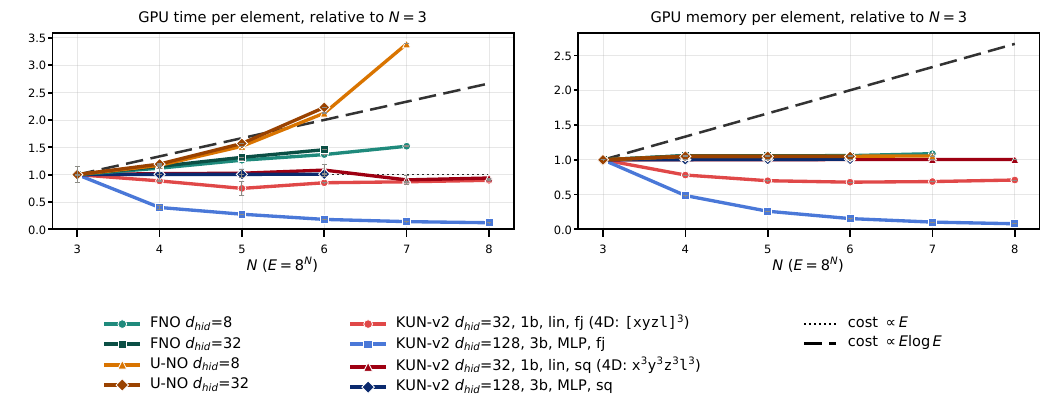}
\caption{GPU time (left) and GPU memory (right) per element of one training step from $\Ndim = 3$ to $8$, with eight points per axis. Each curve is divided by its value at $\Ndim = 3$.
Models: FNO and U-NO at $d_{\mathrm{hid}} = 8$ and $32$, and two \KUNv{}, each with the fully joint spec (fj) and the axis by axis spec (sq).
Dotted line: cost proportional to $E$. Dashed line: cost proportional to $E \log E$.
Grey bars: $\pm$ one standard error of the slope.
Missing point: fewer than two samples fit in the GPU.}
\label{fig:spec_cost_vs_E}
\end{figure*}

\begin{theorem}[Complexity of a \KUNv{} module]\label{thm:complexity}
Let a valid spec $\sigma \in \mathcal{S}_M$ schedule the $M$ chunks across $G$ encoder layers, layer $t$ consuming a chunk of volume $q_t \geq 2$ with $\prod_{t=1}^{G} q_t = E$.
Write $\mathsf{T}_K(q)$ for an upper bound on the cost of one encoder or corresponding decoder kernel call at chunk size $q$, with the channel widths absorbed into the constant, and $N_t$ as in Eq.~\eqref{eq:V_t}.
Then one encoder--decoder module has a per-sample arithmetic cost bounded by
\begin{equation}\label{eq:complexity_general}
\mathsf{T}(\tensorseq) \;\leq\; 2\sum_{t=1}^{G} N_t\,\mathsf{T}_K(q_t),
\end{equation}
where the factor $2$ accounts for the symmetric decoder.
With the linear kernel, and with the MLP kernel of one interior layer of fixed width, $\mathsf{T}_K(q) = O(q)$ and
\begin{equation}\label{eq:complexity_linear}
\mathsf{T}(\tensorseq) \;=\; O(E),
\end{equation}
independent of the schedule under these assumptions.
\end{theorem}
\begin{proof}
The reshape and the permutation, and their inverses, move elements and perform no arithmetic (Algorithm~\ref{alg:reshape}), so only the kernel calls count.
At encoder layer $t$ the axes outside the chunk are unfolded into the batch dimension, and the kernel is called once per element that remains after the layer, that is $N_{t-1}/q_t = N_t$ times.
Each call maps a chunk of size $q_t$ to size $1$ at a cost of at most $\mathsf{T}_K(q_t)$, so layer $t$ costs at most $N_t\,\mathsf{T}_K(q_t)$.
The decoder layer that expands the same group has the same number of calls and the same bound, and summing both paths over the $G$ groups gives Eq.~\eqref{eq:complexity_general}.

The linear kernel is one affine map on $q$ inputs and costs $O(q)$.
In the MLP kernel with interior layers of fixed width, the first and the last dense map cost $O(q)$ and the maps between them cost $O(1)$.
In both cases $\mathsf{T}_K(q) \leq c_0\,q$ with a constant $c_0$ that does not depend on $q$ or on the layer, and since $N_t\,q_t = N_{t-1}$,
\begin{equation*}
\mathsf{T}(\tensorseq) \;\leq\; 2c_0\sum_{t=1}^{G} N_t\,q_t \;=\; 2c_0\sum_{t=1}^{G} N_{t-1}.
\end{equation*}
Every group has $q_t \geq 2$, hence $N_{t-1} \leq E/2^{t-1}$ and
\begin{equation*}
\sum_{t=1}^{G} N_{t-1} \;\leq\; E\sum_{t=0}^{\infty} 2^{-t} \;=\; 2E,
\end{equation*}
so that $\mathsf{T}(\tensorseq) \leq 4c_0E = O(E)$ for every schedule.
\end{proof}

\begin{theorem}[Invertibility of reshapes and permutations]\label{thm:permutation}
For a valid spec $\sigma \in \mathcal{S}_M$, the auto-factorized reshape $\mathcal{R}$ and the permutation $\Pi_\sigma$ of the $M$ chunk axes are bijections.
The encoder front-end $\Phi_\sigma = \Pi_\sigma \circ \mathcal{R}$ therefore has the inverse $\Phi_\sigma^{-1} = \mathcal{R}^{-1} \circ \Pi_\sigma^{-1}$, which the decoder back-end applies, and $\Phi_\sigma^{-1} \circ \Phi_\sigma$ is the identity.
In particular, if the chunk tensor produced by $\Phi_\sigma$ is passed to the decoder back-end unchanged, every element returns to its original multi-index.
\end{theorem}
\begin{proof}
\emph{Reshape.} Auto-factorization gives $D_i = \prod_{j=1}^{m_i} c_{i,j}$ exactly (Section~\ref{sec:autofact}).
On axis $i$, $\mathcal{R}$ replaces the index $x_i \in \mathbb{Z}_{D_i}$ by its mixed-radix digits $(a_{i,1}, \dots, a_{i,m_i})$, $a_{i,j} \in \mathbb{Z}_{c_{i,j}}$, defined by $x_i = \sum_{j} a_{i,j} \prod_{j' > j} c_{i,j'}$.
This is the standard mixed-radix bijection $\rho_i$ between $\mathbb{Z}_{D_i}$ and $\prod_{j} \mathbb{Z}_{c_{i,j}}$, and its inverse recomposes $x_i$ from the digits.
$\mathcal{R}$ acts as $\rho_1 \otimes \cdots \otimes \rho_\Ndim$ on the multi-index and as the identity on the batch and channel axes.
A finite product of bijections is a bijection, so $\mathcal{R}$ is bijective.

\emph{Permutation.} A valid spec emits every label of $\mathcal{A} = \{(i,j) : 1 \leq i \leq \Ndim,\ 1 \leq j \leq m_i\}$ exactly once (Algorithm~\ref{alg:spec_parse}), with $\sum_{t}|g_t| = M$.
The map $\pi_\sigma$ that sends the $r$-th emitted label to its position in the canonical order of $\mathcal{A}$ is therefore a permutation of $[M]$.
$\Pi_\sigma$ reorders the chunk axes by $\pi_\sigma$ and leaves the batch and channel axes in place, since the spec has no letter for them, so it is bijective with inverse the reordering by $\pi_\sigma^{-1}$.

\emph{Composition.} $\Phi_\sigma = \Pi_\sigma \circ \mathcal{R}$ is a composition of two bijections, and $(\mathcal{R}^{-1} \circ \Pi_\sigma^{-1}) \circ (\Pi_\sigma \circ \mathcal{R}) = \mathrm{id}$, so $\Phi_\sigma^{-1} = \mathcal{R}^{-1} \circ \Pi_\sigma^{-1}$.
The decoder back-end applies exactly these two steps in this order, $\Pi_\sigma^{-1}$ and then $\mathcal{R}^{-1}$ (line~16 of Algorithm~\ref{alg:kunv2_forward}, through Algorithm~\ref{alg:reshape}).
With the kernel layers between the two ends replaced by the identity, the pipeline is $\Phi_\sigma^{-1} \circ \Phi_\sigma = \mathrm{id}$, so the value at every multi-index $(b, x_1, \dots, x_\Ndim, c)$ is unchanged.
\end{proof}

\begin{corollary}[Shape compressibility and restoration]\label{cor:compressibility}
Under the same hypotheses the encoder reduces every temporal and spatial axis to size $1$ in $G$ layers and the symmetric decoder restores the original sizes, so their composition is well-typed for any valid spec.
\end{corollary}
\begin{proof}
Each encoder layer reduces the chunk factors of its group to size $1$.
A valid spec consumes every factor exactly once, so after $G$ layers every temporal and spatial axis has size $1$ and the latent has shape $(B, 1, \dots, 1, C_z)$.
The decoder takes the groups in reverse order and restores each factor, so its output has shape $(B, D_1, \dots, D_\Ndim, C)$.
\end{proof}

Every valid schedule therefore attains the same $O(E)$ bound, without an $\Ndim$ or $M$ prefactor.
Theorem~\ref{thm:permutation} guarantees that no spec scrambles the elements, and Corollary~\ref{cor:compressibility} that the encoder and decoder fit together for any valid spec, so the spec can be tuned for accuracy without changing the cost model.

\section{Experiments}\label{sec:experiments}

Three studies support the claims of this paper.
\textbf{(i) The cross-model benchmark} compares \KUNv{} with sixteen learned baselines on $22$ datasets and asks whether one spec-driven architecture stays competitive across ranks without per-rank redesign.
\textbf{(ii) Cost versus rank} tests whether the $O(E)$ bound of Theorem~\ref{thm:complexity} holds on a real GPU, up to $\Ndim = 8$.
\textbf{(iii) The effect of the spec} asks how the order and grouping of the axis reductions change the error.

\subsection{Setup}\label{sec:setup}\label{sec:data_models}

\textbf{Task.}
All studies use \emph{masked-half completion along the leading axis}.
For a sample $\tensorseq$ we zero the second half of the leading axis, the region $\Omega_m$ with $|\Omega_m| = E/2$, and supervise $\hat{\tensorseq} = F_\Theta(\tilde{\tensorseq})$ on $\Omega_m$ alone through the masked MSE
\begin{equation}\label{eq:masked_mse}
\mathcal{L} \;=\; \frac{1}{|\Omega_m|} \sum_{\bm{i} \in \Omega_m} \bigl(\hat{\tensorseq}[\bm{i}] - \tensorseq[\bm{i}]\bigr)^2 .
\end{equation}
At $\Ndim = 1$ this is univariate forecasting, at $\Ndim = 2$ multivariate forecasting with channel mixing, and at $\Ndim = 3$ and $4$ frame- and voxel-sequence prediction, so one objective carries unchanged across every rank.

\textbf{Data.}
Two synthetic families differ in whether the pattern moves.
The \emph{sine field} is a sum of sinusoids that stands still and can be completed by continuing it in place.
The \emph{wavelet bank} sweeps one wavelet packet across the field at a fixed speed, so the masked half cannot be completed without reading the velocity of the packet off the visible half.
Both families have one dataset at each $\Ndim = 1 \ldots 5$.
The real data cover $\Ndim = 1 \ldots 4$: PDE fields (Burgers in 1D and 2D~\cite{pdebench_takamoto2022} and Navier--Stokes~\cite{fno_li2021}), a chaotic system (Lorenz-96~\cite{lorenz96_lorenz1996}), reanalysis (ERA5~\cite{era5_hersbach2020}), multivariate series (ETTh1 and ETTh2 in 1D and 2D~\cite{informer_zhou2021}), video (Moving MNIST~\cite{moving_mnist_srivastava2015}) and rasterised trajectories (GeoLife~\cite{geolife_zheng2010}, KITTI~\cite{kitti_geiger2012}).
We count the simulated PDE and Lorenz-96 datasets as real data, because they come from standard systems of the literature and not from the two families designed for this paper.
The benchmark therefore has $12$ real and $10$ synthetic datasets.
Each sine dataset holds $1024$ samples and each wavelet dataset $300$ to $1026$, and over all datasets $N_{\mathrm{sample}}$ ranges from $272$ to $1029$ (Table~\ref{tab:data_config} in \apxsec{app:data}).
Each dataset is split $0.7/0.1/0.2$ into train, validation and test, on a grid chosen so that every rank fits on one $40$\,GB GPU.

\textbf{Models.}
The sixteen learned baselines come from five families.
The sequence models are a linear matrix, an MLP, PatchTST~\cite{patchtst_nie2023} and TimeMachine~\cite{timemachine_ahamed2024}.
The video predictors are ConvLSTM~\cite{convlstm_shi2015}, Earthformer~\cite{earthformer_gao2022}, VideoMamba~\cite{videomamba_li2024}, PredRNN~\cite{predrnn_wang2017} and SimVP~\cite{simvp_gao2022}.
The neural operators are FNO~\cite{fno_li2021}, U-NO~\cite{uno_rahman2023} and DeepONet~\cite{deeponet_lu2021}.
The image and volume backbones are SwinIR~\cite{swinir_liang2021} and the U-Net of nnU-Net~\cite{nnunet_isensee2021} with the convolution of the rank of the dataset.
The rank-4 models are SwiFT~\cite{swift_kim2023} and Mamba-4D~\cite{mamba4d_liu2024}.
The untrained predictors Zero, Last and Copy serve as floors.
\KUNv{} enters with one block or three stacked blocks, each with the linear or the MLP kernel.

\textbf{Protocol.}
Table~\ref{tab:bench_main} holds eleven of the baselines, and the remaining five are in Table~\ref{tab:extra_baselines} in \apxsec{app:impl_results}.
Each table ranks the models that it shows.
Every configuration is trained with three seeds, $2026$, $2016$ and $2006$, each drawing its own split, and is reported as the mean over them.
All models share one training protocol (Table~\ref{tab:training_config}), and the settings of each model are listed in Table~\ref{tab:model_config}.
On each dataset the mean validation error selects \KUNv{} among its four variants and FNO and U-NO among two widths each (Tables~\ref{tab:kun_pick} and~\ref{tab:width_pick}).
It also selects a non-default spec of \KUNv{} where that spec does better (Table~\ref{tab:kun_spec_real}).

\subsection{Results}\label{sec:exp_main}

\textbf{Study (i).}
On the $10$ synthetic datasets \KUNv{} is first on every one (Table~\ref{tab:rank_counts_main}).
On the $12$ real datasets it is first on $5$ and in the top three on $9$, ahead of FNO with $3$ and $7$.
It is behind Linear on both 1D ETT datasets, TimeMachine on 2D ETTh2, FNO on Lorenz-96, and Earthformer on Navier--Stokes, GeoLife and Moving MNIST.
At $\Ndim = 4$ and $5$, \KUNv{} is first on all six datasets, once tied with FNO.
Of its $15$ first places, $8$ are ties, $7$ of them at the precision floor of $10^{-3}$, and $7$ are outright.
On nine datasets (2D Lorenz-96, 2D ETTh1 and ETTh2, 3D Navier--Stokes and Moving MNIST, 4D and 5D sine, ERA5 and KITTI) the \KUNv{} cell of Table~\ref{tab:bench_main} uses a spec of Table~\ref{tab:kun_spec_real} in \apxsec{app:impl_results}, and eight of these are a time-first spec.
Of the five baselines of Table~\ref{tab:extra_baselines}, PredRNN has the lowest error of all models on Moving MNIST, where ConvLSTM is second.
MLP reaches the precision floor on the 1D and 2D sine datasets and SwinIR on 2D Burgers, and DeepONet has the lowest error on no dataset.

Figure~\ref{fig:positioning} condenses the $22$ datasets of Table~\ref{tab:bench_main} into one value per model and rank, on one scale for the five ranks.
A model's vertex on the $\Ndim$ axis is the geometric mean of its test masked MSE over the datasets of that rank, where each MSE is first clipped to $[10^{-3}, 1]$, the precision floor of Table~\ref{tab:bench_main}.
The radius is linear in the logarithm of this mean, so the four rings mark MSE $1$, $0.1$, $0.01$ and $0.001$ on every axis.
\KUNv{} has the lowest mean at all five ranks, and at $\Ndim = 1$ and $2$ U-NO and FNO follow closely.

\textbf{Study (ii).}
Fig.~\ref{fig:spec_cost_vs_E} measures the GPU time and memory per element of one training step from $\Ndim = 3$ to $8$, with eight points per axis, so that $E$ grows $32768\times$.
It uses the cheapest and the most expensive spec of \KUNv{}, the fully joint and the axis by axis spec, alongside FNO and U-NO.
Nothing is trained. At each rank we measure the GPU time and the peak memory of one training step at five batch sizes and fit a line in the batch size.
The slope is the cost of one more sample, which leaves out the fixed cost of a step, and the slope divided by $E$ is the cost per element (\apxsec{app:cost_nd8}).
Each curve is divided by its value at $\Ndim = 3$, so a cost proportional to $E$ gives a flat line at $1$ and a cost proportional to $E \log E$ a line that rises with $\Ndim$.
For the \KUNv{} with one block at $d_{\mathrm{hid}} = 32$, the GPU time per element stays between $0.69$ and $0.92$\,ns with the fully joint spec and between $2.7$ and $3.2$\,ns with the axis by axis spec at every rank.
That of FNO at $d_{\mathrm{hid}} = 8$ grows $1.5\times$ from $\Ndim = 3$ to $7$, from $18.9$ to $28.8$\,ns, and that of U-NO grows $3.4\times$, from $35.8$ to $121$\,ns.
The $O(E)$ bound of Theorem~\ref{thm:complexity} therefore holds up to $\Ndim = 8$ for both specs, and the spec changes only the constant factor, while the time of FNO and U-NO grows as $O(E \log E)$.
Table~\ref{tab:complexity} and Fig.~\ref{fig:cost} in \apxsec{app:algos} give the parameter counts and the measured cost on the sine datasets of the benchmark.

\textbf{Study (iii).}
Table~\ref{tab:kun_spec_real} in Appendix~\ref{app:impl_results} compares, at $\Ndim = 2$ to $5$ and the same size and kernel, the default spec, which reduces the time axis last, with its time-first counterpart.
The time-first spec has the lower validation error on $9$ of the $16$ datasets.
In the further spec studies of \apxsec{app:spec_ablation}, the two-group joint family, which folds one subspace of the axes before the other, has the lowest error on both synthetic families at $\Ndim = 4$ and $5$.
The kernel matters as well. On nonlinear datasets the MLP kernel lowers the error of the linear one up to over $100\times$ (Table~\ref{tab:kun_pick}).

\section{Conclusion}\label{sec:conclusion}
We presented \KUNv{}, an encoder--decoder framework that processes inputs with any number of temporal and spatial dimensions through an auto-factorization of each axis into balanced chunks and a spec language that schedules their reduction.
On $22$ datasets at $\Ndim = 1 \ldots 5$ and against the eleven learned baselines, it is in the top three on $19$ of the $22$. On synthetic data its measured GPU time grows as $O(E)$, as the complexity bound states for every valid spec.
\KUNv{} thus reduces the cost of moving to a new dimensionality from architectural re-design to a configuration change and achieves competitive accuracy with lower cost in terms of complexity.
The evaluation on other tasks and larger grid remain future work.

\section*{Use of AI}
The architecture and the spec language, the two theorems and their proofs, the design of the benchmark and of the experimental protocol, and the interpretation of the reported results are the authors' own work.
We used generative AI tools in constructing the synthetic datasets, in cleaning the datasets, in writing experiment and plotting code, and in qualitative analysis.
We also used them to polish the wording of text written by the authors.
All AI-assisted text, code and numbers were checked by the authors against the underlying results, and the authors take responsibility for the final content of this work.

\bibliographystyle{named}
\bibliography{references}

\clearpage
\setlength{\textwidth}{6.5in}
\setlength{\oddsidemargin}{0in}
\setlength{\evensidemargin}{0in}
\onecolumn
\setlength{\columnwidth}{\textwidth}
\setlength{\linewidth}{\textwidth}
\setlength{\hsize}{\textwidth}

\setcounter{table}{0}
\setcounter{figure}{0}
\setcounter{equation}{0}
\renewcommand{\thetable}{S\arabic{table}}
\renewcommand{\thefigure}{S\arabic{figure}}
\renewcommand{\theequation}{S\arabic{equation}}
\renewcommand{\theHtable}{S\arabic{table}}
\renewcommand{\theHfigure}{S\arabic{figure}}
\renewcommand{\theHequation}{S\arabic{equation}}
\captionsetup{font=normalsize}
\newcolumntype{P}{>{\raggedright\arraybackslash}p{4.7em}}
\tolerance=1500
\emergencystretch=2em
\makeatletter
\g@addto@macro\@verbatim{\footnotesize}
\renewcommand{\paragraph}{\par\@ifstar{\@gobble}{\@gobble}}
\makeatother

\appendix
\noindent Tables, figures and equations of the appendices are numbered S1, S2 and so on. Numbers without the S, and all sections with an Arabic number, theorems, algorithms and listings, belong to the main text.

\section{Cost on the Sine Rows}\label{app:algos}

\begin{figure*}[t]
\centering
\begin{subfigure}[t]{0.48\linewidth}
  \centering
  \includegraphics[width=\linewidth]{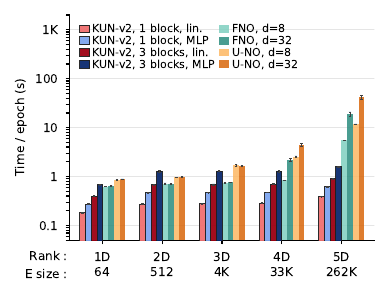}
  \caption{Training time per epoch.}
  \label{fig:cost_time}
\end{subfigure}
\hfill
\begin{subfigure}[t]{0.48\linewidth}
  \centering
  \includegraphics[width=\linewidth]{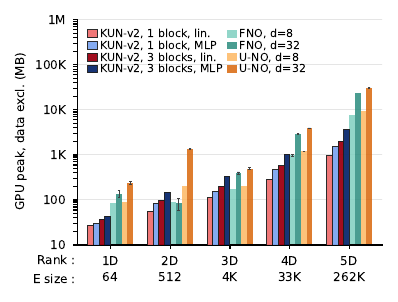}
  \caption{Peak GPU memory, training data excluded.}
  \label{fig:cost_gpu}
\end{subfigure}
\caption{\textbf{Measured cost on the synthetic sine field, rank 1 to rank 5.} Each bar is a sine run of \KUNv{}, FNO or U-NO at one size of Tables~\ref{tab:kun_pick} and~\ref{tab:width_pick} in \apxsec{app:impl_results}. Bar: mean over the three seeds. Error bar: one standard deviation. Logarithmic axes.}
\label{fig:cost}
\end{figure*}

This appendix holds the cost on the sine rows cited in Section~\ref{sec:exp_main}.
Table~\ref{tab:complexity} and Fig.~\ref{fig:cost} report the cost on the sine rows of Table~\ref{tab:bench_main}, where only $\Ndim$ changes.
Over a $4096\times$ growth in $E$, \KUNv{} with three blocks and the linear kernel grows $5.5\times$ in parameters, from $794$K to $4.36$M, and $2.2\times$ in time per epoch, against $252\times$ and $58\times$ in parameters for FNO and U-NO at $d_{\mathrm{hid}} = 32$.

\begin{table}[h]
\centering
\caption{\textbf{Cost versus rank.} Parameter counts and time complexity of the sine runs of Table~\ref{tab:bench_main}, at every size of Tables~\ref{tab:kun_pick} and~\ref{tab:width_pick} in \apxsec{app:impl_results}. $E$: the number of elements of one sample. 1b and 3b: one block and three blocks. lin.\ and MLP: linear and MLP kernel. $d_{\mathrm{hid}}$: hidden width.}\label{tab:complexity}
\setlength{\tabcolsep}{2pt}%
\resizebox{0.6\linewidth}{!}{%
\begin{tabular}{@{}lllllll@{}}
\toprule
\multirow{2}{*}{Model} & \multirow{2}{*}{Time} & \multicolumn{5}{c}{$\Ndim$} \\
\cmidrule(l){3-7}
 &  & 1 & 2 & 3 & 4 & 5 \\
 &  & \tiny $E\!=\!64$ & \tiny $512$ & \tiny $4$K & \tiny $33$K & \tiny $262$K \\
\midrule
\KUNv{}, 1b, lin.  & $O(E)$ & 265K & 528K  & 660K  & 924K  & 1.45M \\
\KUNv{}, 1b, MLP   & $O(E)$ & 364K & 726K  & 858K  & 1.12M & 1.65M \\
\KUNv{}, 3b, lin. & $O(E)$ & 794K & 1.58M & 1.98M & 2.77M & 4.36M \\
\KUNv{}, 3b, MLP  & $O(E)$ & 1.09M & 2.18M & 2.57M & 3.37M & 4.95M \\
FNO, $d_{\mathrm{hid}}{=}8$            & $O(E\log E)$ & 3.27K & 13.3K & 50.2K & 198K & 787K \\
FNO, $d_{\mathrm{hid}}{=}32$           & $O(E\log E)$ & 50.0K & 210K & 800K & 3.16M & 12.6M \\
U-NO, $d_{\mathrm{hid}}{=}8$           & $O(E\log E)$ & 14.7K & 44.3K & 103K & 275K & 840K \\
U-NO, $d_{\mathrm{hid}}{=}32$          & $O(E\log E)$ & 232K & 705K & 1.64M & 4.39M & 13.4M \\
\bottomrule
\end{tabular}}
\end{table}

\FloatBarrier

\section{Related Work}\label{sec:related}

\paragraph*{Unified time-series models and completion.}
A recent line of general-purpose time-series models handles forecasting, imputation, classification and anomaly detection within one framework.
TimesNet~\citep{timesnet_wu2023} folds a series by its dominant periods into 2D variations and processes them with one task-general backbone, and GPT4TS~\citep{gpt4ts_zhou2023} reuses a largely frozen pre-trained language model as that backbone. UniTS~\citep{units_gao2024} casts the tasks as prompted token generation in a single multi-task model, and MOMENT~\citep{moment_goswami2024} pre-trains a Transformer by masked reconstruction of time-series patches and adapts it to downstream tasks.
Several of these reduce imputation and anomaly detection to reconstructing the hidden part of the input, which is the completion view this paper adopts.
All of them, however, operate on univariate or multivariate series, a tensor of rank $1$ or $2$. A video, a PDE field or a 4D reanalysis cube has no place in their input layout.
\paragraph*{1D univariate time series and general 1D sequences.}
Long-horizon time-series forecasting has produced Informer~\citep{informer_zhou2021}, Autoformer~\citep{autoformer_wu2021}, PatchTST~\citep{patchtst_nie2023}, and the linear-baseline NLinear~\citep{nlinear_zeng2023}, alongside the broader 1D-sequence family of Transformers~\citep{transformer_vaswani2017}, S4~\citep{s4_gu2022}, Mamba~\citep{mamba_gu2023}, RWKV~\citep{rwkv_peng2023}, RetNet~\citep{retnet_sun2023} and Hyena~\citep{hyena_poli2023}. TimeMachine~\citep{timemachine_ahamed2024} brings Mamba to long-horizon forecasting with four selective-scan blocks at two scales of the embedded series.
\KUNv{} reduces to a 1D encoder/decoder when $\Ndim = 1$ (Section~\ref{sec:encdec}).

\paragraph*{2D multivariate time series (and 2D images).}
For multivariate time series, TimesNet~\citep{timesnet_wu2023} reshapes 1D series into 2D via period-folding, while NLinear-multivariate~\citep{nlinear_zeng2023} and PatchTST-multivariate~\citep{patchtst_nie2023} extend their 1D variants to a (time $\times$ variable) layout.
For 2D images, Vision Transformers~\citep{vit_dosovitskiy2020}, Swin~\citep{swin_liu2021}, ConvNeXt~\citep{convnext_liu2022}, MLP-Mixer~\citep{mlp_mixer_tolstikhin2021} and MaxViT~\citep{maxvit_tu2022} use patchification and hand-coded multi-axis attention, and SwinIR~\citep{swinir_liang2021} is the image-restoration form of Swin.
Each line of work commits to its specific 2D layout (time $\times$ variable, or height $\times$ width).

\paragraph*{3D image sequences (video).}
ConvLSTMs~\citep{convlstm_shi2015} stack a recurrent cell over per-frame 2D feature maps, while SlowFast~\citep{slowfast_feichtenhofer2019} uses parallel pathways at different temporal rates. ViViT~\citep{vivit_arnab2021} factorizes spatio-temporal attention along axes, and MViTv2~\citep{mvitv2_li2022} introduces multiscale pooling tailored to video.
Video \emph{prediction}, as opposed to recognition, is the masked-half task of Section~\ref{sec:experiments}, and it is carried by the same $(T, H, W)$ commitment. PredRNN~\citep{predrnn_wang2017} threads a second, zigzag memory through a stack of spatio-temporal LSTM cells, and SimVP~\citep{simvp_gao2022} drops recurrence entirely and passes the stacked frames through a CNN encoder, a translator and a decoder. Earthformer~\citep{earthformer_gao2022} attends within local space-time cuboids of a hierarchical encoder--decoder built for Earth-system forecasting, and VideoMamba~\citep{videomamba_li2024} replaces attention with bidirectional state-space scans over space-time patches.
Each new axis requires a new tokenization, positional scheme, and attention factorization.

\paragraph*{4D point clouds and point-cloud video.}
Beyond 3D, learning architectures specialize further.
Point 4D Transformer~\citep{p4transformer_fan2021} combines 4D convolution with attention for point-cloud video, and Mamba-4D~\citep{mamba4d_liu2024} disentangles spatial and temporal state-space models. SwiFT~\citep{swift_kim2023} carries Swin\textquoteright s shifted-window attention to 4D fMRI volumes, and the U-Net of nnU-Net~\citep{nnunet_isensee2021} can be built with 4D convolutions over a 4D grid.
Each is a fresh architecture tailored to its target dimensionality.

\paragraph*{Neural operators and PDE surrogates.}
A separate line learns maps between function spaces rather than between one fixed grid and another~\citep{neuralop_kovachki2023}, and is $\Ndim$-agnostic by construction.
DeepONet~\citep{deeponet_lu2021} splits the map into a branch net that reads the input function at fixed sensors and a trunk net that reads the query coordinate, so the output grid is decoupled from the input one. The branch net nevertheless reads the whole field, so its parameter count is $\Theta(E)$ and grows with every added axis.
FNO~\citep{fno_li2021} and its U-shaped variant U-NO~\citep{uno_rahman2023} instead parameterize the operator in the Fourier domain, at $O(E \log E)$ per layer.
FNO and U-NO enter Table~\ref{tab:bench_main} and DeepONet enters Table~\ref{tab:extra_baselines} at every rank from $\Ndim = 1$ to $5$ unchanged.
None of these three, however, exposes any control over \emph{which} axes a layer acts on or in what order. DeepONet has no spatial mixing operator at all, and the two spectral models transform every axis in every layer.

\paragraph*{Tensor decompositions.}
Classical multilinear algebra factorizes a rank-$\Ndim$ tensor along its axes, as in CP, Tucker and their relatives~\citep{kolda_tensor2009}, and Einstein-summation tools such as \texttt{einsum}~\citep{numpy_harris2020} and einops~\citep{einops_rogozhnikov2022} name those axes with letter patterns much like a spec string.
What none of them provides is the object \KUNv{} is built around: a learned model on an $\Ndim$-axis tensor in which the subspaces to be processed, and the order in which they are processed, can be chosen freely.
A decomposition fixes its factor structure and fits it to one data tensor. An \texttt{einsum} contraction order changes only the cost, never the result, and an einops pattern describes a single parameter-free rearrangement.
A spec string instead selects any sequence of subspaces, single axes or bracketed groups of axes, each mixed by a learned kernel, so that changing the order changes the model while its cost stays $O(E)$ for every valid spec (Theorem~\ref{thm:complexity}).
With the linear kernel, a \KUNv{} block is itself a linear map, as is the Linear column of Tables~\ref{tab:bench_main} and~\ref{tab:extra_baselines} in \apxsec{app:impl_results}, but a structured one.
The dense map of Linear costs $O(E^2)$ and runs out of memory on four rows at $\Ndim = 4$ and $5$, whereas the spec sets the structure of \KUNv{} and keeps its cost at $O(E)$.
On the $18$ rows where Linear fits in memory, \KUNv{} has the lower test error on $12$, ties on $4$ and is behind only on the two 1D ETT rows. Against the dense MLP column the counts are $13$, $2$ and $2$ of $17$ rows.
MLP-Mixer~\citep{mlp_mixer_tolstikhin2021} also mixes separate dimensions of a tensor with MLPs, its patches and its channels, but over the fixed layout of an image.
In \KUNv{} the axes, their order and their grouping are set by the spec at any $\Ndim$, and replacing the linear kernel by an MLP keeps the $O(E)$ bound.

\paragraph*{UNets and chunk-based processing.}
The encoder/decoder structure of \KUNv{} draws on the UNet skeleton~\citep{unet_ronneberger2015}, which nnU-Net~\citep{nnunet_isensee2021} configures automatically for 2D and 3D medical volumes and directly extends Kernel-U-Net~\citep{kernel_unet_you2024}, which introduced custom-kernel chunk reductions for 1D multivariate time-series forecasting.
Compared to standard UNets, \KUNv{} (i) covers every $\Ndim$ with one construction, (ii) replaces fixed pool/upsample with auto-factorized chunk reductions, and (iii) exposes a spec language to schedule axis processing order and grouping.
A UNet, by contrast, fixes its dimensionality through its convolution and pooling layers and needs a separate build per rank, which is how our nnU-Net and U-Net-4D baselines are built.
Compared to Kernel-U-Net, \KUNv{} adds the spec language, axis auto-factorization, and a complexity analysis together with an invertibility result for its reshapes and permutations.

\section{Discussion}\label{sec:discussion}

\paragraph*{Strengths.}
\KUNv{} delivers a single codebase that retargets to a new dimensionality by changing only the spec string, axis letters, and chunk multiplicities, without a new positional scheme, mixing primitive or tokenization.
The chunk-decomposition view further makes joint vs.\ sequential axis processing a runtime choice rather than an architectural commitment, switchable by spec edit alone.
The construction is dimension-agnostic by design: spec strings impose no upper bound on $\Ndim$ short of the $26$-letter alphabet that names the axes, which gives a uniform recipe for $\Ndim \in \{1, \ldots, 5\}$, the ranks evaluated here, and carries over to higher ranks without change.
Plausible $\Ndim \geq 6$ targets include parametric spatio-temporal PDE solutions (space-time-parameter sweeps), multi-modal medical volumes (3D space + time + modality), and high-order tensor signals from scientific instruments.

\paragraph*{Limitations and future work.}
\KUNv{}'s expressive power within a chunk is bounded by the kernel's expressivity. Very long-range dependencies that span many chunks rely on stack depth and the spec choice.
Auto-factorization assumes integer-factorizable axis sizes. Padding is required when an axis length is prime or when the requested number of chunk layers along an axis does not divide that axis length.
Optimal spec selection is currently manual and informed by domain knowledge, and learned spec search remains open.
On the empirical side, the evaluation covers one task, masked-half completion, on small grids (at most about $4.2$M elements per sample, on the 5D wavelet dataset) with $272$ to $1029$ samples per row, and the $\Ndim = 5$ rows are synthetic only.
We chose these sizes on purpose. A benchmark of seventeen learned models at five ranks, each with three seeds, has to run on a single 40 GB GPU within the run budget of Table~\ref{tab:training_config}, and larger grids would leave most of it unfinished.
The chosen sizes are already at that limit: FNO and U-NO run out of memory on the 5D wavelet dataset, and the dense Linear and MLP models on four and five rows.
A single task keeps one objective at every rank (Section~\ref{sec:setup}).
Larger grids, real data at $\Ndim \geq 5$, other tasks and nonlinear dynamics beyond the three PDE rows and Lorenz-96 remain to be tested.
We plan to address these directions in subsequent work.

\providecommand{\placeholder}[1]{%
  \par\vspace{0.5em}\noindent
  \fbox{\begin{minipage}{\dimexpr\linewidth-2\fboxsep-2\fboxrule\relax}
  \small\textbf{[PLACEHOLDER]}\quad #1
  \end{minipage}}%
  \par\vspace{0.5em}}
\providecommand{\placeholdertable}[1]{%
  \fbox{\begin{minipage}{0.92\linewidth}
  \small\textbf{[PLACEHOLDER TABLE]}\quad #1
  \end{minipage}}}

\section{Proofs}\label{app:proofs}

This appendix gives the full proofs of Theorem~\ref{thm:complexity} (Complexity of a \KUNv{} module) and Theorem~\ref{thm:permutation} (Invertibility of reshapes and permutations), together with the supporting lemmas used implicitly in the body.
Throughout, $\tensorseq \in \R^{B \times D_1 \times \cdots \times D_\Ndim \times C}$ has total volume $E = \prod_{i=1}^{\Ndim} D_i$ (Section~\ref{sec:prelim}), chunk multiplicities $\bm m = (m_1,\dots,m_\Ndim)$, auto-factorized factors $\{c_{i,j}\}$ with $\prod_{j=1}^{m_i} c_{i,j} = D_i$, total chunk count $M = \sum_i m_i$, and a valid spec parse {$\bm g = (g_1,\dots,g_G)$} in the sense of Algorithm~\ref{alg:spec_parse}.
We write $q_t = \prod_{j=1}^{|g_t|} c_{g_t(j)}$ for the chunk size of layer $t$ (with $g_t(j)$ the (axis-index, chunk-position) pair indexed by the $j$-th slot of $g_t$, as in Section~\ref{sec:encdec}), $d_t$ for its channel dimension, and $N_t = E / \prod_{t' \leq t} q_{t'}$ for the element count entering layer $t+1$ (with $N_0 = E$).
The batch axis $B$ is preserved per sample (Section~\ref{sec:prelim}) and is suppressed.

\subsection{Proof of Theorem~\ref{thm:complexity}}

\paragraph*{Step 1: Reshape primitives are free.}
Both \textsc{ReshapeAndPermute} and \textsc{InversePermuteAndReshape} (Algorithm~\ref{alg:reshape}) are pure reshapes and axis permutations and perform no arithmetic.
Hence they contribute no arithmetic operations to the cost.

\paragraph*{Step 2: Per-layer cost.}
At encoder layer $t$, the \textsc{KernelWrapper} consumes the chunk axes of $\operatorname{letters}(g_t)$ jointly while leaving every other temporal or spatial axis untouched.
{After unfolding the non-chunk axes into the batch dimension, the kernel is invoked once per non-chunked tensor element. The number of calls is}
\[
{\frac{N_{t-1}}{q_t} \;=\; N_t \;=\; \frac{E}{\prod_{t' \leq t} q_{t'}}.}
\]
Each call processes an input of chunk size $q_t$ and channel dim $d_t^\text{in}$ and produces an output of chunk size $1$ and channel dim $d_t^\text{out}$.
{Let $\mathsf{T}_K(q)$ be an upper bound on the per-call cost for both the encoder kernel and its corresponding decoder kernel. Assume the channel widths and number of interior layers are fixed independently of $q$, with bounds uniform across layers. If $\mathsf{T}_t$ denotes the arithmetic cost of encoder layer $t$, then}
\begin{equation}\label{eq:proof:layer_cost}
{\mathsf{T}_t \;\leq\; N_t \mathsf{T}_K(q_t).}
\end{equation}
{The corresponding decoder layer has the same bound, so summing both paths over all $G$ groups gives}
\[
{\mathsf{T}(\tensorseq) \;\leq\; 2\sum_{t=1}^{G} N_t \mathsf{T}_K(q_t).}
\]

\paragraph*{Step 3: Linear-kernel specialization via a geometric series.}
{For the linear kernel with no interior layer, the affine map costs $O(q)$. With a fixed number of interior layers of fixed width, the first and final dense maps cost $O(q)$ and the intermediate maps have constant cost. Thus $\mathsf{T}_K(q)=O(q)$ when the channel widths do not depend on $q$.}
{Substituting $\mathsf{T}_K(q)=O(q)$ into the total-cost bound gives}
\[
{\mathsf{T}(\tensorseq) \;\leq\; 2c_0\sum_{t=1}^{G} N_t q_t \;=\; 2c_0\sum_{t=1}^{G} N_{t-1},}
\]
{for a constant $c_0$ independent of $q$ and uniform across layers. The factor $q_t$ in the per-call cost cancels the $1/q_t$ in the call count. Since $q_t\geq 2$ for every group, $N_{t-1}\leq E/2^{t-1}$, and therefore}
\[
{\sum_{t=1}^{G} N_{t-1} \;\leq\; E\sum_{t=0}^{\infty}2^{-t} \;=\; 2E.}
\]
{Consequently, $\mathsf{T}(\tensorseq)\leq 4c_0E=O(E)$, proving Eq.~\ref{eq:complexity_linear}. With uniform $D_i=D$, this is $O(D^{\Ndim})$.}
\hfill\qedsymbol

\paragraph*{Remark: what the single bound specializes to.}
{For $\Ndim=1$ ($E=D$), this recovers the linear-in-$D$ bound of the original Kernel-U-Net~\citep{kernel_unet_you2024}.}

\subsection{Proof of Theorem~\ref{thm:permutation}}

The argument decomposes into the bijectivity of two maps, their composition, and a round-trip identity.

\paragraph*{Step 1: The mixed-radix reshape $\mathcal{R}$ is bijective.}
For each temporal and spatial axis $i \in \{1, \dots, \Ndim\}$, auto-factorization gives $D_i = \prod_{j=1}^{m_i} c_{i,j}$ \emph{exactly} (Section~\ref{sec:autofact}). When no exact factorization exists, the fall-back pads to a product $\geq D_i$, which Appendix~\ref{app:spec} treats separately.
Define the mixed-radix encoding $\rho_i : \mathbb{Z}_{D_i} \to \prod_{j=1}^{m_i} \mathbb{Z}_{c_{i,j}}$ by
\[
\rho_i(x_i) \;=\; (a_{i,1}, \dots, a_{i,m_i}) \quad\text{such that}\quad x_i = \sum_{j=1}^{m_i} a_{i,j} \prod_{j'>j} c_{i,j'},\qquad a_{i,j} \in \mathbb{Z}_{c_{i,j}}.
\]
$\rho_i$ is the standard mixed-radix bijection between $\mathbb{Z}_{D_i}$ and the Cartesian product of digit alphabets, and its inverse is the radix recomposition $\rho_i^{-1}(a_{i,1}, \dots, a_{i,m_i}) = \sum_j a_{i,j} \prod_{j' > j} c_{i,j'}$.
The aggregate map $\mathcal{R}$ acts as $\rho_1 \otimes \cdots \otimes \rho_\Ndim$ on the multi-index $(x_1,\dots,x_\Ndim)$, with $\mathrm{id}_B$ on the batch axis and $\mathrm{id}_C$ on the channel axis (both preserved unchanged by the reshape).
A finite Cartesian product of bijections is a bijection, so $\mathcal{R}$ is bijective with inverse $\mathcal{R}^{-1} = \rho_1^{-1} \otimes \cdots \otimes \rho_\Ndim^{-1}$ on the chunk axes and identities on $B, C$.

\paragraph*{Step 2: The permutation $\Pi_\sigma$ is bijective.}
{By the validity condition (Algorithm~\ref{alg:spec_parse}), the parse $(g_1, \dots, g_G)$ satisfies $\sum_{t=1}^{G}|g_t|=M$ and the multiset of emitted factor labels equals $\mathcal{A} \coloneqq \{(i,j) : 1 \leq i \leq \Ndim,\; 1 \leq j \leq m_i\}$ with no repeats and no omissions.}
This is exactly the condition for the assignment $\pi_\sigma : [M] \to [M]$, $r \mapsto $ (position of the $r$-th emitted label under the canonical enumeration of $\mathcal{A}$), to be a bijection of $[M]$, i.e.\ a permutation.
Its inverse $\pi_\sigma^{-1}$ sends each position back to the label it came from, $\pi_\sigma^{-1}(\pi_\sigma(r)) = r$, and is applied by \textsc{InversePermuteAndReshape} (Algorithm~\ref{alg:reshape}), which the decoder calls last (Algorithm~\ref{alg:kunv2_forward}).
The induced tensor map $\Pi_\sigma$ is an axis permutation: it reorders axes by $\pi_\sigma$, hence is bijective with inverse $\Pi_\sigma^{-1}$ (the permutation by $\pi_\sigma^{-1}$).
$\Pi_\sigma$ acts as the identity on the $B$ and $C$ axes by construction, since the spec language has no letter for them (Section~\ref{sec:prelim}).

\paragraph*{Step 3: $\Phi_\sigma = \Pi_\sigma \circ \mathcal{R}$ is bijective with the prescribed inverse.}
The composition of two bijections is a bijection, and a routine calculation gives
\[
\Phi_\sigma^{-1} \;=\; \mathcal{R}^{-1} \circ \Pi_\sigma^{-1},
\]
because
\[
(\mathcal{R}^{-1} \circ \Pi_\sigma^{-1}) \circ (\Pi_\sigma \circ \mathcal{R}) \;=\; \mathcal{R}^{-1} \circ (\Pi_\sigma^{-1} \circ \Pi_\sigma) \circ \mathcal{R} \;=\; \mathcal{R}^{-1} \circ \mathrm{id} \circ \mathcal{R} \;=\; \mathrm{id}.
\]
Inspection of Algorithm~\ref{alg:kunv2_forward} confirms that the decoder back-end applies exactly $\Pi_\sigma^{-1}$ (inverse permutation, line 16, through \textsc{InversePermuteAndReshape} of Algorithm~\ref{alg:reshape}) followed by $\mathcal{R}^{-1}$ (inverse reshape into the original $(D_1,\dots,D_\Ndim)$ shape), so the implemented decoder back-end matches the analytical inverse.

\paragraph*{Step 4: Round trip through the chunk layout.}
Let $F_\text{id}$ denote the pipeline in which the encoder front-end $\Phi_\sigma$ hands its chunk tensor to the decoder back-end $\Phi_\sigma^{-1}$ unchanged. Equivalently, the stack of \textsc{KernelWrapper} layers and the skip connections between them is replaced by the identity map on the chunk tensor. A single \textsc{KernelWrapper} cannot itself be the identity, since it changes the chunk shape, so the statement concerns only the reshape and permutation steps around the stack.
Then $F_\text{id} = \Phi_\sigma^{-1} \circ \Phi_\sigma = \mathrm{id}$ by the composition identity above.
For any input multi-index $(b, x_1, \dots, x_\Ndim, c)$, the element value at $(b, x_1, \dots, x_\Ndim, c)$ in $F_\text{id}(\tensorseq)$ equals the element value at the same multi-index in $\tensorseq$.
\hfill\qedsymbol

\subsection{Proof of Corollary~\ref{cor:compressibility}}

{Each encoder layer reduces the chunk factors in its parsed group to size $1$. Since a valid spec consumes every factor exactly once (proof of Theorem~\ref{thm:permutation}), after $G$ layers every temporal and spatial axis has size $1$, and the channel schedule gives the latent shape $(B,1,\dots,1,C_z)$. The decoder processes the groups in reverse order and restores each factor, so its output has shape $(B,D_1,\dots,D_\Ndim,C)$.}

\hfill\qedsymbol

\paragraph*{Remark on the auto-factorization fall-back.}
When $D_i$ admits no exact $m_i$-way factorization, the fall-back factorizes into integers whose product $\widetilde D_i \geq D_i$. The leading axis is then truncated back to $D_i$ at the decoder output (Appendix~\ref{app:spec}).
The bijection arguments above remain valid on the subspace $\mathbb{Z}_{D_i} \hookrightarrow \mathbb{Z}_{\widetilde D_i}$, and the round-trip identity holds on the truncated index range.

\section{Spec-Language Reference}\label{app:spec}

This appendix specifies the spec-string mini-language consumed by the \KUNv{} module.

\paragraph*{Alphabet.}
Tokens are lowercase ASCII letters (one per temporal or spatial axis) and the meta-characters \texttt{[} and \texttt{]} together with the decimal digits \texttt{0} to \texttt{9}.
The batch axis $B$ and channel axis $C$ have no letter and never appear in a spec (Section~\ref{sec:prelim}).
Because each temporal and spatial axis is named by a distinct lowercase letter, the $26$-letter alphabet bounds the spec language at $\Ndim \le 26$ axes.

\paragraph*{Grammar (BNF).}
A spec is a non-empty sequence of \emph{terms}. Each term is a \emph{letter} or a \emph{bracket group}, optionally followed by a repeat count.

\begin{verbatim}
<spec>        ::= <term>+
<term>        ::= <atom> <repeat>?
<atom>        ::= <letter> | "[" <inside> "]"
<inside>      ::= <term>+
<letter>      ::= "a" | "b" | ... | "z"
<repeat>      ::= <digit>+
<digit>       ::= "0" | "1" | ... | "9"
\end{verbatim}

Brackets may nest, and \texttt{<repeat>} attaches to the immediately preceding \texttt{<atom>}, so both \texttt{h3} and \texttt{[hw]3} are legal.

\paragraph*{Semantics: expansion.}
Expansion rewrites repeats by replicating the preceding atom $n$ times.
Examples:
\begin{center}\small
\begin{tabular}{l@{\quad$\to$\quad}l}
\texttt{h2w2hwl3}     & \texttt{hhwwhwlll} \\
\texttt{h2w2[hl2]wl}  & \texttt{hhww[hll]wl} \\
\texttt{[ab2]3}       & \texttt{[abb][abb][abb]} \\
\texttt{[hwl]hwl[hwl]} & \texttt{[hwl]hwl[hwl]} (no change) \\
\end{tabular}
\end{center}

\paragraph*{Semantics: parsing into groups.}
{After expansion, the parser returns an ordered list of groups $\bm g=(g_1,\ldots,g_G)$.}
A bare letter $\lambda$ emits a singleton group $g$ with $\operatorname{letters}(g) = \lambda$, and a bracket \texttt{[abc]} emits a joint group $g$ with $\operatorname{letters}(g) = \texttt{abc}$.
Each group will be consumed by exactly one encoder layer (Section~\ref{sec:encdec}).

\paragraph*{Validity.}
A spec is \emph{valid} for chunk multiplicities $\bm m = (m_1, \ldots, m_\Ndim)$ on a shape with axis letters $\Sigma = \{\lambda_1, \ldots, \lambda_\Ndim\}$ iff after expansion, the count of $\lambda_i$ across all groups equals $m_i$ for every $i$, and every letter in the expansion belongs to $\Sigma$.
{Equivalently, $\sum_{t=1}^{G}|g_t|=M=\sum_i m_i$ and the multiset of $\operatorname{letters}(g_t)$ over $\bm g$ equals $\{\lambda_i^{(m_i)}\}_i$.}
\texttt{AssignChunks} (Algorithm~\ref{alg:spec_parse}) raises if any per-letter chunk-factor queue under- or over-runs.

\paragraph*{Auto-factorization fall-back.}
\texttt{create\_chunk\_size\_raw} factorizes $D_i$ into $m_i$ factors $(c_{i,1}, \ldots, c_{i,m_i})$ minimising $\mathrm{std}(c_{i,j})$ (Eq.~\eqref{eq:autofact}).
When no balanced exact factorization of $D_i$ into $m_i$ positive integers exists, the procedure falls back to a \emph{ceiling-product} factorization: it relaxes the equality constraint to $\prod_j \xi_j \geq D_i$, picks the smallest such balanced integer tuple, and then truncates the surplus at the decoder output (\texttt{brute\_min\_score\_ge\_N} in \texttt{kun\_lib\_v2.py}, lines 101 to 190):
\begin{enumerate}
\item Set $\gamma = D_i^{1/m_i}$ and form the integer candidate window $[\lfloor \gamma \rfloor - \delta,\, \lceil \gamma \rceil + \delta]$ (default $\delta{=}2$).
\item Enumerate $m_i$-tuples $\bm\xi$ from the candidate window with $\prod_j \xi_j \geq D_i$.
\item Pick the tuple minimising the combined score below, whose $0.8$ weight on percentage over-shoot keeps the working volume close to $D_i$ rather than blindly balanced:
\begin{equation}\label{eq:autofact_score}
0.2 \cdot \mathrm{std}(\bm\xi) + 0.8 \cdot \frac{\prod_j \xi_j - D_i}{D_i}.
\end{equation}
\end{enumerate}
The fall-back produces $\widetilde D_i = \prod_j c_{i,j} \geq D_i$. The encoder operates on the inflated volume $\widetilde D_i$ and the leading-axis output is truncated back to $D_i$ at the decoder boundary.
The bijection arguments of Theorem~\ref{thm:permutation} continue to hold on the embedded subspace $\mathbb{Z}_{D_i} \hookrightarrow \mathbb{Z}_{\widetilde D_i}$ (the reshape part of its proof).

\paragraph*{Worked examples.}
With $(D_1, D_2, D_3) = (27, 64, 8)$ and $\bm m = (3, 3, 3)$:
\[
27 \to (3,3,3), \quad 64 \to (4,4,4), \quad 8 \to (2,2,2),
\]
all three factorizations exact.
With $(D_1, D_2) = (27, 17)$ and $\bm m = (3, 3)$:
\[
27 \to (3,3,3), \quad 17 \to (3,3,2) \text{ (no exact triple exists; product } 18 \geq 17\text{, fall-back).}
\]
A fall-back is triggered by the \emph{absence} of an exact factorization, not merely by an awkward-looking $D_i$: $16$ with $m_i = 3$ factorizes exactly as $(2,2,4)$, and the score of Eq.~(\ref{eq:autofact_score}) prefers it ($0.189$) over the over-shooting $(3,3,2)$ ($0.194$).
With the spec \texttt{[hwl]hwl[hwl]} and $\bm m = (3,3,3)$, the expansion is unchanged and parsing yields the five groups $(\texttt{hwl},\, \texttt{h},\, \texttt{w},\, \texttt{l},\, \texttt{hwl})$, i.e.\ five encoder layers. The count of each letter is $3$, matching $\bm m$.

\section{Dataset Construction}\label{app:data}

This appendix describes how we construct each of the 22 rows of Table~\ref{tab:bench_main} (Section~\ref{sec:data_models}). We first introduce the two synthetic families and then the real datasets. Table~\ref{tab:data_config} lists the shape and sample count of every row, and Table~\ref{tab:training_config} gives the training recipe shared by all rows.

\subsection{Data configuration}

Each row of Table~\ref{tab:bench_main} has its own tensor shape and its own amount of data. To make every row reproducible and to show how much data each model learns from, Table~\ref{tab:data_config} reports, for each row, the axis names, the shape, the size of the sample pool, the number of samples used, and the sizes of the train, validation and test splits. The sine rows use 1024 samples, the wavelet rows use their entire grid, and the real rows use between 272 and 1029 samples drawn from their pools.

We name axes by the letters of the spec strings and list them with the leading axis first, matching the shape. The leading axis represents time and is denoted \texttt{l}, except at rank 2, where it is denoted \texttt{t} and the second axis \texttt{v} indexes the variables. At rank 5, \texttt{w} is the fourth spatial axis and does not denote width. We denote the size of an axis by its capital letter (e.g., $L$ for \texttt{l}); Sections~\ref{sec:prelim}--\ref{sec:theory} write these sizes as $D_1, \ldots, D_\Ndim$. The pool is the total number of samples a real dataset provides; the $N_{\mathrm{sample}}$ samples we use are drawn from this pool and split into training, validation and test sets.

\begin{table}[h]
\centering\small%
\caption{Data configuration of every row of Table~\ref{tab:bench_main}: axes, shape, sample pool, samples used and split sizes. --: synthetic row, no fixed pool.}
\label{tab:data_config}
{\setlength{\tabcolsep}{4pt}%
\begin{tabular}{lllllll}
\toprule
$\Ndim$ & Row & Axes & Shape & Pool & $N_{\mathrm{sample}}$ & Train/Val/Test \\
\midrule
1 & \texttt{1d\_sine} & \texttt{l} & $(64)$ & -- & $1024$ & $717/102/205$ \\
2 & \texttt{2d\_sine} & \texttt{t, v} & $(64, 8)$ & -- & $1024$ & $717/102/205$ \\
3 & \texttt{3d\_sine} & \texttt{l, h, w} & $(64, 8, 8)$ & -- & $1024$ & $717/102/205$ \\
4 & \texttt{4d\_sine} & \texttt{l, x, y, z} & $(64, 8, 8, 8)$ & -- & $1024$ & $717/102/205$ \\
5 & \texttt{5d\_sine} & \texttt{l, w, x, y, z} & $(64, 8, 8, 8, 8)$ & -- & $1024$ & $717/102/205$ \\
\midrule
1 & \texttt{1d\_wavelet} & \texttt{l} & $(64)$ & -- & $300$ & $210/30/60$ \\
2 & \texttt{2d\_wavelet} & \texttt{t, v} & $(64, 16)$ & -- & $600$ & $420/60/120$ \\
3 & \texttt{3d\_wavelet} & \texttt{l, h, w} & $(64, 16, 16)$ & -- & $1026$ & $718/103/205$ \\
4 & \texttt{4d\_wavelet} & \texttt{l, x, y, z} & $(64, 16, 16, 16)$ & -- & $1008$ & $705/101/202$ \\
5 & \texttt{5d\_wavelet} & \texttt{l, w, x, y, z} & $(64, 16, 16, 16, 16)$ & -- & $990$ & $693/99/198$ \\
\midrule
1 & \texttt{1d\_burgers} & \texttt{l} & $(64)$ & $10000$ & $1024$ & $717/102/205$ \\
2 & \texttt{2d\_burgers} & \texttt{t, v} & $(64, 8)$ & $10000$ & $1024$ & $717/102/205$ \\
2 & \texttt{2d\_lorenz96} & \texttt{t, v} & $(64, 8)$ & $1024$ & $1024$ & $717/102/205$ \\
3 & \texttt{3d\_ns} & \texttt{l, h, w} & $(20, 8, 8)$ & $1200$ & $1024$ & $717/102/205$ \\
\midrule
1 & \texttt{1d\_ETTh1}, \texttt{1d\_ETTh2} & \texttt{l} & $(64)$ & $272$ & $272$ & $190/27/55$ \\
2 & \texttt{2d\_ETTh1}, \texttt{2d\_ETTh2} & \texttt{t, v} & $(64, 7)$ & $272$ & $272$ & $190/27/55$ \\
\midrule
3 & \texttt{3d\_geolife} & \texttt{l, h, w} & $(64, 8, 8)$ & $1024$ & $1024$ & $717/102/205$ \\
3 & \texttt{3d\_mnist} & \texttt{l, h, w} & $(20, 8, 8)$ & $10000$ & $1024$ & $717/102/205$ \\
\midrule
4 & \texttt{4d\_era5} & \texttt{l, x, y, z} & $(64, 13, 8, 8)$ & $1029$ & $1029$ & $720/103/206$ \\
4 & \texttt{4d\_kitti} & \texttt{l, x, y, z} & $(20, 8, 8, 8)$ & $363$ & $363$ & $254/36/73$ \\
\bottomrule
\end{tabular}}
\end{table}

\subsection{Synthetic: the sine field}\label{app:ds_sine}

The synthetic rows of Table~\ref{tab:bench_main} are drawn from two families: the \emph{sine field}, whose pattern is stationary, and the \emph{wavelet bank}, whose packet travels across the field. 
Both are generated from a seeded \texttt{numpy} RNG in \texttt{experiments\_code/data.py}, so a (seed, shape, {window count}) triple reproduces a pool exactly. Neither family is stored in the repository.
Both families share the time axis of length $64$. A sine row holds $1024$ samples, and a wavelet row uses its entire grid of $300$ to $1026$ samples; the wavelet rows use $16$ cells per spatial axis instead of $8$ so that the packets are not aliased (\apxsec{app:ds_wavelet}). Whether the pattern moves is therefore the main difference between a sine row and the corresponding wavelet row, but not the only one. Including both families is deliberate: a stationary field can be completed by continuing a per-position pattern, whereas a travelling packet cannot be completed without recovering its velocity from the visible half.

Each sample $\tensorseq^{(r)} \in \R^{D_1 \times \cdots \times D_\Ndim}$ is a sum of $P$ sinusoids evaluated on the normalised grid $u_i = x_i / D_i$, $x_i \in \{0, \ldots, D_i - 1\}$:
\begin{equation}\label{eq:sine_gen}
\tensorseq^{(r)}[x_1, \ldots, x_\Ndim]
= \sum_{p=1}^{P} a_p^{(r)} \sin\!\Big( 2\pi \sum_{i=1}^{\Ndim} \omega_{p,i}^{(r)} \frac{x_i}{D_i} + \phi_p^{(r)} \Big),
\end{equation}
where, for each sample, we draw independently the component count $P \sim \mathcal{U}\{1,2\}$ (a fair coin between a single sinusoid and a superposition of two), amplitude $a_p \sim \mathcal{U}(0.8, 1.2)$, integer frequency $\omega_{p,i} \sim \mathcal{U}\{1, 2\}$ per axis, and phase $\phi_p \sim \mathcal{U}(0, 2\pi)$.
The drawn frequencies are then multiplied by the $0/1$ axis mask of the sample\textquoteright s category (\apxsec{app:ds_strat}), so that $\omega_{p,i} = 0$ on every axis outside its support.
Because the frequencies are integers on the normalised grid, every sample is exactly periodic on that grid, and the masked half is a deterministic function of the visible half. The task therefore has an exact solution, and a model's error measures how well it recovers that map rather than how well it guesses.
The generator always draws the full two triples $(a, \omega, \phi)$ and zeroes the amplitude of the unused one when $P = 1$, so neither the draw order nor the pool depends on the coin flip.
 We use the same parameter distribution for every fold.

\paragraph*{Shapes and budget.}
The leading axis is time, with length $64$, and the masked half consists of its last $32$ entries at every rank.
The per-rank shapes are $(64)$, $(64, 8)$, $(64, 8, 8)$, $(64, 8, 8, 8)$ {and $(64, 8, 8, 8, 8)$}, i.e., each added dimension is a spatial axis of $8$ cells.
The benchmark (Table~\ref{tab:bench_main}) draws $N_{\mathrm{sample}} = 1024$ samples at every rank $\Ndim = 1, \ldots, 5$ and splits them $0.7/0.1/0.2$ into training, validation and test sets, stratified by category (\apxsec{app:ds_strat}) and redrawn for each seed (Table~\ref{tab:data_config}). The cost measurements of Table~\ref{tab:complexity} and Fig.~\ref{fig:cost} use these same runs, so only the input volume changes from one rank to the next.
The field is $z$-scored with a single $(\mu, \sigma)$ pair per dataset, fitted \emph{on the training fold only} and applied unchanged to validation and test.

\begin{figure*}[!t]
\centering
\includegraphics[width=0.72\textwidth]{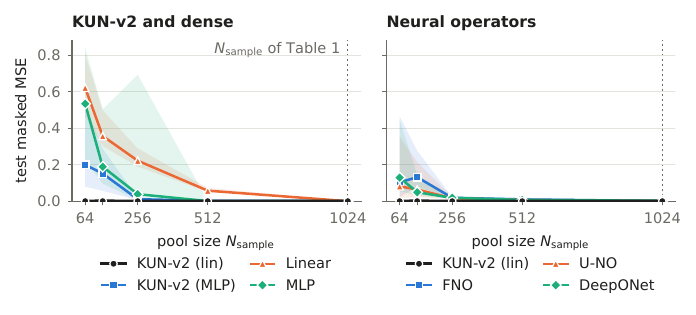}
\caption{Test masked MSE on the 1D sine dataset against the pool size $N_{\mathrm{sample}}$.
The panels group the seven models by family, and \KUNv{} with the linear kernel (black) is repeated in each as the reference.
Line: geometric mean over three seeds.
Band: range over the seeds.
Dashed line: $N_{\mathrm{sample}} = 1024$, the pool size of Table~\ref{tab:bench_main}.
Linear axes, lower is better.}
\label{fig:sine_size}
\end{figure*}

\paragraph*{Sample count.}
The sine rows have no fixed pool, so their sample count is ours to choose. If it were too small,  the comparison could be decided by which baselines run out of data rather than by model quality.
To choose it, Fig.~\ref{fig:sine_size} trains seven models on the 1D sine dataset with increasingly large pools.
\KUNv{} with the linear kernel is accurate at every pool size, whereas the baselines continue to improve up to the largest pool.
The pools contain $N_{\mathrm{sample}} = 64$ to $1024$ samples, with the same stratified $0.7/0.1/0.2$ folds, three seeds, and one recipe for all models ($500$ epochs, early stopping after $50$, constant learning rate $5 \times 10^{-4}$).
Two observations summarise the result.
At the smallest pool, \KUNv{} with the linear kernel stays below $2 \times 10^{-4}$, while every baseline lacks data, with a test masked MSE between $0.081$ (U-NO) and $0.62$ (Linear).
Between $N_{\mathrm{sample}} = 512$ and $1024$, FNO and U-NO still improve by about $9\times$.
We therefore use the largest pool, $N_{\mathrm{sample}} = 1024$, at every rank, so that the comparison is not decided by baselines that lack data.

\subsection{Synthetic: the wavelet bank}\label{app:ds_wavelet}

A wavelet-bank sample is a single wavelet packet sweeping across the field along a spatial direction. Let $\psi$ be a mother wavelet, $T$ the window length, and $x_1, \ldots, x_n$ the spatial indices. Then
\begin{equation}\label{eq:wavelet_gen}
f(t, x_1, \ldots, x_n) = \psi\!\Big( \frac{\delta(t, \bm{x})}{\sigma} \Big),
\quad
\delta = \Big\langle p(\bm{x}) - b(t) \Big\rangle,
\quad
p(\bm{x}) = \sum_{j=1}^{n} w_j \frac{x_j}{D_j},
\quad
b(t) = b_0 + u \frac{t}{T},
\end{equation}
where $\langle \cdot \rangle$ wraps its argument into $[-\tfrac12, \tfrac12)$, $\bm{w} \in \{0,1\}^n$ selects the direction of travel, and $u = \pm 1$ is the signed speed, corresponding to one traversal of the period per window.
The crest is therefore a straight line in the $(t, \bm{x})$ plane: over one window it sweeps exactly one period along $\bm{w}$, in the direction given by the sign of $u$.
Masking the second half of the time axis turns this into ``observe the packet for half a window and predict where it goes next'', which cannot be solved without reading its velocity off the visible half.

\paragraph*{Groups and the translation grid.}
A \emph{group} is a triple (wavelet, direction, sign of $u$). Within a group, the only free parameter is the offset $b_0$, taken on a grid of $100$ equally spaced points per period. Rank $\Ndim = 2$ uses all $100$ points, and ranks $3$, $4$ and $5$ use the middle $57$, $24$ and $11$ points, respectively.
We separate spacing from count deliberately. Spacing determines how close the nearest training window is to a given test window, i.e., the nearest-neighbour coverage that decides whether copying outperforms extrapolating; count determines the runtime. At a spacing of $1/100$ of a period, copying the nearest training window yields an error of a few per cent for the smoothest members of the bank. This is a meaningful baseline, but it is not a duplicate of the test window. Denser grids would make it one.
Directions are the non-empty subsets of the spatial axes: $X$ alone at $\Ndim = 2$, the $3$ subsets of $\{X, Y\}$ at $\Ndim = 3$, the $7$ of $\{X, Y, Z\}$ at $\Ndim = 4$ and the $15$ of four axes at $\Ndim = 5$. The category masks of the sine family are built in a similar way, from the subsets of all axes, time included.
With three mother wavelets and two signs that is $6$, $18$, $42$ {and $90$} groups at $\Ndim = 2, 3, 4, {5}$.
The pools therefore contain $N_{\mathrm{sample}} =600$, $1026$, $1008$ {and $990$} samples, so that every rank holds about a thousand windows while the spacing stays $1/100$ of a period. The wavelet rows of Table~\ref{tab:bench_main} are trained and evaluated on these pools under the same $0.7/0.1/0.2$ split (Table~\ref{tab:data_config}).

\paragraph*{Mother wavelets and scale.}
The bank contains \texttt{ricker}, \texttt{gauss1} and \texttt{db4}. The first two are analytic, while \texttt{db4} has no closed form and is computed by the cascade algorithm from the Daubechies scaling filter, which \texttt{data.py} obtains by spectral factorisation rather than a hard-coded table (the coefficients agree with the published values to $\sim 10^{-13}$, and the self-test checks $\sum h = \sqrt{2}$, orthogonality and four vanishing moments).
\texttt{db4} is the only asymmetric member and is included specifically to close the ``mirror the visible half'' shortcut that the symmetric wavelets leave open.
Each wavelet has two landmark lobes at $z = \pm z_{\mathrm{land}}$, and we set the scale from them as $\sigma = \mathrm{frac} / (2 z_{\mathrm{land}})$, so that the significant support occupies a fixed \emph{fraction of one period} rather than a fixed number of cells, which makes the family self-similar across ranks. On a $64$-cell axis, this reproduces the reference scales: \texttt{ricker} has $z_{\mathrm{land}} = 1.73$ and $64\sigma = 3.01$ cells, \texttt{gauss1} has $1.00$ and $3.20$, and \texttt{db4} has $1.02$ and $5.00$.

\paragraph*{Resolution.}
The spatial axes of this family have $16$ cells, where the sine rows use $8$.
With integer direction weights, the number of distinct phase samples per period equals the length of the shortest spatial axis along the direction of travel. An $8$-cell axis therefore provides only $8$ samples to cover all significant lobes of the packet, which suffices for \texttt{gauss1}, is marginal for \texttt{ricker} and causes aliasing for \texttt{db4}.
With $16$ cells, every member of the bank has at least four samples per lobe. We increased all four ranks together, so the ``only the rank changes'' comparison across $\Ndim = 2, \ldots, {5}$ remains valid.

\paragraph*{The $\Ndim = 1$ row is the static counterpart.}
Rank $1$ has no spatial axis, so Eq.~\eqref{eq:wavelet_gen} degenerates, since there is no direction to travel along. The 1D wavelet dataset is therefore the \emph{static} member of the family,
\begin{equation}\label{eq:wave_static_gen}
f(t) = \psi\!\Big( \frac{t - b}{a} \Big),
\end{equation}
with the same three mother wavelets and $b$ drawn on the same kind of grid: $100$ points spanning that wavelet's own admissible interval $[b_{\mathrm{lo}}, b_{\mathrm{hi}}]$, all of which are used, giving $N_{\mathrm{sample}} = 3 \times 100 = 300$ samples.
The interval is fixed by the wavelet's own lobes rather than chosen: at $b_{\mathrm{lo}}$ the mask boundary falls in the centre of the final lobe, so the visible half shows nearly the whole packet. At $b_{\mathrm{hi}}$ it falls in the centre of the first lobe, so nearly all of the packet is hidden. Sweeping $b$ therefore sweeps the difficulty, and this axis is built into the data instead of being left to a random draw.
Because the packet does not move, this row shares the training recipe and the mask rule with the other {four} rows but \emph{not} the generator. It reports how the same models behave at rank $1$, and it is not part of the ``only the rank changes'' comparison.

\paragraph*{Training budget.}
The wavelet rows use the protocol of every other row (Table~\ref{tab:training_config}): $500$ epochs with early stopping, a constant learning rate of $5 \times 10^{-4}$ and batch size $16$, for \KUNv{} and the baselines alike.

\subsection{Stratified folds on the synthetic rows}\label{app:ds_strat}

\paragraph*{Categories.}
Both synthetic pools are constructed on designed grids, and every sample has a known category.
A sine sample's category is its frequency support, i.e., the subset of axes along which the field is allowed to vary ($2^\Ndim$ subsets at rank $\Ndim$). The generator assigns categories round-robin, placing sample $s$ in category $s \bmod 2^\Ndim$.
A wavelet-bank sample's category is its sub-family (wavelet, direction), corresponding to the groups of \apxsec{app:ds_wavelet} with the two signs of $u$ merged. On the static 1D wavelet dataset, the category is the mother wavelet.
Category membership is therefore a closed-form function of the sample index, so a split can be computed without generating the data, and it is identical for every model on a row.

\paragraph*{How the folds are cut.}
Within each category, we shuffle the members with a fixed seed and deal them into train, validation and test in the proportion $0.7/0.1/0.2$, with at least one sample per fold.
On the wavelet rows, the categories are dealt in rotation, so every fold receives the floor or the ceiling of its proportional share of every category.
Burgers, Lorenz-96, Navier--Stokes, ETT and Moving MNIST have no categories and keep the random split.
The trajectory rows use a leak-free split of non-overlapping windows taken at a fixed stride and cut $0.7/0.1/0.2$.

\paragraph*{Why.}
The default split is a single unstratified random permutation of the pool.
This is harmless for a large pool of interchangeable samples but fails for a pool spread over many small categories.
On the 5D sine dataset at $N_{\mathrm{sample}} = 1024$, an unstratified split placed between $0$ and $6$ samples of each of the $32$ categories into the validation fold, with one category absent and five represented by a single sample.
The validation fold selects the reported epoch and the reported configuration, so an unstratified split selects both by whichever categories happened to land in it, and a per-category test error based on one or two samples is noise.
Stratification ensures that every fold contains every category in the same proportion, so both the epoch choice and the per-category errors reflect the whole family.

\subsection{PDE and real-world datasets}\label{app:ds_real}

\paragraph*{Burgers and Navier--Stokes.}\label{app:ds_pde}

The two Burgers rows are derived from the 1D Burgers solutions of PDEBench \citep{pdebench_takamoto2022} at viscosity $\nu = 0.01$: $10000$ periodic solutions on $1024$ grid points over $201$ time steps, $t = 0, 0.01, \ldots, 2$.
Taking every third step from $t = 0$ yields $64$ frames, and averaging the grid into $8$ equal cells turns each solution into a $(64, 8)$ (time, cell) field.
Many solutions settle early and leave a nearly constant masked half, so the pool retains the $1024$ solutions that change most in \emph{both} halves (score: the smaller of the two halves\textquoteright{} standard deviation over time, averaged over the cells).
The 2D Burgers dataset consists of these fields, and the 1D Burgers dataset takes from each field the single cell that changes most in both halves, giving shape $(64)$.
The 3D Navier--Stokes dataset is the fixed-forcing Navier--Stokes family from the reference Fourier-Neural-Operator release \citep{fno_li2021}, converted to the repository's $(N, \text{shape})$ float32 layout and pooled to the benchmark shape of its rank.
Windows are independent solutions rather than overlapping slices of a single
trajectory, so a per-window split leaks nothing and requires no group handling.
Navier--Stokes carries $20$ frames rather than $64$, which is a property of the
source rather than a choice; since $20 = 2 \cdot 2 \cdot 5$ factorises for $\bm m = (3,3,3)$,
the spec strings remain those of the paper.

\paragraph*{Lorenz-96.}\label{app:ds_lorenz96}
The 2D Lorenz-96 dataset is generated from the Lorenz-96 system \citep{lorenz96_lorenz1996}, $\mathrm{d}X_k/\mathrm{d}t = (X_{k+1} - X_{k-2})\,X_{k-1} - X_k + F$, with $K_{\mathrm{L96}} = 8$ variables on a ring (indices modulo $K_{\mathrm{L96}}$) and forcing $F = 8$, a standard chaotic test system.
Each of the $1024$ trajectories starts at $X = F$ plus unit Gaussian noise, is integrated with fourth-order Runge--Kutta at step $0.01$ for $20$ time units to reach the attractor, and is then recorded every $0.02$ time units for $64$ steps, yielding a $(64, 8)$ (time, variable) field.
At this setting, the leading Lyapunov exponent is $\lambda_1 \approx 1.59$, so the masked half ($32$ steps, $0.64$ time units) spans about one Lyapunov time: long enough that copying the visible half fails, yet short enough that the masked half remains predictable.
The generator verifies that $\lambda_1 > 0$ before writing the pool. The field is standardised with one mean and standard deviation shared by all variables.

\paragraph*{ERA5.}\label{app:ds_era5}
The 4D ERA5 dataset is ERA5 reanalysis \citep{era5_hersbach2020} read from the
public WeatherBench~2 release \citep{weatherbench2_rasp2024} as a (time, pressure level, latitude, longitude)
tensor of shape $(64, 13, 8, 8)$.
The pool used in this paper holds all seven multi-level
variables, $T = 64$, and windows drawn at random over the whole record rather
than from a single contiguous block, giving $7 \times 147 = 1029$ windows. No two windows, whether of the same variable or of different ones, share a time step. Each seed shuffles the $1029$ windows afresh and splits them into $720$ train, $103$ validation and $206$ test windows (Table~\ref{tab:data_config}). Since the windows share no time step, the split needs no grouping by variable or by date.
The thirteen levels are standardised independently.
Since $13$ is prime, the chunk factorisation pads to $16$ and truncates at the
decoder, exactly as the seven ETT variates already do (\apxsec{app:spec}).

\paragraph*{ETT.}\label{app:ds_ett}
ETTh1 and ETTh2 \citep{informer_zhou2021} enter at two ranks from the same
committed CSV, windowed at a stride equal to the sequence length.
The $\Ndim = 1$ rows forecast the \texttt{OT} column alone at shape $(64)$, whereas the
$\Ndim = 2$ rows take all seven variables jointly at shape $(64, 7)$ and
standardise each variable separately.

The default 2D spec is \texttt{vvvttt} (the three variate chunks first, then the three temporal ones).
On both 2D ETT rows, Table~\ref{tab:bench_main} reports \texttt{tttvvv} instead (time first, Table~\ref{tab:kun_spec_real}).

\paragraph*{Moving MNIST.}\label{app:ds_mnist}
The 3D Moving MNIST dataset is the original Moving-MNIST benchmark \citep{moving_mnist_srivastava2015}, i.e., $10{,}000$
sequences of $20$ frames showing two bouncing digits on a $64 \times 64$ canvas,
pooled to $(20, 8, 8)$. It is the same file that the video-prediction literature
evaluates on.
As with Navier--Stokes, the $20$-frame length belongs to the source and
factorises for $\bm m = (3,3,3)$.

\paragraph*{GeoLife.}\label{app:ds_traj}
The paper's $\Ndim$ counts tensor rank, so a coordinate list cannot enter a
rank-$3$ or rank-$4$ cell as it stands.
Both trajectory sources are therefore rasterised into fields, and masked-half completion
on the field \emph{is} trajectory forecasting.
GeoLife 1.3 \citep{geolife_zheng2010} ships $182$ users and $18{,}670$ raw GPS
logs.
At each of the $T$ steps the point (longitude, latitude) becomes a Gaussian blob
on an $R \times R$ grid, and altitude becomes that blob's amplitude, so position
survives as \emph{where} the blob sits and altitude as \emph{how bright} it is.
Each window is centred on its own mean (longitude, latitude) and scaled
isotropically so that the longer axis spans the grid with a margin: isotropic
scaling preserves the shape of the path, and per-window scaling ensures that a $60$\,m
walk and a $5$\,km drive both fill the canvas.
Altitude is mapped through a fixed metre window around the window mean, so
amplitude stays comparable across samples.
The benchmark row reads the $R = 16$ cache at a spatial stride of $2$, giving
shape $(64, 8, 8)$.

\paragraph*{KITTI.}
KITTI Tracking \citep{kitti_geiger2012} ships $21$ training sequences of
per-frame object boxes.
Each frame of 3D boxes is rasterised into an ego-centric voxel grid whose cell
value is the fraction of that cell's volume covered by any box, so position
enters through \emph{which} voxels are occupied and heading $\theta$ through the
\emph{orientation} of the occupied slab.
In KITTI camera coordinates, $x$ points right, $y$ down and $z$ forward.
A box is placed by its bottom centre $(x,y,z)$ and turned by $\theta$ about $y$.
The benchmark row uses $R = 8$ and $T = 20$, giving shape $(20, 8, 8, 8)$.
The sequences are cut into non-overlapping $20$-frame windows (stride $20$), $363$ in all.

\makeatletter
\setlength{\@fptop}{0pt}
\setlength{\@fpsep}{12pt plus 2fil}
\setlength{\@fpbot}{0pt plus 1fil}
\makeatother
\section{Models and Experimental Settings}\label{app:impl}

\subsection{Implementation and training recipe}\label{app:impl_recipe}

\paragraph*{Codebase.}
\KUNv{} is implemented in PyTorch~\citep{pytorch_paszke2019} as a single self-contained module that serves every $\Ndim \in \{1,\ldots,5\}$ used in the paper.
The encoder/decoder, spec parser, auto-factorization, and the kernels all live in the same module.
Each run is specified by a YAML config that records the shape, $\bm m$, the spec string, the kernel and the training hyperparameters.
A per-cell training engine consumes the config, and a sweep orchestrator deterministically expands sweep specifications into per-run configs.
Every run writes one JSON record with its resolved config, its parameter count, its per-epoch history and its per-category test error.
The config covers the data (shape, spec, $\bm m$), the model (depth, widths, kernel) and the training (learning rate, epoch budget, seed).
The tables of this paper are generated from these records rather than transcribed.

\paragraph*{Training settings.}
A comparison is fair only if every model is trained identically, so that a difference in error reflects the model rather than its training. Table~\ref{tab:training_config} therefore lists the settings that every cell of Table~\ref{tab:bench_main} shares.
All learned cells share one protocol: at most $500$ epochs, early stopping after $100$ epochs without improvement on the validation error, a $60$-minute training budget per run, and a constant learning rate.
The scheduler is cosine annealing from the initial rate to a floor. A \emph{constant} rate means the floor equals the initial rate.

\begin{table}[h]
\centering\small%
\caption{Training settings of the cells of Table~\ref{tab:bench_main}.}
\label{tab:training_config}
\begin{tabular}{ll}
\toprule
\textbf{Parameter} & \textbf{Value} \\
\midrule
Optimizer & AdamW~\citep{adamw_loshchilov2019} ($\beta_1{=}0.9$, $\beta_2{=}0.999$, $\varepsilon{=}10^{-8}$) \\
Learning rate & $5\times10^{-4}$, constant \\
Weight decay & $1\times10^{-4}$ \\
Gradient clipping & global $\ell_2$ norm $\tau = 1.0$ \\
Epochs & $500$; early stopping, patience $100$; $60$ min per run \\
Batch size & $16$ \\
Loss & masked MSE on $\Omega_m$ (Eq.~\eqref{eq:masked_mse}) \\
Data & $N_{\mathrm{sample}}$ samples per dataset, per row in Table~\ref{tab:data_config} \\
Split &  $0.7/0.1/0.2$ train/validation/test, redrawn per seed \\
Normalisation & $z$-scoring fitted on the training fold only \\
Hidden width & per model, Table~\ref{tab:model_config} \\
Model selection & test masked MSE at the epoch the validation fold selects \\
Seed & $2026$, $2016$, $2006$ \\
Hardware & single NVIDIA A100 (Google Colab) \\
\bottomrule
\end{tabular}
\end{table}

\paragraph*{Samples and splits.}
Row by row, Table~\ref{tab:data_config} gives the tensor shape, the number of samples $N_{\mathrm{sample}}$ and how they split.
Each row's $N_{\mathrm{sample}}$ samples are split $0.7/0.1/0.2$ train/validation/test, with a fresh draw per seed. Where a dataset offers a pool of windows, the samples are drawn from it, and its size is listed alongside. On the ETT rows, GeoLife, ERA5 and KITTI the pool holds exactly $N_{\mathrm{sample}}$ windows, so all of them are used.
$N_{\mathrm{sample}} = 1024$ holds for eleven of the $22$ rows (every sine row, the two Burgers rows, Lorenz-96, Navier--Stokes, GeoLife and Moving MNIST). The wavelet rows use $300$ to $1026$ samples, the ETT rows all $272$ windows, ERA5 all $1029$ and KITTI all $363$.
The synthetic rows are split with the stratified folds of \apxsec{app:ds_strat}.

\paragraph*{Standardisation.}
Each dataset is $z$-scored by statistics fitted \emph{on the training fold only} and applied unchanged to validation and test.
Most datasets use a single $(\mu, \sigma)$ pair. The exceptions are those whose second axis carries incommensurable physical units, which are standardised per index along that axis: ETT (seven variables) and ERA5 (thirteen pressure levels, where temperature varies by more than a hundred kelvin across the column).
Every run record stores which of the two it used and how many statistics were fitted.

\paragraph*{Seeds.}
Each run seeds two random number generators with its seed, one for the data generator and the split and one for the model initialisation and the randomness of training. The split of a seed is shared by every model compared on a dataset.
Each cell of Table~\ref{tab:bench_main} is the mean over seeds $2026$, $2016$ and $2006$ of one fixed configuration, with one standard deviation as a small grey subscript. Each seed draws its own split.

\subsection{Model configurations}\label{app:impl_models}

The models of Tables~\ref{tab:bench_main} and~\ref{tab:extra_baselines} read a rank-$\Ndim$ tensor in different ways and run at different sizes, and both factors matter when judging a comparison. Table~\ref{tab:model_config} therefore gives for each column how it reads the tensor, its architecture, the widths it ran at and the ranks it enters.
In the table, $E$ denotes the number of cells per sample and $d_{\mathrm{hid}}$ the hidden width; for \KUNv{}, $d_1 = \cdots = d_{G-1} = d_{\mathrm{hid}}$. The Params column lists the settings that fix the parameter count.

\begin{table*}[p]   %
\centering\small%
\caption{Model configurations in Table~\ref{tab:bench_main} and Table~\ref{tab:extra_baselines}. ``Per row'': the width is picked on each row as in Table~\ref{tab:width_pick}.}
\label{tab:model_config}
\setlength{\tabcolsep}{3pt}

\begin{tabular}{@{}>{\raggedright\arraybackslash}p{0.125\textwidth}l>{\raggedright\arraybackslash}p{0.25\textwidth}>{\raggedright\arraybackslash}p{0.28\textwidth}>{\raggedright\arraybackslash}p{0.215\textwidth}@{}}
\toprule
Model & $\Ndim$ & Input & Architecture & Params \\
\midrule
\KUNv{} & $1$--$5$ & axes factorised into chunks; the spec orders and groups the reductions & kernel reductions, mirrored decoder, U-Net skips; $1$ or $3$ residual modules; linear or linear--ReLU--linear kernel & $d_{\mathrm{hid}} = 128$; $m_i = 3$ chunks per axis \\
FNO & $1$--$5$ & field on its grid & $4$ Fourier layers, modes truncated to at most half of each axis & $d_{\mathrm{hid}} = 32$ or $8$, per row; modes $16$ in time, $4$ elsewhere \\
U-NO & $1$--$5$ & field on its grid & $5$ Fourier layers in a U shape, grid coarsened then restored; modes as FNO & $d_{\mathrm{hid}} = 32$ or $8$, per row; widths $(1, 2, 2, 2, 1) \times d_{\mathrm{hid}}$ \\
DeepONet\newline (Table~\ref{tab:extra_baselines}) & $1$--$5$ & branch: flattened field; trunk: coordinates & two ReLU nets joined by a dot product & latent $d_{\mathrm{hid}} = 128$ ($64$ KITTI, $32$ at $\Ndim = 5$); $3$ hidden layers \\
Linear & $1$--$5$ & flattened field & one dense map from the field to the field & $E^2 + E$ parameters; OOM at $\Ndim = 5$ \\
MLP & $1$--$5$ & flattened field & two dense maps with a GELU between them & $E \to E \to E$; $2E^2 + 2E$ parameters; OOM at $\Ndim = 5$ \\
PatchTST & $1$--$2$ & patches of $16$ time steps, all channels jointly & RevIN, Transformer encoder & $d_{\mathrm{hid}} = 128$; $2$ blocks, $8$ heads, feed-forward $2d_{\mathrm{hid}}$; dropout $0.1$ \\
Time-\newline Machine & $1$--$2$ & visible half, one variate at a time & RevIN, four Mamba blocks at two scales; forecasts the masked half & $d_{\mathrm{hid}} = 176$ at $\Ndim = 1$, $256$ at $\Ndim = 2$; second scale $d/4$; state $256$ \\
SwinIR\newline (Table~\ref{tab:extra_baselines}) & $2$ & field as an image & residual groups of Swin blocks & $d_{\mathrm{hid}} = 60$; $4 \times 6$ blocks, $6$ heads; window $4$ \\
nnU-Net\newline (Table~\ref{tab:extra_baselines}) & $1$--$3$ & field on its grid & the U-Net-4D network with the convolution of the row\textquoteright s rank & as U-Net-4D \\
PredRNN,\newline ConvLSTM\newline(Table~\ref{tab:extra_baselines}) & $3$ & video $(L, H, W)$ & convolutional recurrent cells; masked half rolled out, no teacher forcing & $d_{\mathrm{hid}} = 128$ ($32$: PredRNN, 3D wavelet); $4$ layers, filter $5$ \\
SimVP & $3$ & video $(L, H, W)$ & IncepU: spatial encoder, temporal translator, spatial decoder & $d_{\mathrm{hid}} = 128$; temporal hidden $8d_{\mathrm{hid}}$; $4$ spatial, $8$ temporal blocks \\
Earthformer & $3$ & video $(L, H, W)$ & cuboid-attention encoder--decoder & $d_{\mathrm{hid}} = 64$; $4 + 4$ layers, $4$ heads; $6.6$M parameters \\
VideoMamba & $3$ & video, one token per pixel ($2 \times 2$ on $16 \times 16$ frames) & bidirectional Mamba, linear head per token & $d_{\mathrm{hid}} = 192$; one block \\
SwiFT & $4$ & field $(L, X, Y, Z)$ & 4D Swin transformer & $d =$ $192$; $2 \times 2$ blocks; $3$ and $6$ heads \\
Mamba-4D & $4$ & field as a 4D point set & Mamba-4D, one reduced Mamba stage & $d_{\mathrm{hid}} = 256$; one block; $2.0$M params \\
U-Net-4D & $4$ & field on its grid & nnU-Net U-Net with 4D convolutions & $\leq 5$ stages; $d_{\mathrm{hid}} = 32$ doubling to $\leq 320$ \\
Zero, Last, Copy & $1$--$5$ & -- & predict zero, repeat the last visible slice, paste the visible input & -- \\
\bottomrule
\end{tabular}

\end{table*}

\paragraph*{Baseline implementations.}
Every learned baseline wraps a published reference implementation rather than re-implementing it.
PatchTST comes from the Time-Series-Library~\citep{timesnet_wu2023}.
ConvLSTM, PredRNN and SimVP come from OpenSTL~\citep{openstl_tan2023}, whose Apache-licensed ports are the maintained versions of the original Theano and unlicensed author code.
FNO and U-NO come from \texttt{neuraloperator}~\citep{neuralop_kovachki2023}, DeepONet from DeepXDE~\citep{deepxde_lu2021}, the library of its authors.
TimeMachine, Earthformer, SwinIR, VideoMamba, SwiFT and Mamba-4D come from their authors' repositories, checked out at a fixed commit.
nnU-Net and the U-Net-4D come from \texttt{dynamic-network-architectures}~\citep{dna_dkfz}, the network library of nnU-Net, in a fork that adds 4D convolutions~\citep{unet4d_rahlfs2026}.
The settings of the baselines other than FNO and U-NO come from an empirical search over about ten configurations per model. Only the chosen settings were kept, and Table~\ref{tab:model_config} lists them.
The only code written for this paper is the shape adapter that maps its $(B, D_1, \ldots, D_\Ndim, C)$ contract onto each library's expected layout, together with a linear output head where the original model has none (VideoMamba, SwiFT) and replacements of compiled kernels by the same computation in plain PyTorch (TimeMachine, VideoMamba, Mamba-4D).
The Linear and MLP columns are the exception: we implemented them for this paper as dense channel-mixing controls whose cost grows as $O(E^2)$.
Linear is a full $E \times E$ matrix, and MLP consists of two such $E \times E$ maps with a GELU between them, $E \to E \to E$ as in Table~\ref{tab:model_config}.
Both differ from the channel-\emph{independent} Linear of \citet{nlinear_zeng2023}, whose parameter count does not grow with the field at all.

\paragraph*{\KUNv{}.}
The constraint that ties $\bm m$ to the spec is: $m_i$ equals the count of axis-letter $i$ in the spec string.
The kernel is either a single linear map or a linear--ReLU--linear map with one hidden layer. With the single linear map the whole model is affine, and $12$ of the $22$ \KUNv{} cells of Table~\ref{tab:bench_main} are affine.
The interior width of the MLP kernel is fixed, equal to $d_{\mathrm{hid}}$, so Theorem~\ref{thm:complexity} applies. The three-block models stack their blocks with the identity shortcut of Section~\ref{sec:encdec}.
 On every row, the \KUNv{} entry is the candidate of Table~\ref{tab:kun_pick} with the lowest validation error, or a spec from Table~\ref{tab:kun_spec_real}, where it is marked ${}^\S$.

\subsection{Cost measurement: Table~\ref{tab:complexity} and Fig.~\ref{fig:cost}}\label{app:impl_cost}
Table~\ref{tab:complexity} and Fig.~\ref{fig:cost} are derived from the sine runs of Table~\ref{tab:bench_main} themselves. They use the same $N_{\mathrm{sample}} = 1024$ samples, split, protocol and three seeds as those runs, and no separate cost run is performed.

\paragraph*{Data.}
To isolate the effect of the rank on the cost, only the input volume should change from one rank to the next. The five sine rows meet this condition. They share the sample count, the split and the recipe, and Table~\ref{tab:per_nd} gives their shapes and default specs: the leading axis is time and every spatial axis has length $8$, so $E = 64$, $512$, $4{,}096$, $32{,}768$ and $262{,}144$. The axis letters of the table name the axes of the shape in order, and the specs write them in lowercase.
We exclude the wavelet rows because their spatial axes have $16$ cells and their sample count $N_{\mathrm{sample}}$ differs across ranks.

\begin{table}[h]
\centering\small%
\caption{Shapes and default \KUNv{} specs of the sine rows.}
\label{tab:per_nd}
\begin{tabular}{lllll}
\toprule
$\Ndim$ & axis letters & shape & spec & $\bm m$ \\
\midrule
1 & \texttt{L} & $(64)$ & \texttt{lll} & $(3)$ \\
2 & \texttt{TV} & $(64, 8)$ & \texttt{vvvttt} & $(3,3)$ \\
3 & \texttt{LHW} & $(64, 8, 8)$ & \texttt{[hw][hw][hw]lll} & $(3,3,3)$ \\
4 & \texttt{LXYZ} & $(64, 8, 8, 8)$ & \texttt{[xyz][xyz][xyz]lll} & $(3,3,3,3)$ \\
5 & \texttt{LWXYZ} & $(64, 8, 8, 8, 8)$ & \texttt{[wxyz][wxyz][wxyz]lll} & $(3,3,3,3,3)$ \\
\bottomrule
\end{tabular}
\end{table}

\paragraph*{Models.}
Table~\ref{tab:complexity} and Fig.~\ref{fig:cost} cover every size considered by the selection procedure of Tables~\ref{tab:kun_pick} and~\ref{tab:width_pick}, using the same size at every rank.
These are \KUNv{} with one block or three blocks, each with the linear or the MLP kernel ($d_{\mathrm{hid}} = 128$, specs of Table~\ref{tab:per_nd}), and FNO and U-NO at $d_{\mathrm{hid}} = 8$ and $32$ (Table~\ref{tab:model_config}).
Fig.~\ref{fig:cost} draws \KUNv{}, FNO and U-NO, and Table~\ref{tab:complexity} lists all of them. Linear, MLP and the models that enter at a single rank are left out.

\paragraph*{Measurement.}
Parameters are the trainable count.
Time per epoch is the mean over the epochs a run trained, excluding the first epoch, which is dominated by CUDA context creation and kernel autotuning; it includes the validation and test pass of each epoch.
Peak GPU memory is \texttt{torch.cuda.max\_memory\_reserved}. Fig.~\ref{fig:cost}, the text and the tables give it without the training data held on the GPU.
Bars are the mean over the three seeds and error bars one standard deviation. All runs are on one NVIDIA A100-SXM4-40GB.

\paragraph*{Cost at rank $5$.}
The differences between the models are largest at rank $5$, so we compare them there.
For \KUNv{} we take three blocks and the linear kernel.
On the sine rows, this size reaches an accuracy comparable to that of FNO and U-NO at $d_{\mathrm{hid}} = 32$ (Tables~\ref{tab:kun_pick} and~\ref{tab:width_pick}).
At rank $5$ its test masked MSE is $0.297$, between the $0.188$ of FNO and the $0.484$ of U-NO.
At ranks $1$ to $4$ it is at most $0.009$, against up to $0.049$ for FNO and $0.137$ for U-NO.

One training epoch of this \KUNv{} takes $0.90$\,s.
FNO takes $19.1$\,s, and U-NO takes $42.3$\,s.
Excluding the training data, the peak GPU memory of \KUNv{} is $2.03$\,GB,
whereas FNO reaches $23.9$\,GB and U-NO reaches $30.7$\,GB.
\KUNv{} therefore needs $12\times$ less memory than FNO and $15\times$ less than U-NO.

\paragraph*{Data and model memory.}
Each peak has two parts.
The first part is the training data, which stays on the GPU for the whole run.
It is the same for every model of a rank, and it grows with the rank.
It takes $0.25$\,MB at rank $1$, $2$\,MB at rank $2$, $16$\,MB at rank $3$, $128$\,MB at rank $4$ and $1.02$\,GB at rank $5$.

The second part is the model itself, that is, its weights, its optimiser state and its activations.
Only this part differs between the models, so every memory figure in the text and the tables leaves the training data out.

\section{Additional Results}\label{app:impl_results}
\paragraph*{Size tuning.}
A model run at an unsuitable size would lose the comparison for that reason alone, regardless of its architecture.
To give each model a suitable size, we tuned it on the 4D sine and 4D wavelet datasets before the final Table~\ref{tab:bench_main} run, under the same protocol (Table~\ref{tab:size_tuning}).
A larger size helps only up to a point, and the tuning fixes one width per baseline.
The candidates are six \KUNv{} variants (one, three or five blocks, each with the linear or the MLP kernel), and FNO and U-NO at $d_{\mathrm{hid}} = 8$ to $48$.
For each model the size with the lowest mean of the two validation errors (mean val in the table), computed on the unrounded values, is marked. The parameter count of a size differs per row, as the input and output layers follow the grid. Two one-block \KUNv{} at $d_{\mathrm{hid}} = 32$, marked (reference), are listed for comparison only.
The validation error of FNO falls from $d_{\mathrm{hid}} = 8$ to $32$ and rises again at $48$.
For \KUNv{} the tuning marks five blocks, but we take the two smaller depths, one and three blocks, as the candidates of Table~\ref{tab:kun_pick}, so that the comparison rests on relatively small \KUNv{} models.
The marked width, $d_{\mathrm{hid}} = 32$ for FNO and U-NO, is therefore the tuned width of the $22$ rows.

\begin{table*}[!t]
  \centering
  \caption{Size tuning on the 4D sine and 4D wavelet datasets: train, validation and test masked MSE
  at the epoch with the lowest validation error, mean over three seeds. (reference): shown for comparison only.
  \textbf{Bold}: per model, and for \KUNv{} per kernel, the size with the lowest mean validation error.
  \textsf{OOM} and number format as in Table~\ref{tab:bench_main}.}
  \label{tab:size_tuning}
  \setlength{\tabcolsep}{2.5pt}
  \scriptsize
  \resizebox{\linewidth}{!}{%
  \begin{tabular}{lll lll lll l}
    \toprule
    & & params on & \multicolumn{3}{c}{\texttt{4d\_sine}} & \multicolumn{3}{c}{\texttt{4d\_wavelet}} & \\
    \cmidrule(lr){4-6} \cmidrule(lr){7-9}
    model & size & \texttt{4d\_sine} / \texttt{4d\_wavelet} & train & val & test & train & val & test & mean val \\
    \midrule
    \KUNv{} & linear, 1 block, $d_{\mathrm{hid}} = 32$ (reference) & 0.1M / 0.1M & 0.473 & 0.506 & 0.478 & 0.604 & 0.616 & 0.610 & 0.561 \\
     & MLP, 1 block, $d_{\mathrm{hid}} = 32$ (reference) & 0.1M / 0.1M & 0.559 & 0.629 & 0.653 & 0.486 & 0.463 & 0.459 & 0.546 \\
     & linear, 1 block (Table~\ref{tab:kun_pick}) & 0.9M / 0.9M & 0.005 & 0.026 & 0.016 & 0.002 & 0.003 & 0.002 & 0.015 \\
     & linear, 3 blocks (Table~\ref{tab:kun_pick}) & 2.8M / 2.8M & 0.005 & 0.011 & 0.009 & 0.001 & 0.001 & 0.001 & 0.006 \\
     & {\boldmath\bfseries linear, 5 blocks} & {\boldmath\bfseries 4.6M / 4.7M} & {\boldmath\bfseries 0.003} & {\boldmath\bfseries 0.006} & {\boldmath\bfseries 0.007} & {\boldmath\bfseries 0.001} & {\boldmath\bfseries 0.001} & {\boldmath\bfseries 0.001} & {\boldmath\bfseries 0.003} \\
     & MLP, 1 block (Table~\ref{tab:kun_pick}) & 1.1M / 1.1M & 0.234 & 0.426 & 0.450 & 0.014 & 0.003 & 0.003 & 0.215 \\
     & MLP, 3 blocks (Table~\ref{tab:kun_pick}) & 3.4M / 3.4M & 0.067 & 0.164 & 0.189 & 0.005 & 0.002 & 0.002 & 0.083 \\
     & {\boldmath\bfseries MLP, 5 blocks} & {\boldmath\bfseries 5.6M / 5.7M} & {\boldmath\bfseries 0.021} & {\boldmath\bfseries 0.121} & {\boldmath\bfseries 0.115} & {\boldmath\bfseries 0.005} & {\boldmath\bfseries 0.003} & {\boldmath\bfseries 0.002} & {\boldmath\bfseries 0.062} \\
    \addlinespace[3pt]
    FNO & $d_{\mathrm{hid}} = 8$ (Table~\ref{tab:width_pick}) & 0.2M / 0.2M & 0.068 & 0.177 & 0.150 & 0.003 & 0.003 & 0.003 & 0.090 \\
     & $d_{\mathrm{hid}} = 16$ & 0.8M / 0.8M & 0.002 & 0.105 & 0.074 & 0.001 & 0.001 & 0.001 & 0.053 \\
     & {\boldmath\bfseries $d_{\mathrm{hid}} = 32$ (Table~\ref{tab:width_pick})} & {\boldmath\bfseries 3.2M / 3.2M} & {\boldmath\bfseries 0.001} & {\boldmath\bfseries 0.069} & {\boldmath\bfseries 0.049} & {\boldmath\bfseries 0.001} & {\boldmath\bfseries 0.001} & {\boldmath\bfseries 0.001} & {\boldmath\bfseries 0.035} \\
     & $d_{\mathrm{hid}} = 48$ & 7.1M / 7.1M & 0.001 & 0.070 & 0.048 & 0.001 & 0.001 & 0.001 & 0.035 \\
    \addlinespace[3pt]
    U-NO & $d_{\mathrm{hid}} = 8$ (Table~\ref{tab:width_pick}) & 0.3M / 0.9M & 0.310 & 0.363 & 0.386 & 0.008 & 0.007 & 0.006 & 0.185 \\
     & $d_{\mathrm{hid}} = 16$ & 1.1M / 3.6M & 0.098 & 0.226 & 0.225 & 0.002 & 0.003 & 0.002 & 0.115 \\
     & {\boldmath\bfseries $d_{\mathrm{hid}} = 32$ (Table~\ref{tab:width_pick})} & {\boldmath\bfseries 4.4M / 14.2M} & {\boldmath\bfseries 0.008} & {\boldmath\bfseries 0.134} & {\boldmath\bfseries 0.137} & {\boldmath\bfseries 0.002} & {\boldmath\bfseries 0.003} & {\boldmath\bfseries 0.003} & {\boldmath\bfseries 0.068} \\
     & $d_{\mathrm{hid}} = 48$ & 9.9M / -- & 0.006 & 0.112 & 0.120 & \textsf{OOM} & \textsf{OOM} & \textsf{OOM} & \textsf{OOM} \\
    \bottomrule
  \end{tabular}}
\end{table*}

The \KUNv{} column is chosen by validation error.
Table~\ref{tab:kun_pick} lists the four candidates, three blocks or one block, each with the MLP or the linear kernel, and the choice on each row: the linear kernel on most synthetic rows, the MLP kernel on a few real rows.
On each row the candidate with the lowest mean validation error over the three seeds is chosen, the one with fewer parameters on a tie. Where a three-block spec of Table~\ref{tab:kun_spec_real} has a lower mean validation error than that choice at the printed precision, Table~\ref{tab:bench_main} reports it instead, and Table~\ref{tab:kun_spec_real} marks it with ${}^\S$.
The MLP kernel is chosen on 1D wavelet, both Burgers rows, 1D ETTh2 and GeoLife.
With three blocks, the MLP kernel lowers the mean validation error of the linear kernel from $0.018$ to $0.009$ on 1D Burgers, from $0.384$ to $0.127$ on Lorenz-96 and from $0.138$ to $0.047$ on Navier--Stokes, and by more than $10\times$ on 2D Burgers and more than $100\times$ on 1D wavelet, while the linear kernel is as accurate or better on every sine row, whose exact solution is linear.
A spec of Table~\ref{tab:kun_spec_real} replaces that choice on nine rows.

\begin{table}[!t]
  \centering
  \caption{Candidates for the \KUNv{} column of Table~\ref{tab:bench_main}: validation and test masked MSE, mean over three seeds, for three blocks or one block, both $d_{\mathrm{hid}}{=}128$, each with the MLP or the linear (lin.) kernel. \textbf{Bold}: the chosen candidate. \underline{Underline}: the runner-up. Columns marked (reference): for comparison only, not candidates. Grey subscript, \textsf{OOM} and number format as in Table~\ref{tab:bench_main}.}
  \label{tab:kun_pick}
  \setlength{\tabcolsep}{1.4pt}
  \scriptsize
  \begin{tabular*}{\linewidth}{@{}llllllllll!{\hspace{1em}\extracolsep{\fill}}l!{\extracolsep{0pt}}lll!{\hspace{1em}}ll@{}}
    \toprule
    & & \multicolumn{4}{c}{3 blocks, $d_{\mathrm{hid}}{=}128$} & \multicolumn{4}{c}{1 block, $d_{\mathrm{hid}}{=}128$} & \multicolumn{4}{c}{\shortstack{1 block, $d_{\mathrm{hid}}{=}32$\\(reference)}} & \multicolumn{2}{c}{\shortstack{baseline\\(reference)}} \\
    \cmidrule(lr){3-6} \cmidrule(lr){7-10} \cmidrule(lr){11-14} \cmidrule(lr){15-16}
    & & \multicolumn{2}{c}{MLP} & \multicolumn{2}{c}{lin.} & \multicolumn{2}{c}{MLP} & \multicolumn{2}{c}{lin.} & \multicolumn{2}{c}{MLP} & \multicolumn{2}{c}{lin.} & \multicolumn{2}{c}{Linear} \\
    \cmidrule(lr){3-4} \cmidrule(lr){5-6} \cmidrule(lr){7-8} \cmidrule(lr){9-10} \cmidrule(lr){11-12} \cmidrule(lr){13-14} \cmidrule(lr){15-16}
    $\Ndim$ & task & val & test & val & test & val & test & val & test & val & test & val & test & val & test \\
    \midrule
    1D & \texttt{sine} & \msd{\mbox{0.001}}{0.001} & \msd{\mbox{0.005}}{0.009} & \msd{\mbox{0.001}}{0.001} & \msd{\mbox{0.001}}{0.001} & \msd{\mbox{\underline{0.001}}}{0.001} & \msd{\mbox{\underline{0.001}}}{0.001} & \msd{\mbox{\textbf{0.001}}}{0.001} & \msd{\mbox{\textbf{0.001}}}{0.001} & 0.001 & 0.004 & 0.001 & 0.001 & 0.001 & 0.001 \\
    2D & \texttt{sine} & \msd{\mbox{0.005}}{0.003} & \msd{\mbox{0.010}}{0.005} & \msd{\mbox{\underline{0.001}}}{0.001} & \msd{\mbox{\underline{0.001}}}{0.001} & \msd{\mbox{0.020}}{0.008} & \msd{\mbox{0.029}}{0.007} & \msd{\mbox{\textbf{0.001}}}{0.001} & \msd{\mbox{\textbf{0.001}}}{0.001} & 0.074 & 0.085 & 0.001 & 0.001 & 0.001 & 0.001 \\
    \addlinespace[4pt]
    1D & \texttt{wavelet} & \msd{\mbox{\underline{0.001}}}{0.001} & \msd{\mbox{\underline{0.001}}}{0.001} & \msd{\mbox{0.120}}{0.022} & \msd{\mbox{0.186}}{0.007} & \msd{\mbox{\textbf{0.001}}}{0.001} & \msd{\mbox{\textbf{0.001}}}{0.001} & \msd{\mbox{0.124}}{0.022} & \msd{\mbox{0.182}}{0.008} & 0.001 & 0.001 & 0.119 & 0.179 & 0.239 & 0.224 \\
    2D & \texttt{wavelet} & \msd{\mbox{0.001}}{0.001} & \msd{\mbox{0.001}}{0.001} & \msd{\mbox{0.001}}{0.001} & \msd{\mbox{0.001}}{0.001} & \msd{\mbox{\underline{0.001}}}{0.001} & \msd{\mbox{\underline{0.001}}}{0.001} & \msd{\mbox{\textbf{0.001}}}{0.001} & \msd{\mbox{\textbf{0.001}}}{0.001} & 0.010 & 0.011 & 0.001 & 0.001 & 0.001 & 0.001 \\
    \addlinespace[4pt]
    1D & \texttt{burgers} & \msd{\mbox{\underline{0.009}}}{0.001} & \msd{\mbox{\underline{0.010}}}{0.001} & \msd{\mbox{0.018}}{0.002} & \msd{\mbox{0.020}}{0.001} & \msd{\mbox{\textbf{0.009}}}{0.001} & \msd{\mbox{\textbf{0.010}}}{0.001} & \msd{\mbox{0.018}}{0.002} & \msd{\mbox{0.020}}{0.001} & 0.008 & 0.009 & 0.018 & 0.019 & 0.018 & 0.019 \\
    2D & \texttt{burgers} & \msd{\mbox{\underline{0.001}}}{0.001} & \msd{\mbox{\underline{0.001}}}{0.001} & \msd{\mbox{0.013}}{0.001} & \msd{\mbox{0.013}}{0.002} & \msd{\mbox{\textbf{0.001}}}{0.001} & \msd{\mbox{\textbf{0.001}}}{0.001} & \msd{\mbox{0.013}}{0.001} & \msd{\mbox{0.014}}{0.001} & 0.002 & 0.002 & 0.013 & 0.013 & 0.015 & 0.015 \\
    2D & \texttt{lorenz96} & \msd{\mbox{0.127}}{0.017} & \msd{\mbox{0.137}}{0.009} & \msd{\mbox{0.384}}{0.021} & \msd{\mbox{0.395}}{0.005} & \msd{\mbox{0.153}}{0.020} & \msd{\mbox{0.167}}{0.011} & \msd{\mbox{0.398}}{0.025} & \msd{\mbox{0.411}}{0.014} & 0.240 & 0.249 & 0.405 & 0.419 & 0.437 & 0.454 \\
    \addlinespace[4pt]
    1D & \texttt{ETTh1} & \msd{\mbox{\underline{0.104}}}{0.008} & \msd{\mbox{\underline{0.121}}}{0.008} & \msd{\mbox{0.105}}{0.010} & \msd{\mbox{0.096}}{0.015} & \msd{\mbox{0.108}}{0.002} & \msd{\mbox{0.108}}{0.017} & \msd{\mbox{\textbf{0.101}}}{0.004} & \msd{\mbox{\textbf{0.093}}}{0.011} & 0.106 & 0.104 & 0.101 & 0.087 & 0.102 & 0.086 \\
    1D & \texttt{ETTh2} & \msd{\mbox{\underline{0.124}}}{0.013} & \msd{\mbox{\underline{0.139}}}{0.015} & \msd{\mbox{0.132}}{0.038} & \msd{\mbox{0.122}}{0.003} & \msd{\mbox{\textbf{0.121}}}{0.022} & \msd{\mbox{\textbf{0.137}}}{0.007} & \msd{\mbox{0.135}}{0.042} & \msd{\mbox{0.119}}{0.009} & 0.126 & 0.131 & 0.135 & 0.118 & 0.138 & 0.117 \\
    2D & \texttt{ETTh1} & \msd{\mbox{0.350}}{0.021} & \msd{\mbox{0.417}}{0.017} & \msd{\mbox{0.351}}{0.022} & \msd{\mbox{0.387}}{0.015} & \msd{\mbox{0.417}}{0.034} & \msd{\mbox{0.483}}{0.053} & \msd{\mbox{0.341}}{0.027} & \msd{\mbox{0.369}}{0.023} & 0.484 & 0.546 & 0.346 & 0.366 & 0.349 & 0.371 \\
    2D & \texttt{ETTh2} & \msd{\mbox{0.252}}{0.096} & \msd{\mbox{0.272}}{0.143} & \msd{\mbox{0.220}}{0.097} & \msd{\mbox{0.226}}{0.132} & \msd{\mbox{0.286}}{0.121} & \msd{\mbox{0.365}}{0.231} & \msd{\mbox{0.216}}{0.094} & \msd{\mbox{0.234}}{0.140} & 0.323 & 0.371 & 0.223 & 0.225 & 0.218 & 0.224 \\
    \addlinespace[4pt]
    3D & \texttt{sine} & \msd{\mbox{0.024}}{0.010} & \msd{\mbox{0.031}}{0.014} & \msd{\mbox{\underline{0.001}}}{0.001} & \msd{\mbox{\underline{0.001}}}{0.001} & \msd{\mbox{0.126}}{0.036} & \msd{\mbox{0.141}}{0.038} & \msd{\mbox{\textbf{0.001}}}{0.001} & \msd{\mbox{\textbf{0.001}}}{0.001} & 0.368 & 0.367 & 0.038 & 0.029 & 0.001 & 0.001 \\
    3D & \texttt{wavelet} & \msd{\mbox{0.001}}{0.001} & \msd{\mbox{0.001}}{0.001} & \msd{\mbox{0.001}}{0.001} & \msd{\mbox{0.001}}{0.001} & \msd{\mbox{\underline{0.001}}}{0.001} & \msd{\mbox{\underline{0.002}}}{0.001} & \msd{\mbox{\textbf{0.001}}}{0.001} & \msd{\mbox{\textbf{0.001}}}{0.001} & 0.027 & 0.029 & 0.256 & 0.247 & 0.025 & 0.022 \\
    \addlinespace[4pt]
    3D & \texttt{ns} & \msd{\mbox{0.047}}{0.002} & \msd{\mbox{0.049}}{0.002} & \msd{\mbox{0.138}}{0.005} & \msd{\mbox{0.142}}{0.008} & \msd{\mbox{0.050}}{0.002} & \msd{\mbox{0.052}}{0.003} & \msd{\mbox{0.144}}{0.006} & \msd{\mbox{0.146}}{0.008} & 0.076 & 0.077 & 0.147 & 0.151 & 0.143 & 0.144 \\
    \addlinespace[4pt]
    3D & \texttt{geolife} & \msd{\mbox{\textbf{0.430}}}{0.012} & \msd{\mbox{\textbf{0.483}}}{0.016} & \msd{\mbox{0.563}}{0.035} & \msd{\mbox{0.600}}{0.005} & \msd{\mbox{\underline{0.460}}}{0.008} & \msd{\mbox{\underline{0.518}}}{0.019} & \msd{\mbox{0.563}}{0.036} & \msd{\mbox{0.593}}{0.011} & 0.462 & 0.530 & 0.575 & 0.612 & 0.571 & 0.608 \\
    3D & \texttt{mnist} & \msd{\mbox{0.574}}{0.020} & \msd{\mbox{0.610}}{0.026} & \msd{\mbox{0.544}}{0.022} & \msd{\mbox{0.571}}{0.014} & \msd{\mbox{0.622}}{0.034} & \msd{\mbox{0.652}}{0.003} & \msd{\mbox{0.551}}{0.029} & \msd{\mbox{0.571}}{0.011} & 0.680 & 0.715 & 0.552 & 0.573 & 0.586 & 0.607 \\
    \addlinespace[4pt]
    4D & \texttt{sine} & \msd{\mbox{0.164}}{0.066} & \msd{\mbox{0.189}}{0.102} & \msd{\mbox{0.011}}{0.007} & \msd{\mbox{0.009}}{0.007} & \msd{\mbox{0.426}}{0.034} & \msd{\mbox{0.450}}{0.023} & \msd{\mbox{0.026}}{0.005} & \msd{\mbox{0.016}}{0.007} & 0.629 & 0.653 & 0.506 & 0.478 & 0.393 & 0.523 \\
    5D & \texttt{sine} & \msd{\mbox{0.622}}{0.132} & \msd{\mbox{0.624}}{0.159} & \msd{\mbox{0.341}}{0.115} & \msd{\mbox{0.297}}{0.049} & \msd{\mbox{0.755}}{0.079} & \msd{\mbox{0.772}}{0.091} & \msd{\mbox{0.441}}{0.051} & \msd{\mbox{0.388}}{0.027} & 0.804 & 0.751 & 0.730 & 0.676 & \textsf{OOM} & \textsf{OOM} \\
    \addlinespace[4pt]
    4D & \texttt{wavelet} & \msd{\mbox{\underline{0.002}}}{0.001} & \msd{\mbox{\underline{0.002}}}{0.001} & \msd{\mbox{\textbf{0.001}}}{0.001} & \msd{\mbox{\textbf{0.001}}}{0.001} & \msd{\mbox{0.003}}{0.001} & \msd{\mbox{0.003}}{0.001} & \msd{\mbox{0.003}}{0.001} & \msd{\mbox{0.002}}{0.001} & 0.463 & 0.459 & 0.616 & 0.610 & \textsf{OOM} & \textsf{OOM} \\
    5D & \texttt{wavelet} & \msd{\mbox{\underline{0.009}}}{0.001} & \msd{\mbox{\underline{0.009}}}{0.002} & \msd{\mbox{\textbf{0.001}}}{0.001} & \msd{\mbox{\textbf{0.001}}}{0.001} & \msd{\mbox{0.069}}{0.052} & \msd{\mbox{0.056}}{0.040} & \msd{\mbox{0.294}}{0.002} & \msd{\mbox{0.297}}{0.001} & 0.729 & 0.722 & 0.803 & 0.803 & \textsf{OOM} & \textsf{OOM} \\
    \addlinespace[4pt]
    4D & \texttt{era5} & \msd{\mbox{0.208}}{0.005} & \msd{\mbox{0.211}}{0.004} & \msd{\mbox{0.205}}{0.003} & \msd{\mbox{0.210}}{0.002} & \msd{\mbox{0.213}}{0.008} & \msd{\mbox{0.214}}{0.003} & \msd{\mbox{0.204}}{0.003} & \msd{\mbox{0.209}}{0.003} & 0.224 & 0.227 & 0.212 & 0.215 & \textsf{OOM} & \textsf{OOM} \\
    4D & \texttt{kitti} & \msd{\mbox{0.521}}{0.061} & \msd{\mbox{0.517}}{0.055} & \msd{\mbox{0.507}}{0.034} & \msd{\mbox{0.494}}{0.037} & \msd{\mbox{0.545}}{0.082} & \msd{\mbox{0.520}}{0.050} & \msd{\mbox{0.508}}{0.040} & \msd{\mbox{0.497}}{0.062} & 0.641 & 0.605 & 0.534 & 0.517 & 0.577 & 0.574 \\
    \bottomrule
  \end{tabular*}
\end{table}

FNO and U-NO each run on every row where they fit in memory at the tuned width and at a second one, $d_{\mathrm{hid}} = 8$.
Table~\ref{tab:bench_main} reports per row the width with the lower mean validation error over the three seeds, and Table~\ref{tab:width_pick} lists both.
For FNO and U-NO the larger width yields the lower validation error on most rows, so Table~\ref{tab:bench_main} reports them mostly at $d_{\mathrm{hid}} = 32$.

\begin{table*}[!t]
  \centering
  \caption{Model size of the FNO and U-NO columns of Table~\ref{tab:bench_main}: validation and test masked MSE at each width $d_{\mathrm{hid}}$, mean over three seeds. \textbf{Bold}: the width that Table~\ref{tab:bench_main} reports, the one with the lower mean validation error. The \KUNv{} column repeats Table~\ref{tab:bench_main} for reference. \textsf{OOM} and number format as in Table~\ref{tab:bench_main}.}
  \label{tab:width_pick}
  \setlength{\tabcolsep}{0.9pt}
  \scriptsize
  \ifdefined\wpcol\else\newlength{\wpcol}\newlength{\wpcolb}\fi\settowidth{\wpcol}{\textsf{OOM}}\settowidth{\wpcolb}{\textbf{0.00}}\ifdim\wpcolb>\wpcol\setlength{\wpcol}{\wpcolb}\fi
  \begin{tabular}{@{}ll!{\hspace{4pt}}w{l}{\wpcol}w{l}{\wpcol}!{\hspace{4pt}}w{l}{\wpcol}w{l}{\wpcol}w{l}{\wpcol}w{l}{\wpcol}!{\hspace{4pt}}w{l}{\wpcol}w{l}{\wpcol}w{l}{\wpcol}w{l}{\wpcol}@{}}
    \toprule
    & & \multicolumn{2}{c}{\KUNv{}} & \multicolumn{4}{c}{FNO} & \multicolumn{4}{c}{U-NO} \\
    \cmidrule(lr){3-4} \cmidrule(lr){5-8} \cmidrule(lr){9-12}
    & & \multicolumn{2}{c}{(Table~\ref{tab:bench_main})} & \multicolumn{2}{c}{$d_{\mathrm{hid}}{=}8$} & \multicolumn{2}{c}{$d_{\mathrm{hid}}{=}32$} & \multicolumn{2}{c}{$d_{\mathrm{hid}}{=}8$} & \multicolumn{2}{c}{$d_{\mathrm{hid}}{=}32$} \\
    \cmidrule(lr){3-4} \cmidrule(lr){5-6} \cmidrule(lr){7-8} \cmidrule(lr){9-10} \cmidrule(lr){11-12}
    $\Ndim$ & task & val & test & val & test & val & test & val & test & val & test \\
    \midrule
    1D & \texttt{sine} & 0.001 & 0.001 & 0.002 & 0.004 & \textbf{0.001} & \textbf{0.002} & 0.002 & 0.003 & \textbf{0.001} & \textbf{0.001} \\
    2D & \texttt{sine} & 0.001 & 0.001 & 0.009 & 0.011 & \textbf{0.008} & \textbf{0.004} & 0.039 & 0.046 & \textbf{0.021} & \textbf{0.021} \\
    \addlinespace[4pt]
    1D & \texttt{wavelet} & 0.001 & 0.001 & 0.001 & 0.001 & \textbf{0.001} & \textbf{0.001} & 0.001 & 0.001 & \textbf{0.001} & \textbf{0.001} \\
    2D & \texttt{wavelet} & 0.001 & 0.001 & 0.001 & 0.001 & \textbf{0.001} & \textbf{0.001} & 0.004 & 0.004 & \textbf{0.001} & \textbf{0.001} \\
    \addlinespace[4pt]
    1D & \texttt{burgers} & 0.009 & 0.010 & 0.009 & 0.010 & \textbf{0.008} & \textbf{0.010} & 0.009 & 0.010 & \textbf{0.009} & \textbf{0.010} \\
    2D & \texttt{burgers} & 0.001 & 0.001 & 0.001 & 0.001 & \textbf{0.001} & \textbf{0.001} & 0.001 & 0.001 & \textbf{0.001} & \textbf{0.001} \\
    2D & \texttt{lorenz96} & 0.103 & 0.107 & 0.069 & 0.072 & \textbf{0.031} & \textbf{0.031} & 0.296 & 0.297 & \textbf{0.159} & \textbf{0.159} \\
    \addlinespace[4pt]
    1D & \texttt{ETTh1} & 0.101 & 0.093 & 0.105 & 0.109 & \textbf{0.103} & \textbf{0.110} & 0.113 & 0.119 & \textbf{0.110} & \textbf{0.113} \\
    1D & \texttt{ETTh2} & 0.121 & 0.137 & 0.144 & 0.139 & \textbf{0.139} & \textbf{0.138} & 0.143 & 0.140 & \textbf{0.140} & \textbf{0.133} \\
    2D & \texttt{ETTh1} & 0.318 & 0.347 & 0.494 & 0.529 & \textbf{0.453} & \textbf{0.489} & \textbf{0.468} & \textbf{0.550} & 0.496 & 0.529 \\
    2D & \texttt{ETTh2} & 0.209 & 0.204 & 0.373 & 0.446 & \textbf{0.286} & \textbf{0.379} & \textbf{0.300} & \textbf{0.351} & 0.305 & 0.325 \\
    \addlinespace[4pt]
    3D & \texttt{sine} & 0.001 & 0.001 & 0.089 & 0.074 & \textbf{0.033} & \textbf{0.024} & 0.252 & 0.236 & \textbf{0.062} & \textbf{0.067} \\
    3D & \texttt{wavelet} & 0.001 & 0.001 & 0.001 & 0.001 & \textbf{0.001} & \textbf{0.001} & 0.006 & 0.007 & \textbf{0.001} & \textbf{0.001} \\
    \addlinespace[4pt]
    3D & \texttt{ns} & 0.044 & 0.048 & 0.061 & 0.063 & \textbf{0.022} & \textbf{0.024} & 0.060 & 0.062 & \textbf{0.024} & \textbf{0.025} \\
    \addlinespace[4pt]
    3D & \texttt{geolife} & 0.430 & 0.483 & 0.531 & 0.567 & \textbf{0.482} & \textbf{0.531} & 0.496 & 0.542 & \textbf{0.476} & \textbf{0.518} \\
    3D & \texttt{mnist} & 0.505 & 0.528 & 0.490 & 0.516 & \textbf{0.458} & \textbf{0.480} & 0.490 & 0.515 & \textbf{0.454} & \textbf{0.491} \\
    \addlinespace[4pt]
    4D & \texttt{sine} & 0.001 & 0.001 & 0.177 & 0.150 & \textbf{0.069} & \textbf{0.049} & 0.363 & 0.386 & \textbf{0.134} & \textbf{0.137} \\
    5D & \texttt{sine} & 0.001 & 0.001 & 0.380 & 0.295 & \textbf{0.319} & \textbf{0.188} & 0.605 & 0.537 & \textbf{0.529} & \textbf{0.484} \\
    \addlinespace[4pt]
    4D & \texttt{wavelet} & 0.001 & 0.001 & 0.003 & 0.003 & \textbf{0.001} & \textbf{0.001} & 0.007 & 0.006 & \textbf{0.003} & \textbf{0.003} \\
    5D & \texttt{wavelet} & 0.001 & 0.001 & \textsf{OOM} & \textsf{OOM} & \textsf{OOM} & \textsf{OOM} & \textsf{OOM} & \textsf{OOM} & \textsf{OOM} & \textsf{OOM} \\
    \addlinespace[4pt]
    4D & \texttt{era5} & 0.166 & 0.168 & 0.216 & 0.219 & \textbf{0.211} & \textbf{0.214} & 0.225 & 0.228 & \textbf{0.214} & \textbf{0.217} \\
    4D & \texttt{kitti} & 0.375 & 0.382 & 0.414 & 0.405 & \textbf{0.397} & \textbf{0.393} & \textbf{0.437} & \textbf{0.421} & 0.437 & 0.410 \\
    \bottomrule
  \end{tabular}
\end{table*}

\paragraph*{Baselines reported outside Table~\ref{tab:bench_main}.}
Table~\ref{tab:bench_main} has room for eleven baselines, but the remaining ones must still be run under the same conditions; otherwise, a stronger model could go unreported.
Table~\ref{tab:extra_baselines} therefore runs them on the $22$ rows under the same splits, seeds and protocol, in the same layout, and ranks the learned models that it shows.
Two of these models, PredRNN and ConvLSTM, have a lower error than every model of Table~\ref{tab:bench_main} on one row, Moving MNIST.
The table holds Linear and MLP on every row, DeepONet, nnU-Net (the U-Net-4D at $\Ndim = 4$), PatchTST, PredRNN and ConvLSTM, and third-party models with only their input and output layers adapted: SwinIR at $\Ndim = 2$, TimeMachine at $\Ndim \leq 2$, Earthformer at $\Ndim = 3$, and SwiFT and Mamba-4D at $\Ndim = 4$. It repeats the \KUNv{} column and the Zero, Last and Copy floors for reference, and Linear at $\Ndim \leq 2$, PatchTST, TimeMachine, Earthformer, SwiFT, Mamba-4D and the U-Net-4D are the same runs as in Table~\ref{tab:bench_main}.
Linear and MLP apply a single dense matrix over the whole field; at $\Ndim \geq 4$, this fits on a $40$\,GB GPU only on the 4D KITTI dataset and, for Linear, the 4D sine dataset.
nnU-Net is the U-Net of nnU-Net~\citep{nnunet_isensee2021} with the convolution of the row\textquoteright s rank.
TimeMachine is the official implementation, which forecasts the masked half from the visible one, with its $d_{\mathrm{hid}}$ matched per row to the parameter count of PatchTST.
The official Mamba-4D model has $82$M parameters and runs out of memory, so Mamba-4D is reduced to $d_{\mathrm{hid}} = 256$ and one block ($2.0$M parameters, pure-PyTorch kernels).
PredRNN reaches $0.291$ on Moving MNIST and ConvLSTM $0.343$, against $0.394$ for Earthformer, the best model of Table~\ref{tab:bench_main} on that row.
SwinIR reaches the precision floor on 2D Burgers, as \KUNv{}, FNO and U-NO do in Table~\ref{tab:bench_main}.
On every other real row, Table~\ref{tab:bench_main} contains the model with the lowest error.

\begin{table*}[!t]
  \centering
  \caption{Further baselines on the $22$ rows of Table~\ref{tab:bench_main}: test masked MSE. The \KUNv{}, Zero, Last and Copy columns repeat Table~\ref{tab:bench_main}. Bold and underlines rank the learned models of this table. Other marks and number format as in Table~\ref{tab:bench_main}.}
  \label{tab:extra_baselines}
  \setlength{\tabcolsep}{2.5pt}
  \scriptsize
  \begin{tabular*}{\textwidth}{@{\extracolsep{\fill}}llPPPPP@{\hspace{0.8em}}PPP@{\hspace{0.8em}}PPP@{}}
    \toprule
    $\Ndim$ & task & \twoline{\KUNv{}}{(Table~\ref{tab:bench_main})} & Linear & MLP & \twoline{Deep-}{ONet} & nnU-Net & SwinIR & \twoline{Time-}{Machine} & \twoline{Patch-}{TST} & Zero & Last & Copy \\
    \midrule
    1D & \texttt{sine} & \msd{\mbox{\textbf{0.001}}}{0.001} & \msd{\mbox{\textbf{0.001}}}{0.001} & \msd{\mbox{\textbf{0.001}}}{0.001} & \msd{\mbox{\underline{0.003}}}{0.004} & \msd{\mbox{\underline{\underline{0.015}}}}{0.007} & \textsf{--} & \msd{\mbox{\textbf{0.001}}}{0.001} & \msd{\mbox{\textbf{0.001}}}{0.001} & \msd{\mbox{1.005}}{0.034} & \msd{\mbox{1.192}}{0.090} & \msd{\mbox{1.136}}{0.105} \\
    2D & \texttt{sine} & \msd{\mbox{\textbf{0.001}}}{0.001} & \msd{\mbox{\textbf{0.001}}}{0.001} & \msd{\mbox{\textbf{0.001}}}{0.001} & \msd{\mbox{\underline{\underline{0.013}}}}{0.002} & \msd{\mbox{0.140}}{0.044} & \msd{\mbox{0.063}}{0.016} & \msd{\mbox{\textbf{0.001}}}{0.001} & \msd{\mbox{\underline{0.009}}}{0.004} & \msd{\mbox{1.073}}{0.018} & \msd{\mbox{1.091}}{0.018} & \msd{\mbox{1.072}}{0.096} \\
    \addlinespace[4pt]
    1D & \texttt{wavelet} & \msd{\mbox{\textbf{0.001}}}{0.001} & \msd{\mbox{0.224}}{0.016} & \msd{\mbox{\underline{\underline{0.005}}}}{0.003} & \msd{\mbox{\underline{0.002}}}{0.001} & \msd{\mbox{\textbf{0.001}}}{0.001} & \textsf{--} & \msd{\mbox{\underline{0.002}}}{0.001} & \msd{\mbox{\textbf{0.001}}}{0.001} & \msd{\mbox{0.737}}{0.046} & \msd{\mbox{5.079}}{0.647} & \msd{\mbox{2.023}}{0.004} \\
    2D & \texttt{wavelet} & \msd{\mbox{\textbf{0.001}}}{0.001} & \msd{\mbox{\textbf{0.001}}}{0.001} & \msd{\mbox{\underline{0.017}}}{0.001} & \msd{\mbox{0.400}}{0.016} & \msd{\mbox{\textbf{0.001}}}{0.001} & \msd{\mbox{\underline{\underline{0.023}}}}{0.001} & \msd{\mbox{0.095}}{0.004} & \msd{\mbox{0.598}}{0.015} & \msd{\mbox{1.000}}{0.001} & \msd{\mbox{2.038}}{0.015} & \msd{\mbox{2.001}}{0.001} \\
    \addlinespace[4pt]
    1D & \texttt{burgers} & \msd{\mbox{\textbf{0.010}}}{0.001} & \msd{\mbox{\underline{\underline{0.019}}}}{0.001} & \msd{\mbox{\underline{0.012}}}{0.001} & \msd{\mbox{\underline{0.012}}}{0.001} & \msd{\mbox{0.028}}{0.004} & \textsf{--} & \msd{\mbox{\underline{\underline{0.019}}}}{0.001} & \msd{\mbox{0.020}}{0.005} & \msd{\mbox{0.898}}{0.055} & \msd{\mbox{0.109}}{0.004} & \msd{\mbox{0.230}}{0.013} \\
    2D & \texttt{burgers} & \msd{\mbox{\textbf{0.001}}}{0.001} & \msd{\mbox{0.015}}{0.001} & \msd{\mbox{0.007}}{0.001} & \msd{\mbox{\underline{0.003}}}{0.001} & \msd{\mbox{\underline{\underline{0.004}}}}{0.001} & \msd{\mbox{\textbf{0.001}}}{0.001} & \msd{\mbox{0.032}}{0.002} & \msd{\mbox{0.007}}{0.001} & \msd{\mbox{0.940}}{0.066} & \msd{\mbox{0.093}}{0.001} & \msd{\mbox{0.237}}{0.013} \\
    2D & \texttt{lorenz96} & \msd{\mbox{\textbf{0.107}}}{0.013} & \msd{\mbox{0.454}}{0.006} & \msd{\mbox{0.362}}{0.017} & \msd{\mbox{0.323}}{0.009} & \msd{\mbox{\underline{\underline{0.131}}}}{0.009} & \msd{\mbox{\underline{0.125}}}{0.009} & \msd{\mbox{0.777}}{0.059} & \msd{\mbox{0.419}}{0.020} & \msd{\mbox{0.990}}{0.013} & \msd{\mbox{1.387}}{0.035} & \msd{\mbox{2.293}}{0.010} \\
    \addlinespace[4pt]
    1D & \texttt{ETTh1} & \msd{\mbox{\underline{\underline{0.093}}}}{0.011} & \msd{\mbox{\textbf{0.086}}}{0.008} & \msd{\mbox{\underline{0.089}}}{0.009} & \msd{\mbox{0.112}}{0.011} & \msd{\mbox{0.277}}{0.032} & \textsf{--} & \msd{\mbox{0.094}}{0.012} & \msd{\mbox{0.099}}{0.005} & \msd{\mbox{1.118}}{0.059} & \msd{\mbox{0.099}}{0.012} & \msd{\mbox{0.179}}{0.008} \\
    1D & \texttt{ETTh2} & \msd{\mbox{0.137}}{0.007} & \msd{\mbox{\textbf{0.117}}}{0.006} & \msd{\mbox{\underline{0.121}}}{0.005} & \msd{\mbox{0.138}}{0.014} & \msd{\mbox{0.213}}{0.029} & \textsf{--} & \msd{\mbox{0.136}}{0.013} & \msd{\mbox{\underline{\underline{0.125}}}}{0.006} & \msd{\mbox{1.113}}{0.051} & \msd{\mbox{0.309}}{0.011} & \msd{\mbox{0.397}}{0.016} \\
    2D & \texttt{ETTh1} & \msd{\mbox{\textbf{0.347}}}{0.027} & \msd{\mbox{\underline{\underline{0.371}}}}{0.020} & \msd{\mbox{0.374}}{0.014} & \msd{\mbox{0.463}}{0.001} & \msd{\mbox{0.381}}{0.009} & \msd{\mbox{0.628}}{0.064} & \msd{\mbox{\underline{0.351}}}{0.033} & \msd{\mbox{0.386}}{0.029} & \msd{\mbox{1.082}}{0.024} & \msd{\mbox{0.922}}{0.101} & \msd{\mbox{1.279}}{0.135} \\
    2D & \texttt{ETTh2} & \msd{\mbox{\underline{0.204}}}{0.124} & \msd{\mbox{\underline{\underline{0.224}}}}{0.142} & \msd{\mbox{0.235}}{0.147} & \msd{\mbox{0.275}}{0.153} & \msd{\mbox{0.264}}{0.175} & \msd{\mbox{0.324}}{0.158} & \msd{\mbox{\textbf{0.203}}}{0.130} & \msd{\mbox{0.254}}{0.142} & \msd{\mbox{1.127}}{0.225} & \msd{\mbox{0.263}}{0.141} & \msd{\mbox{0.409}}{0.175} \\
    \midrule
    $\Ndim$ & task & \twoline{\KUNv{}}{(Table~\ref{tab:bench_main})} & Linear & MLP & \twoline{Deep-}{ONet} & nnU-Net & \twoline{Earth-}{former} & \twoline{Pred-}{RNN} & \twoline{Conv-}{LSTM} & Zero & Last & Copy \\
    \midrule
    3D & \texttt{sine} & \msd{\mbox{\textbf{0.001}}}{0.001} & \msd{\mbox{\textbf{0.001}}}{0.001} & \msd{\mbox{\underline{0.013}}}{0.002} & \msd{\mbox{0.115}}{0.026} & \msd{\mbox{0.123}}{0.012} & \msd{\mbox{\underline{\underline{0.015}}}}{0.009} & \msd{\mbox{0.421}}{0.519} & \msd{\mbox{0.069}}{0.033} & \msd{\mbox{0.988}}{0.104} & \msd{\mbox{0.967}}{0.125} & \msd{\mbox{1.005}}{0.161} \\
    3D & \texttt{wavelet} & \msd{\mbox{\textbf{0.001}}}{0.001} & \msd{\mbox{\underline{0.022}}}{0.014} & \msd{\mbox{1.486}}{0.133} & \msd{\mbox{0.509}}{0.012} & \msd{\mbox{\textbf{0.001}}}{0.001} & \textsf{OOM} & \msd{\mbox{0.355}}{0.558} & \msd{\mbox{\underline{\underline{0.104}}}}{0.022} & \msd{\mbox{1.000}}{0.001} & \msd{\mbox{2.028}}{0.030} & \msd{\mbox{1.999}}{0.001} \\
    \addlinespace[4pt]
    3D & \texttt{ns} & \msd{\mbox{0.048}}{0.002} & \msd{\mbox{0.144}}{0.005} & \msd{\mbox{0.098}}{0.005} & \msd{\mbox{0.103}}{0.001} & \msd{\mbox{0.061}}{0.002} & \msd{\mbox{\textbf{0.021}}}{0.002} & \msd{\mbox{\underline{\underline{0.031}}}}{0.014} & \msd{\mbox{\underline{0.024}}}{0.002} & \msd{\mbox{1.638}}{0.005} & \msd{\mbox{0.847}}{0.013} & \msd{\mbox{1.178}}{0.011} \\
    \addlinespace[4pt]
    3D & \texttt{geolife} & \msd{\mbox{\underline{\underline{0.483}}}}{0.016} & \msd{\mbox{0.608}}{0.011} & \msd{\mbox{0.557}}{0.024} & \msd{\mbox{0.537}}{0.012} & \msd{\mbox{\underline{0.435}}}{0.009} & \msd{\mbox{\textbf{0.430}}}{0.037} & \msd{\mbox{0.544}}{0.026} & \msd{\mbox{\underline{\underline{0.483}}}}{0.028} & \msd{\mbox{0.972}}{0.017} & \msd{\mbox{1.523}}{0.030} & \msd{\mbox{2.006}}{0.009} \\
    3D & \texttt{mnist} & \msd{\mbox{0.528}}{0.005} & \msd{\mbox{0.607}}{0.008} & \msd{\mbox{0.562}}{0.007} & \msd{\mbox{0.609}}{0.015} & \msd{\mbox{0.509}}{0.013} & \msd{\mbox{\underline{\underline{0.394}}}}{0.026} & \msd{\mbox{\textbf{0.291}}}{0.013} & \msd{\mbox{\underline{0.343}}}{0.011} & \msd{\mbox{0.985}}{0.026} & \msd{\mbox{1.394}}{0.035} & \msd{\mbox{1.738}}{0.061} \\
    \midrule
    $\Ndim$ & task & \twoline{\KUNv{}}{(Table~\ref{tab:bench_main})} & Linear & MLP & \twoline{Deep-}{ONet} & \twoline{U-Net-}{4D} & SwiFT & \twoline{Mamba-}{4D} &  & Zero & Last & Copy \\
    \midrule
    4D & \texttt{sine} & \msd{\mbox{\textbf{0.001}}}{0.001} & \msd{\mbox{\underline{0.523}}}{0.145} & \textsf{OOM} & \msd{\mbox{\underline{\underline{0.554}}}}{0.031} & \msd{\mbox{0.738}}{0.030} & \msd{\mbox{0.600}}{0.105} & \msd{\mbox{1.033}}{0.052} &  & \msd{\mbox{1.032}}{0.051} & \msd{\mbox{1.021}}{0.101} & \msd{\mbox{0.962}}{0.107} \\
    5D & \texttt{sine} & \msd{\mbox{\textbf{0.001}}}{0.001} & \textsf{OOM} & \textsf{OOM} & \msd{\mbox{\underline{0.810}}}{0.032} & \textsf{--} & \textsf{--} & \textsf{--} &  & \msd{\mbox{0.976}}{0.024} & \msd{\mbox{1.034}}{0.007} & \msd{\mbox{0.966}}{0.010} \\
    \addlinespace[4pt]
    4D & \texttt{wavelet} & \msd{\mbox{\textbf{0.001}}}{0.001} & \textsf{OOM} & \textsf{OOM} & \msd{\mbox{0.826}}{0.066} & \msd{\mbox{\underline{\underline{0.514}}}}{0.005} & \msd{\mbox{\underline{0.273}}}{0.014} & \textsf{OOM} &  & \msd{\mbox{1.009}}{0.001} & \msd{\mbox{2.050}}{0.012} & \msd{\mbox{2.017}}{0.001} \\
    5D & \texttt{wavelet} & \msd{\mbox{\textbf{0.001}}}{0.001} & \textsf{OOM} & \textsf{OOM} & \msd{\mbox{\underline{0.980}}}{0.001} & \textsf{--} & \textsf{--} & \textsf{--} &  & \msd{\mbox{0.980}}{0.001} & \msd{\mbox{1.998}}{0.010} & \msd{\mbox{1.961}}{0.003} \\
    \addlinespace[4pt]
    4D & \texttt{era5} & \msd{\mbox{\textbf{0.168}}}{0.003} & \textsf{OOM} & \textsf{OOM} & \msd{\mbox{\underline{0.218}}}{0.002} & \msd{\mbox{\underline{\underline{0.591}}}}{0.010} & \textsf{OOM} & \msd{\mbox{0.833}}{0.052} &  & \msd{\mbox{0.994}}{0.015} & \msd{\mbox{0.256}}{0.002} & \msd{\mbox{0.345}}{0.003} \\
    4D & \texttt{kitti} & \msd{\mbox{\textbf{0.382}}}{0.016} & \msd{\mbox{0.574}}{0.062} & \msd{\mbox{0.506}}{0.059} & \msd{\mbox{\underline{\underline{0.450}}}}{0.034} & \msd{\mbox{0.484}}{0.037} & \msd{\mbox{\underline{0.439}}}{0.033} & \msd{\mbox{0.826}}{0.099} &  & \msd{\mbox{0.927}}{0.134} & \msd{\mbox{0.482}}{0.010} & \msd{\mbox{0.692}}{0.062} \\
    \bottomrule
  \end{tabular*}
\end{table*}

\paragraph*{Specs at $\Ndim = 2$ to $5$.}
The default spec of Table~\ref{tab:bench_main} is one of many legal orders of the reductions, and it is not known in advance whether the order matters on the benchmark rows.
To find out, Table~\ref{tab:kun_spec_real} runs \KUNv{} with three specs besides the default on the rows at $\Ndim = 2$ to $5$.
Reducing the time axis first lowers the validation error of the default spec on most real rows at $\Ndim = 2$ and $4$, and on the 4D and 5D sine datasets the spec moves the error by orders of magnitude.
The specs use the axis letters of the rows, with \texttt{l} and \texttt{t} denoting time. Square brackets mark a joint group, whose axes are reduced together in one layer, and a power repeats a factor: $\texttt{[hw]}^3\texttt{l}^3 = \texttt{[hw][hw][hw]lll}$ is three joint \texttt{h}--\texttt{w} layers and then three time layers. Parentheses only group a sequence for the power, and their letters are still reduced one per layer: $\texttt{(tv)}^3 = \texttt{tvtvtv}$ alternates a time layer and a variable layer three times. The column Best baseline gives the baseline of Table~\ref{tab:bench_main} with the lowest mean validation error.
Two points show the result.
At $\Ndim = 2$, reducing time first lowers the validation error by up to a sixth on the two ETT rows and by about a fifth on Lorenz-96.
At $\Ndim = 4$ it lowers it by about a fifth on the 4D ERA5 dataset and by a quarter on the 4D KITTI dataset.
The order of the reductions therefore matters on real data as well, and time first is the better starting point at $\Ndim = 2$ and $4$, while at $\Ndim = 3$ the gain over the default is smaller.

\begin{table*}[!t]
  \centering
  \caption{\KUNv{} with different specs and the MLP or linear (lin.) kernel: validation and test masked
  MSE, mean over three seeds, all with the three-block candidates of
  Table~\ref{tab:kun_pick} at $d_{\mathrm{hid}} = 128$.
  Columns go from time first to time last. ${}^\ddagger$: the default spec of Table~\ref{tab:bench_main}.
  ${}^\S$: a non-default spec that Table~\ref{tab:bench_main} reports. \textbf{Bold}: the lowest mean validation error
  of the row. \underline{Underline}: the second lowest. Grey subscript, \textsf{OOM} and number format as in Table~\ref{tab:bench_main}.}
  \label{tab:kun_spec_real}
  \setlength{\tabcolsep}{2pt}
  \scriptsize
  \begin{tabular*}{\textwidth}{@{\extracolsep{\fill}}llllllllll!{\hspace{8pt}}l@{\hspace{3pt}}ll@{}}
    \toprule
    2D & & \multicolumn{2}{c}{\texttt{t}$^{3}$\texttt{v}$^{3}$} & \multicolumn{2}{c}{\texttt{{[}tv{]}}$^{3}$} & \multicolumn{2}{c}{\texttt{(}\texttt{t}\texttt{v}\texttt{)}$^{3}$} & \multicolumn{2}{c}{\llap{$^\ddagger$}\texttt{v}$^{3}$\texttt{t}$^{3}$} & \multicolumn{3}{c}{best baseline} \\
    \cmidrule(lr){3-4} \cmidrule(lr){5-6} \cmidrule(lr){7-8} \cmidrule(lr){9-10} \cmidrule(lr){11-13}
    task & kernel & val & test & val & test & val & test & val & test & model & val & test \\
    \midrule
    \texttt{sine} & MLP & \msd{0.001}{0.001} & \msd{0.001}{0.001} & \msd{0.001}{0.001} & \msd{0.001}{0.001} & \msd{0.001}{0.001} & \msd{0.001}{0.001} & \msd{0.005}{0.003} & \msd{0.010}{0.005} & Time- & \msd{0.001}{0.001} & \msd{0.001}{0.001} \\
     & lin. & \msd{\textbf{0.001}}{0.001} & \msd{\textbf{0.001}}{0.001} & \msd{\underline{0.001}}{0.001} & \msd{\underline{0.001}}{0.001} & \msd{0.001}{0.001} & \msd{0.001}{0.001} & \msd{0.001}{0.001} & \msd{0.001}{0.001} & Machine &  &  \\
    \addlinespace[2pt]
    \texttt{wavelet} & MLP & \msd{0.001}{0.001} & \msd{0.001}{0.001} & \msd{\textbf{0.001}}{0.001} & \msd{\textbf{0.001}}{0.001} & \msd{0.001}{0.001} & \msd{0.001}{0.001} & \msd{0.001}{0.001} & \msd{0.001}{0.001} & FNO & \msd{0.001}{0.001} & \msd{0.001}{0.001} \\
     & lin. & \msd{0.001}{0.001} & \msd{0.001}{0.001} & \msd{0.001}{0.001} & \msd{0.001}{0.001} & \msd{\underline{0.001}}{0.001} & \msd{\underline{0.001}}{0.001} & \msd{0.001}{0.001} & \msd{0.001}{0.001} &  &  &  \\
    \addlinespace[2pt]
    \texttt{burgers} & MLP & \msd{\textbf{0.001}}{0.001} & \msd{\textbf{0.001}}{0.001} & \msd{0.001}{0.001} & \msd{0.001}{0.001} & \msd{\underline{0.001}}{0.001} & \msd{\underline{0.001}}{0.001} & \msd{0.001}{0.001} & \msd{0.001}{0.001} & FNO & \msd{0.001}{0.001} & \msd{0.001}{0.001} \\
     & lin. & \msd{0.012}{0.001} & \msd{0.013}{0.001} & \msd{0.013}{0.001} & \msd{0.014}{0.001} & \msd{0.013}{0.001} & \msd{0.013}{0.001} & \msd{0.013}{0.001} & \msd{0.013}{0.002} &  &  &  \\
    \addlinespace[2pt]
    \texttt{lorenz96} & MLP & \llap{$^\S$}\msd{\textbf{0.103}}{0.013} & \msd{\textbf{0.107}}{0.013} & \msd{0.149}{0.024} & \msd{0.155}{0.004} & \msd{0.138}{0.017} & \msd{0.143}{0.005} & \msd{\underline{0.127}}{0.017} & \msd{\underline{0.137}}{0.009} & FNO & \msd{0.031}{0.006} & \msd{0.031}{0.003} \\
     & lin. & \msd{0.373}{0.026} & \msd{0.384}{0.011} & \msd{0.388}{0.020} & \msd{0.403}{0.008} & \msd{0.378}{0.024} & \msd{0.388}{0.006} & \msd{0.384}{0.021} & \msd{0.395}{0.005} &  &  &  \\
    \addlinespace[2pt]
    \texttt{ETTh1} & MLP & \llap{$^\S$}\msd{\textbf{0.318}}{0.032} & \msd{\textbf{0.347}}{0.027} & \msd{0.374}{0.027} & \msd{0.406}{0.016} & \msd{0.365}{0.031} & \msd{0.394}{0.018} & \msd{0.350}{0.021} & \msd{0.417}{0.017} & Time- & \msd{0.323}{0.033} & \msd{0.351}{0.033} \\
     & lin. & \msd{\underline{0.346}}{0.034} & \msd{\underline{0.373}}{0.033} & \msd{0.365}{0.026} & \msd{0.401}{0.019} & \msd{0.353}{0.025} & \msd{0.381}{0.029} & \msd{0.351}{0.022} & \msd{0.387}{0.015} & Machine &  &  \\
    \addlinespace[2pt]
    \texttt{ETTh2} & MLP & \msd{\underline{0.212}}{0.101} & \msd{\underline{0.204}}{0.111} & \msd{0.251}{0.102} & \msd{0.268}{0.162} & \msd{0.238}{0.092} & \msd{0.227}{0.128} & \msd{0.252}{0.096} & \msd{0.272}{0.143} & Time- & \msd{0.205}{0.105} & \msd{0.203}{0.130} \\
     & lin. & \llap{$^\S$}\msd{\textbf{0.209}}{0.099} & \msd{\textbf{0.204}}{0.124} & \msd{0.227}{0.091} & \msd{0.242}{0.142} & \msd{0.219}{0.098} & \msd{0.228}{0.139} & \msd{0.220}{0.097} & \msd{0.226}{0.132} & Machine &  &  \\
    \bottomrule
  \end{tabular*}
  \vspace{4pt}
  \begin{tabular*}{\textwidth}{@{\extracolsep{\fill}}llllllllll!{\hspace{8pt}}l@{\hspace{3pt}}ll@{}}
    \toprule
    3D & & \multicolumn{2}{c}{\texttt{l}$^{3}$\texttt{{[}hw{]}}$^{3}$} & \multicolumn{2}{c}{\texttt{h}$^{3}$\texttt{l}$^{3}$\texttt{w}$^{3}$} & \multicolumn{2}{c}{\texttt{w}$^{3}$\texttt{h}$^{3}$\texttt{l}$^{3}$} & \multicolumn{2}{c}{\llap{$^\ddagger$}\texttt{{[}hw{]}}$^{3}$\texttt{l}$^{3}$} & \multicolumn{3}{c}{best baseline} \\
    \cmidrule(lr){3-4} \cmidrule(lr){5-6} \cmidrule(lr){7-8} \cmidrule(lr){9-10} \cmidrule(lr){11-13}
    task & kernel & val & test & val & test & val & test & val & test & model & val & test \\
    \midrule
    \texttt{sine} & MLP & \msd{0.001}{0.001} & \msd{0.001}{0.001} & \msd{0.001}{0.001} & \msd{0.001}{0.001} & \msd{0.267}{0.295} & \msd{0.310}{0.291} & \msd{0.024}{0.010} & \msd{0.031}{0.014} & Earth- & \msd{0.019}{0.015} & \msd{0.015}{0.009} \\
     & lin. & \msd{\textbf{0.001}}{0.001} & \msd{\textbf{0.001}}{0.001} & \msd{\underline{0.001}}{0.001} & \msd{\underline{0.001}}{0.001} & \msd{0.001}{0.001} & \msd{0.001}{0.001} & \msd{0.001}{0.001} & \msd{0.001}{0.001} & former &  &  \\
    \addlinespace[2pt]
    \texttt{wavelet} & MLP & \msd{0.001}{0.001} & \msd{0.001}{0.001} & \msd{0.001}{0.001} & \msd{0.001}{0.001} & \msd{1.008}{0.001} & \msd{0.999}{0.001} & \msd{0.001}{0.001} & \msd{0.001}{0.001} & FNO & \msd{0.001}{0.001} & \msd{0.001}{0.001} \\
     & lin. & \msd{0.001}{0.001} & \msd{0.001}{0.001} & \msd{\textbf{0.001}}{0.001} & \msd{\textbf{0.001}}{0.001} & \msd{0.001}{0.001} & \msd{0.001}{0.001} & \msd{\underline{0.001}}{0.001} & \msd{\underline{0.001}}{0.001} &  &  &  \\
    \addlinespace[2pt]
    \texttt{ns} & MLP & \llap{$^\S$}\msd{\textbf{0.044}}{0.002} & \msd{\textbf{0.048}}{0.002} & \msd{0.060}{0.004} & \msd{0.065}{0.003} & \msd{0.062}{0.003} & \msd{0.066}{0.006} & \msd{\underline{0.047}}{0.002} & \msd{\underline{0.049}}{0.002} & Earth- & \msd{0.019}{0.001} & \msd{0.021}{0.002} \\
     & lin. & \msd{0.134}{0.005} & \msd{0.137}{0.007} & \msd{0.141}{0.004} & \msd{0.145}{0.005} & \msd{0.142}{0.005} & \msd{0.145}{0.007} & \msd{0.138}{0.005} & \msd{0.142}{0.008} & former &  &  \\
    \addlinespace[2pt]
    \texttt{geolife} & MLP & \msd{0.451}{0.013} & \msd{0.483}{0.019} & \msd{0.439}{0.008} & \msd{0.483}{0.011} & \msd{\underline{0.434}}{0.010} & \msd{\underline{0.489}}{0.020} & \msd{\textbf{0.430}}{0.012} & \msd{\textbf{0.483}}{0.016} & Earth- & \msd{0.378}{0.007} & \msd{0.430}{0.037} \\
     & lin. & \msd{0.554}{0.025} & \msd{0.582}{0.024} & \msd{0.551}{0.028} & \msd{0.580}{0.006} & \msd{0.559}{0.033} & \msd{0.593}{0.015} & \msd{0.563}{0.035} & \msd{0.600}{0.005} & former &  &  \\
    \addlinespace[2pt]
    \texttt{mnist} & MLP & \msd{0.575}{0.017} & \msd{0.606}{0.008} & \msd{\underline{0.508}}{0.015} & \msd{\underline{0.544}}{0.012} & \msd{0.533}{0.014} & \msd{0.575}{0.015} & \msd{0.574}{0.020} & \msd{0.610}{0.026} & Earth- & \msd{0.369}{0.028} & \msd{0.394}{0.026} \\
     & lin. & \msd{0.534}{0.023} & \msd{0.550}{0.008} & \llap{$^\S$}\msd{\textbf{0.505}}{0.018} & \msd{\textbf{0.528}}{0.005} & \msd{0.519}{0.022} & \msd{0.538}{0.015} & \msd{0.544}{0.022} & \msd{0.571}{0.014} & former &  &  \\
    \bottomrule
  \end{tabular*}
  \vspace{4pt}
  \begin{tabular*}{\textwidth}{@{\extracolsep{\fill}}llllllllll!{\hspace{8pt}}l@{\hspace{3pt}}ll@{}}
    \toprule
    4D & & \multicolumn{2}{c}{\texttt{l}$^{3}$\texttt{{[}xyz{]}}$^{3}$} & \multicolumn{2}{c}{\texttt{l}$^{3}$\texttt{x}$^{3}$\texttt{y}$^{3}$\texttt{z}$^{3}$} & \multicolumn{2}{c}{\texttt{x}$^{3}$\texttt{y}$^{3}$\texttt{z}$^{3}$\texttt{l}$^{3}$} & \multicolumn{2}{c}{\llap{$^\ddagger$}\texttt{{[}xyz{]}}$^{3}$\texttt{l}$^{3}$} & \multicolumn{3}{c}{best baseline} \\
    \cmidrule(lr){3-4} \cmidrule(lr){5-6} \cmidrule(lr){7-8} \cmidrule(lr){9-10} \cmidrule(lr){11-13}
    task & kernel & val & test & val & test & val & test & val & test & model & val & test \\
    \midrule
    \texttt{sine} & MLP & \msd{0.001}{0.001} & \msd{0.001}{0.001} & \msd{0.001}{0.001} & \msd{0.001}{0.001} & \msd{1.006}{0.063} & \msd{1.034}{0.052} & \msd{0.164}{0.066} & \msd{0.189}{0.102} & FNO & \msd{0.069}{0.023} & \msd{0.049}{0.011} \\
     & lin. & \msd{\underline{0.001}}{0.001} & \msd{\underline{0.001}}{0.001} & \llap{$^\S$}\msd{\textbf{0.001}}{0.001} & \msd{\textbf{0.001}}{0.001} & \msd{0.499}{0.052} & \msd{0.507}{0.030} & \msd{0.011}{0.007} & \msd{0.009}{0.007} &  &  &  \\
    \addlinespace[2pt]
    \texttt{wavelet} & MLP & \msd{\textbf{0.001}}{0.001} & \msd{\textbf{0.001}}{0.001} & \msd{\underline{0.001}}{0.001} & \msd{\underline{0.001}}{0.001} & \msd{1.009}{0.001} & \msd{1.008}{0.001} & \msd{0.002}{0.001} & \msd{0.002}{0.001} & FNO & \msd{0.001}{0.001} & \msd{0.001}{0.001} \\
     & lin. & \msd{0.001}{0.001} & \msd{0.001}{0.001} & \msd{0.001}{0.001} & \msd{0.001}{0.001} & \msd{0.004}{0.005} & \msd{0.004}{0.005} & \msd{0.001}{0.001} & \msd{0.001}{0.001} &  &  &  \\
    \addlinespace[2pt]
    \texttt{era5} & MLP & \llap{$^\S$}\msd{\textbf{0.166}}{0.003} & \msd{\textbf{0.168}}{0.003} & \msd{0.168}{0.004} & \msd{0.170}{0.002} & \msd{0.210}{0.005} & \msd{0.215}{0.004} & \msd{0.208}{0.005} & \msd{0.211}{0.004} & FNO & \msd{0.211}{0.005} & \msd{0.214}{0.003} \\
     & lin. & \msd{0.179}{0.002} & \msd{0.182}{0.001} & \msd{\underline{0.167}}{0.003} & \msd{\underline{0.169}}{0.002} & \msd{0.201}{0.005} & \msd{0.204}{0.003} & \msd{0.205}{0.003} & \msd{0.210}{0.002} &  &  &  \\
    \addlinespace[2pt]
    \texttt{kitti} & MLP & \msd{\underline{0.379}}{0.030} & \msd{\underline{0.381}}{0.024} & \llap{$^\S$}\msd{\textbf{0.375}}{0.018} & \msd{\textbf{0.382}}{0.016} & \msd{0.804}{0.095} & \msd{0.786}{0.171} & \msd{0.521}{0.061} & \msd{0.517}{0.055} & FNO & \msd{0.397}{0.046} & \msd{0.393}{0.032} \\
     & lin. & \msd{0.400}{0.032} & \msd{0.402}{0.027} & \msd{0.384}{0.023} & \msd{0.391}{0.025} & \msd{0.495}{0.050} & \msd{0.499}{0.018} & \msd{0.507}{0.034} & \msd{0.494}{0.037} &  &  &  \\
    \bottomrule
  \end{tabular*}
  \vspace{4pt}
  \begin{tabular*}{\textwidth}{@{\extracolsep{\fill}}llllllllll!{\hspace{8pt}}l@{\hspace{3pt}}ll@{}}
    \toprule
    5D & & \multicolumn{2}{c}{\texttt{l}$^{3}$\texttt{{[}wxyz{]}}$^{3}$} & \multicolumn{2}{c}{\texttt{(}\texttt{l}\texttt{{[}wxyz{]}}\texttt{)}$^{3}$} & \multicolumn{2}{c}{\texttt{(}\texttt{{[}wxyz{]}}\texttt{l}\texttt{)}$^{3}$} & \multicolumn{2}{c}{\llap{$^\ddagger$}\texttt{{[}wxyz{]}}$^{3}$\texttt{l}$^{3}$} & \multicolumn{3}{c}{best baseline} \\
    \cmidrule(lr){3-4} \cmidrule(lr){5-6} \cmidrule(lr){7-8} \cmidrule(lr){9-10} \cmidrule(lr){11-13}
    task & kernel & val & test & val & test & val & test & val & test & model & val & test \\
    \midrule
    \texttt{sine} & MLP & \msd{\underline{0.001}}{0.001} & \msd{\underline{0.001}}{0.001} & \msd{0.002}{0.002} & \msd{0.005}{0.005} & \msd{0.076}{0.024} & \msd{0.102}{0.036} & \msd{0.622}{0.132} & \msd{0.624}{0.159} & FNO & \msd{0.319}{0.093} & \msd{0.188}{0.024} \\
     & lin. & \llap{$^\S$}\msd{\textbf{0.001}}{0.001} & \msd{\textbf{0.001}}{0.001} & \msd{0.030}{0.014} & \msd{0.024}{0.009} & \msd{0.322}{0.070} & \msd{0.233}{0.028} & \msd{0.341}{0.115} & \msd{0.297}{0.049} &  &  &  \\
    \addlinespace[2pt]
    \texttt{wavelet} & MLP & \multicolumn{2}{c}{\textsf{OOM}} & \multicolumn{2}{c}{\textsf{OOM}} & \msd{\underline{0.001}}{0.001} & \msd{\underline{0.001}}{0.001} & \msd{0.009}{0.001} & \msd{0.009}{0.002} & -- & -- & -- \\
     & lin. & \multicolumn{2}{c}{\textsf{OOM}} & \multicolumn{2}{c}{\textsf{OOM}} & \msd{\textbf{0.001}}{0.001} & \msd{\textbf{0.001}}{0.001} & \msd{0.001}{0.001} & \msd{0.001}{0.001} &  &  &  \\
    \bottomrule
  \end{tabular*}
\end{table*}

\paragraph*{Rank counts.}
With $22$ rows and seventeen learned models, Tables~\ref{tab:bench_main} and~\ref{tab:extra_baselines} are difficult to read per model, and a ranking based on a single rounding could hinge on ties.
Table~\ref{tab:rank_counts_main} and Table~\ref{tab:rank_counts} therefore count, for each model of Table~\ref{tab:bench_main}, the rows on which it is first, in the top two and in the top three, once at the printed precision of the tables (Table~\ref{tab:rank_counts_main}) and once on the raw masked MSE rounded to two decimals, a coarser rounding on which more models tie (Table~\ref{tab:rank_counts}).
\KUNv{} has the most first places under both roundings.
The counts are taken separately on the $10$ synthetic rows (sine and wavelet), the $12$ real rows (the PDE, Lorenz-96 and real-world datasets) and all $22$ rows. On each row the learned models of Table~\ref{tab:bench_main} are ranked, ties share a rank, and Zero, Last and Copy are left out.
Third-party models of one kind share a column, which takes the rank of its best member on each row. Transf.\ 3rd-party pools PatchTST, Earthformer and SwiFT. Mamba 3rd-party pools Mamba-4D, TimeMachine and VideoMamba. U-Net 3rd-party is the U-Net-4D and Video pred.\ is SimVP.
A model is counted only on the rows of the ranks it supports: Linear on the $11$ rows at $\Ndim \leq 2$, the third-party Transformers on the $20$ rows at $\Ndim \leq 4$, and SimVP on the $5$ rows at $\Ndim = 3$. The counts are therefore not normalised.
Two points show the result.
At the printed precision \KUNv{} is first on $15$ of the $22$ rows and FNO on $7$.
On the coarser rounding the counts grow with the ties, to $17$ for \KUNv{} and $10$ for FNO.
The lead of \KUNv{} in first places therefore does not depend on the rounding.
The printed precision has a floor of $10^{-3}$ in masked MSE, about one-thousandth of the error of the Zero predictor, and we count a row on which a model reaches it as solved by that model.
Eight of the $15$ first places of \KUNv{} are ties. Seven lie at the floor, on the sine rows at $\Ndim = 1$ and $2$, the wavelet rows at $\Ndim = 1$ to $4$ and 2D Burgers, and one lies at $0.010$ on 1D Burgers, within one standard deviation.
\KUNv{} is first alone on seven rows: the sine rows at $\Ndim = 3$ to $5$, 5D wavelet, 2D ETTh1, ERA5 and KITTI.

\begin{table*}[!t]
  \centering
  \caption{Rank counts as in Table~\ref{tab:rank_counts_main}, ranked on the raw masked MSE rounded to two decimals, so more models tie.}
  \label{tab:rank_counts}
  \setlength{\tabcolsep}{3pt}
  \scriptsize
  \begin{tabular*}{\textwidth}{@{\extracolsep{\fill}}llllllllll}
    \toprule
     &  & \KUNv{} & FNO & U-NO & \twoline{Transf.}{3rd-party} & Linear & \twoline{Mamba}{3rd-party} & \twoline{Video}{pred.} & \twoline{U-Net}{3rd-party} \\
    \midrule
    Synthetic & 1st & 10 & 6 & 5 & 4 & 3 & 3 & 1 & 0 \\
     & top 2 & 10 & 9 & 6 & 5 & 4 & 5 & 1 & 0 \\
     & top 3 & 10 & 9 & 8 & 6 & 4 & 5 & 2 & 1 \\
    \cmidrule(l){1-10}
    Real & 1st & 7 & 4 & 2 & 4 & 2 & 3 & 0 & 0 \\
     & top 2 & 8 & 7 & 4 & 7 & 6 & 4 & 1 & 0 \\
     & top 3 & 10 & 9 & 9 & 9 & 6 & 6 & 2 & 0 \\
    \cmidrule(l){1-10}
    All & 1st & 17 & 10 & 7 & 8 & 5 & 6 & 1 & 0 \\
     & top 2 & 18 & 16 & 10 & 12 & 10 & 9 & 2 & 0 \\
     & top 3 & 20 & 18 & 17 & 15 & 10 & 11 & 4 & 1 \\
    \bottomrule
  \end{tabular*}
\end{table*}

\paragraph*{Ranking without per-row choice.}
Table~\ref{tab:rank_robust} counts the ranks with one fixed configuration per column on every row.
The columns are the four \KUNv{} candidates (default spec, $d_{\mathrm{hid}} = 128$) and both widths of FNO and U-NO, and the rows are ranked over these eight columns only, at the printed precision, with ties sharing a rank. Linear, MLP and the third-party models are left out, so the counts differ from those of Table~\ref{tab:rank_counts_main}.

\begin{table*}[!t]
  \centering
  \caption{Rank counts without any per-row choice, in the layout of Table~\ref{tab:rank_counts}. Each column is one fixed configuration of Tables~\ref{tab:kun_pick} and~\ref{tab:width_pick}, used on every row, with the hidden width $d_{\mathrm{hid}}$ in the header. 3b: three blocks. 1b: one block. Top block: mean over the three seeds. Other blocks: one seed each. In each block, Synthetic, Real and All count the $10$ synthetic rows, the $12$ real rows and all $22$ rows.}
  \label{tab:rank_robust}
  \setlength{\tabcolsep}{2.8pt}
  \scriptsize
  \begin{tabular*}{\textwidth}{@{\extracolsep{\fill}}llllllllll}
    \toprule
    & & \twoline{\KUNv{} 3b}{MLP} & \twoline{\KUNv{} 3b}{lin.} & \twoline{\KUNv{} 1b}{MLP} & \twoline{\KUNv{} 1b}{lin.} & \twoline{FNO}{$8$} & \twoline{FNO}{$32$} & \twoline{U-NO}{$8$} & \twoline{U-NO}{$32$} \\
    \midrule
    \multicolumn{10}{l}{\emph{mean over the three seeds}} \\
    Synthetic & 1st & 3 & 8 & 3 & 5 & 3 & 5 & 1 & 4 \\
     & top 2 & 5 & 8 & 4 & 8 & 4 & 8 & 2 & 4 \\
     & top 3 & 7 & 10 & 6 & 8 & 5 & 9 & 4 & 5 \\
    \cmidrule(l){1-10}
    Real & 1st & 3 & 1 & 2 & 4 & 2 & 6 & 2 & 2 \\
     & top 2 & 3 & 7 & 3 & 6 & 4 & 6 & 2 & 5 \\
     & top 3 & 8 & 7 & 4 & 7 & 4 & 7 & 3 & 7 \\
    \cmidrule(l){1-10}
    All & 1st & 6 & 9 & 5 & 9 & 5 & 11 & 3 & 6 \\
     & top 2 & 8 & 15 & 7 & 14 & 8 & 14 & 4 & 9 \\
     & top 3 & 15 & 17 & 10 & 15 & 9 & 16 & 7 & 12 \\
    \midrule
    \multicolumn{10}{l}{\emph{seed $2006$ alone}} \\
    Synthetic & 1st & 4 & 8 & 4 & 5 & 4 & 6 & 2 & 4 \\
     & top 2 & 7 & 9 & 4 & 7 & 4 & 7 & 4 & 4 \\
     & top 3 & 7 & 10 & 6 & 8 & 5 & 9 & 4 & 6 \\
    \cmidrule(l){1-10}
    Real & 1st & 3 & 2 & 2 & 4 & 1 & 5 & 1 & 2 \\
     & top 2 & 5 & 4 & 3 & 6 & 4 & 6 & 2 & 6 \\
     & top 3 & 8 & 6 & 6 & 7 & 5 & 7 & 3 & 8 \\
    \cmidrule(l){1-10}
    All & 1st & 7 & 10 & 6 & 9 & 5 & 11 & 3 & 6 \\
     & top 2 & 12 & 13 & 7 & 13 & 8 & 13 & 6 & 10 \\
     & top 3 & 15 & 16 & 12 & 15 & 10 & 16 & 7 & 14 \\
    \midrule
    \multicolumn{10}{l}{\emph{seed $2016$ alone}} \\
    Synthetic & 1st & 5 & 8 & 4 & 5 & 1 & 6 & 1 & 4 \\
     & top 2 & 6 & 8 & 4 & 8 & 5 & 8 & 2 & 5 \\
     & top 3 & 8 & 10 & 6 & 8 & 6 & 9 & 4 & 5 \\
    \cmidrule(l){1-10}
    Real & 1st & 2 & 2 & 2 & 3 & 1 & 5 & 1 & 1 \\
     & top 2 & 4 & 6 & 3 & 6 & 4 & 6 & 2 & 4 \\
     & top 3 & 8 & 7 & 5 & 7 & 5 & 7 & 2 & 6 \\
    \cmidrule(l){1-10}
    All & 1st & 7 & 10 & 6 & 8 & 2 & 11 & 2 & 5 \\
     & top 2 & 10 & 14 & 7 & 14 & 9 & 14 & 4 & 9 \\
     & top 3 & 16 & 17 & 11 & 15 & 11 & 16 & 6 & 11 \\
    \midrule
    \multicolumn{10}{l}{\emph{seed $2026$ alone}} \\
    Synthetic & 1st & 3 & 8 & 2 & 5 & 3 & 5 & 1 & 3 \\
     & top 2 & 6 & 8 & 4 & 8 & 5 & 6 & 2 & 4 \\
     & top 3 & 6 & 10 & 6 & 8 & 5 & 9 & 4 & 6 \\
    \cmidrule(l){1-10}
    Real & 1st & 3 & 1 & 3 & 2 & 2 & 6 & 1 & 2 \\
     & top 2 & 4 & 5 & 3 & 5 & 3 & 6 & 2 & 6 \\
     & top 3 & 9 & 7 & 3 & 7 & 3 & 7 & 4 & 6 \\
    \cmidrule(l){1-10}
    All & 1st & 6 & 9 & 5 & 7 & 5 & 11 & 2 & 5 \\
     & top 2 & 10 & 13 & 7 & 13 & 8 & 12 & 4 & 10 \\
     & top 3 & 15 & 17 & 9 & 15 & 8 & 16 & 8 & 12 \\
    \bottomrule
  \end{tabular*}
\end{table*}

\FloatBarrier

\FloatBarrier
\section{Computational Cost}\label{app:cost}
\subsection{Cost from rank $1$ to $5$}\label{app:cost_1to5}
\begin{figure}[!h]
\centering
\includegraphics[width=\textwidth]{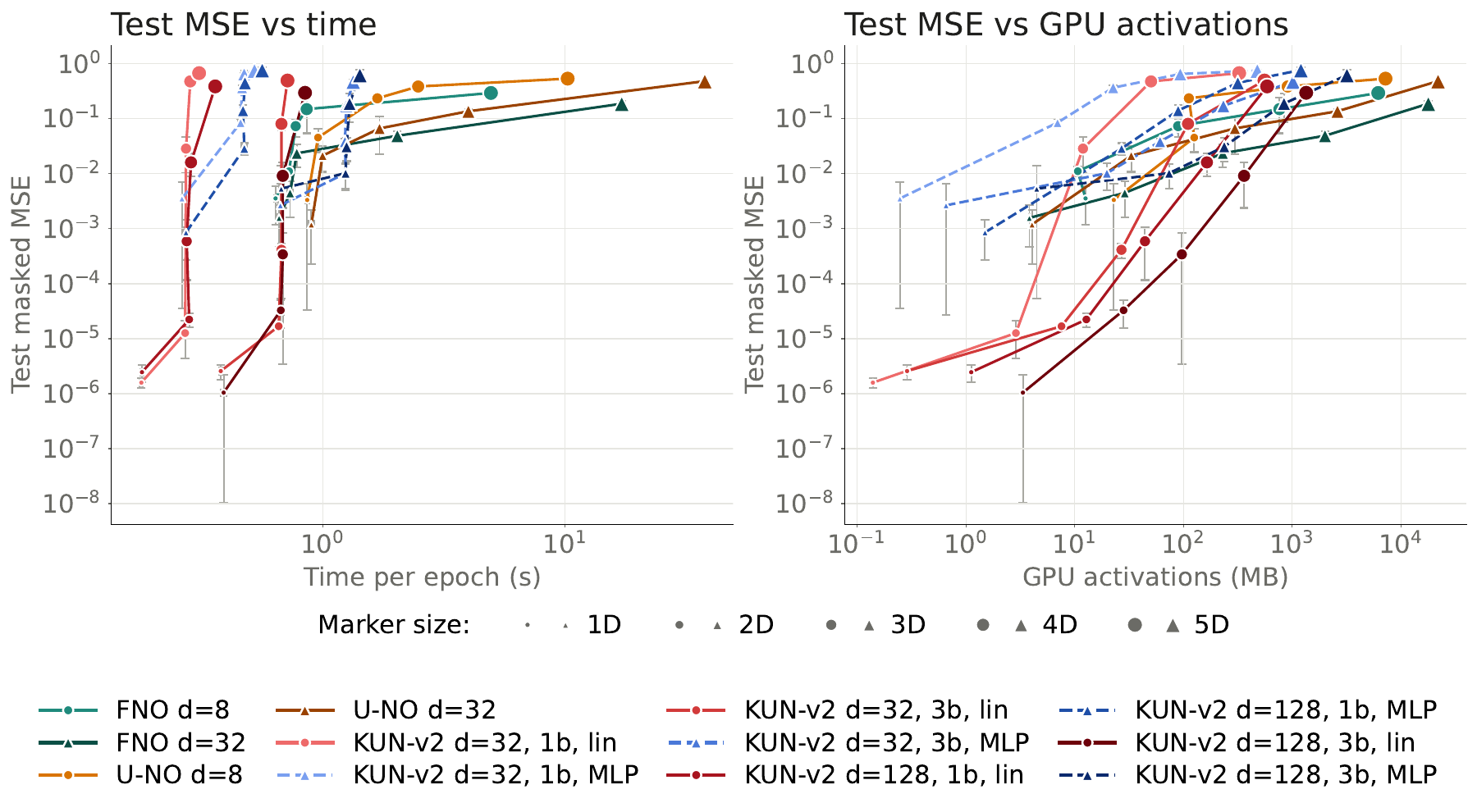}
\caption{Test masked MSE of FNO, U-NO and \KUNv{} on the sine field from $\Ndim = 1$ to $5$, against the time per epoch (left) and the GPU activation memory (right), with one point per rank.
Marker size grows with the rank.
Grey bars: $\pm$ one standard deviation over three seeds.
Logarithmic axes.}
\label{fig:fno_uno_kun_vs_E}
\end{figure}

Fig.~\ref{fig:cost} shows that the cost of \KUNv{} grows slowly with the rank, but not what accuracy that cost buys.
To weigh both at once, Figure~\ref{fig:fno_uno_kun_vs_E} places every model by its test error and its cost on the sine field from $\Ndim = 1$ to $5$.
At the same or a lower error, \KUNv{} is the cheaper model, and its saving in time and memory grows with the rank.

The figure compares FNO and U-NO at $d_{\mathrm{hid}} = 8$ and at the $d_{\mathrm{hid}} = 32$ of Table~\ref{tab:bench_main} with four sizes of \KUNv{}: one or three blocks at $d_{\mathrm{hid}} = 32$ or $128$, each with the linear or the MLP kernel. We call the three-block linear \KUNv{} at $d_{\mathrm{hid}} = 128$ with the default spec the default linear \KUNv{}.
\KUNv{} is red with the linear kernel and blue and dashed with the MLP kernel, darker for the larger sizes; FNO is teal and U-NO orange. Circles and triangles separate $d_{\mathrm{hid}} = 8$ from $32$ for FNO and U-NO, and the linear from the MLP kernel for \KUNv{}.
The test error follows the protocol of Table~\ref{tab:bench_main} and is the mean over three seeds.
The cost comes from a separate run of three epochs on one A100 GPU, so it differs slightly from Table~\ref{tab:cost_5d}: the time per epoch is the median of epochs $2$ and $3$, and the activation memory is the peak allocated GPU memory minus the memory still allocated after the first epoch. For FNO and U-NO at $d_{\mathrm{hid}} = 32$ at $\Ndim = 1$ to $4$ it is the peak of one training step after two initial steps, because their peak over the run there comes from an allocation made once in the first steps.

At $\Ndim = 1$ to $4$ the default linear \KUNv{} is more accurate than FNO at $d_{\mathrm{hid}} = 32$ at every rank, and at $\Ndim = 4$ it still takes $0.69$\,s against $2.03$\,s per epoch and $0.36$\,GB against $2.00$\,GB of activations.
At $\Ndim = 5$ its test masked MSE of $0.297$ matches the $0.295$ of FNO at $d_{\mathrm{hid}} = 8$, in $0.85$\,s against $4.94$\,s and with $1.34$\,GB against $6.19$\,GB.
At matched accuracy \KUNv{} is therefore the cheaper model, the more so the higher the rank. Only FNO at $d_{\mathrm{hid}} = 32$ at $\Ndim = 5$ reaches an error that no \KUNv{} of the figure matches, and the \KUNv{} specs that do match it are compared in \apxsec{app:cost_matched}.

\FloatBarrier
\subsection{Cost per element up to $\Ndim = 8$}\label{app:cost_nd8}
Theorem~\ref{thm:complexity} bounds the cost of \KUNv{} by $O(E)$ for every spec, but the benchmark checks this bound only up to $\Ndim = 5$.
To test the bound further, Figure~\ref{fig:spec_cost_vs_E} measures the cost per cell of one training step from $\Ndim = 3$ to $8$, while $E$ grows $32768\times$, using the cheapest and the most expensive spec of \KUNv{} alongside FNO and U-NO.
The cost per cell of \KUNv{} does not rise with either spec, so its cost grows as $O(E)$; by contrast, the time of FNO grows as $E \log E$, and that of U-NO grows at least as fast.

Nothing is trained. One sample is an input and a target of shape $8 \times \cdots \times 8$ with $\Ndim$ axes and one channel, drawn from a standard normal distribution. The first axis is time, and its second half is masked as in Table~\ref{tab:bench_main}.
The models are two \KUNv{}, one block at $d_{\mathrm{hid}} = 32$ with the linear kernel and three residual blocks at $d_{\mathrm{hid}} = 128$ with the MLP kernel, each with the fully joint spec (fj) and the axis by axis spec (sq) of \apxsec{app:spec_ablation}, together with FNO and U-NO at $d_{\mathrm{hid}} = 8$ and $32$.
One step runs the forward pass, the masked MSE, the backward pass, gradient clipping and the AdamW update on one A100 GPU with $40$\,GB.
A step has a fixed cost that does not depend on the batch size $B$, arising from kernel launches, weights, gradients, optimizer states and workspaces. To keep it out, we measure the summed GPU kernel time $\tau(B)$ (PyTorch profiler, mean of five steps) and the peak allocated memory $\mu(B)$ at five batch sizes, from $60$ to $100\%$ of the largest batch that fills about half of the GPU memory, and fit $\tau(B) = \tau_0 + \tau_1 B$ and $\mu(B) = \mu_0 + \mu_1 B$ by least squares.
The slopes $\tau_1$ and $\mu_1$ are the cost of one more sample, and $\tau_1/E$ and $\mu_1/E$ the cost per cell. A cost proportional to $E$ then gives a flat line, whereas a cost proportional to $E \log E$ a line that rises with $\Ndim$, since $\log_2 E = 3\Ndim$.
Below $\Ndim = 3$ the work that does not grow with $E$ dominates every model, and U-NO spends $99\%$ of its GPU time in the interpolation kernels of PyTorch on axes of eight points, so the figure starts at $\Ndim = 3$.
Each curve is divided by its own value at $\Ndim = 3$, so that all models start at $1$; the panels therefore compare how the cost grows, not its level.

Two points show the result.
For the \KUNv{} with one block at $d_{\mathrm{hid}} = 32$, the GPU time per cell stays between $0.69$ and $0.92$\,ns with the fully joint spec and between $2.7$ and $3.2$\,ns with the axis by axis spec at every rank from $3$ to $8$.
The GPU time per cell of FNO at $d_{\mathrm{hid}} = 8$ grows $1.5\times$ from $\Ndim = 3$ to $7$, from $18.9$ to $28.8$\,ns, and that of U-NO grows $3.4\times$, from $35.8$ to $121$\,ns.
The $O(E)$ bound of Theorem~\ref{thm:complexity} therefore holds up to $\Ndim = 8$ for both specs, the spec changes only the constant factor, and the Fourier transforms cause FNO and U-NO to grow faster than \KUNv{}.

\FloatBarrier
\subsection{Cost at matched accuracy}\label{app:cost_matched}
Fig.~\ref{fig:cost} compares the cost of models at fixed sizes, not at the accuracy each one reaches.
To compare cost at the reported accuracy, Tables~\ref{tab:cost_5d} and~\ref{tab:cost_era5} put the cost and the test error of every reported \KUNv{} next to FNO and U-NO on the 5D sine dataset and on the real 4D ERA5 dataset.
On both rows the \KUNv{} mean has a lower error, a shorter time per epoch and a lower peak memory than the FNO and the U-NO means, and only the parameter count can favour the baselines.

The \KUNv{} rows are the eight with three blocks at $d_{\mathrm{hid}} = 128$ that Tables~\ref{tab:bench_main}, \ref{tab:kun_pick} and~\ref{tab:kun_spec_real} report on the row: two space-first and two time-first specs, each with the MLP and the linear kernel. FNO and U-NO run at $d_{\mathrm{hid}} = 32$, the width of Table~\ref{tab:bench_main}, and at $d_{\mathrm{hid}} = 8$.
All numbers come from the runs behind those tables and are means over three seeds, so the error of each row is the one printed there.
Time and memory are measured as for Fig.~\ref{fig:cost} (\apxsec{app:impl_cost}): the time per epoch is the mean over the epochs of a run with the first one dropped, and the peak memory leaves out the training data held on the GPU, $1.02$\,GB on the 5D sine dataset and $0.21$\,GB on ERA5.
The \KUNv{} mean is the arithmetic mean over the eight \KUNv{} rows, and the FNO and U-NO means are taken over their two widths.

On the 5D sine dataset the \KUNv{} mean has a validation masked MSE of $0.174$ against $0.350$ for the FNO mean, then a test masked MSE of $0.161$ against $0.241$, and takes $2.63$\,s per epoch and $7.13$\,GB, $4.7\times$ less time and $2.2\times$ less memory than the FNO mean.
On ERA5 its validation masked MSE of $0.188$ is $1.1\times$ lower than the $0.213$ of the FNO mean, and its test masked MSE of $0.191$ is then also $1.1\times$ lower, with $1.6\times$ less time and $1.6\times$ less memory.
The cost advantage of Fig.~\ref{fig:cost} therefore holds at the accuracy each model reaches, on synthetic and on real data.

\providecommand{\frd}[1]{\,{\fontsize{6pt}{7pt}\selectfont\textcolor{gray}{$\downarrow$#1$\times$}}}
\providecommand{\fru}[1]{\,{\fontsize{6pt}{7pt}\selectfont\textcolor{gray}{$\uparrow$#1$\times$}}}
\begin{table}[!h]
\centering
\caption{Cost, validation error and test error of \KUNv{}, FNO and U-NO on the 5D sine dataset, mean over three seeds.
\textbf{Bold}: FNO at $d_{\mathrm{hid}} = 32$, the width of Table~\ref{tab:bench_main}.
Grey arrow: how many times lower ($\downarrow$) or higher ($\uparrow$) the \KUNv{} value is than that of the row named in the italic line above.
${}^\ddagger$: the default spec. ${}^\S$: the spec of Table~\ref{tab:bench_main}.
Number format as in Table~\ref{tab:bench_main}.}
\label{tab:cost_5d}
\scriptsize
\setlength{\tabcolsep}{4pt}
\begin{tabular}{@{}llllllll@{}}
\toprule
Model & Spec & Kernel & Params & Val MSE & Test MSE & Time per epoch (s) & \begin{tabular}[b]{@{}l@{}}Peak memory,\\ data excluded (GB)\end{tabular} \\
\midrule
U-NO, $d_{\mathrm{hid}}{=}8$ & -- & -- & 0.84M & 0.605 & 0.537 & 11.8 & 9.46 \\
U-NO, $d_{\mathrm{hid}}{=}32$ & -- & -- & 13.4M & 0.529 & 0.484 & 42.3 & 30.7 \\
FNO, $d_{\mathrm{hid}}{=}8$ & -- & -- & 0.79M & 0.380 & 0.295 & 5.52 & 7.62 \\
\textbf{FNO, $\boldsymbol{d_{\mathrm{hid}}{=}32}$} & \textbf{--} & \textbf{--} & \textbf{12.6M} & \textbf{0.319} & \textbf{0.188} & \textbf{19.1} & \textbf{23.9} \\
\midrule
\multicolumn{8}{@{}l}{\textit{Compared to FNO, $d_{\mathrm{hid}}{=}32$}} \\
\KUNv{} & \texttt{(}\texttt{[wxyz]}\texttt{l}\texttt{)}$^{3}$ & MLP & 4.95M\frd{2.5} & 0.076\frd{4.2} & 0.102\frd{1.8} & 1.78\frd{10.7} & 4.37\frd{5.5} \\
\KUNv{} & \texttt{(}\texttt{[wxyz]}\texttt{l}\texttt{)}$^{3}$ & lin. & 4.36M\frd{2.9} & 0.322\fru{1.0} & 0.233\fru{1.2} & 0.98\frd{19.4} & 2.19\frd{10.9} \\
\KUNv{} & \llap{$^\ddagger$}\texttt{[wxyz]}$^{3}$\texttt{l}$^{3}$ & MLP & 4.95M\frd{2.5} & 0.622\fru{1.9} & 0.624\fru{3.3} & 1.57\frd{12.1} & 3.71\frd{6.4} \\
\KUNv{} & \llap{$^\ddagger$}\texttt{[wxyz]}$^{3}$\texttt{l}$^{3}$ & lin. & 4.36M\frd{2.9} & 0.342\fru{1.1} & 0.297\fru{1.6} & 0.90\frd{21.3} & 2.03\frd{11.8} \\
\KUNv{} & \texttt{(}\texttt{l}\texttt{[wxyz]}\texttt{)}$^{3}$ & MLP & 6.13M\frd{2.1} & 0.002\frd{139} & 0.005\frd{35} & 4.78\frd{4.0} & 13.6\frd{1.8} \\
\KUNv{} & \texttt{(}\texttt{l}\texttt{[wxyz]}\texttt{)}$^{3}$ & lin. & 5.53M\frd{2.3} & 0.030\frd{10.6} & 0.024\frd{7.9} & 2.52\frd{7.6} & 6.81\frd{3.5} \\
\KUNv{} & \texttt{l}$^{3}$\texttt{[wxyz]}$^{3}$ & MLP & 6.13M\frd{2.1} & 0.001\frd{${>}10^4$} & 0.001\frd{${>}10^3$} & 5.66\frd{3.4} & 16.6\frd{1.4} \\
\KUNv{} & \llap{$^\S$}\texttt{l}$^{3}$\texttt{[wxyz]}$^{3}$ & lin. & 5.53M\frd{2.3} & 0.001\frd{${>}10^5$} & 0.001\frd{${>}10^5$} & 2.88\frd{6.6} & 7.74\frd{3.1} \\
\midrule
\multicolumn{8}{@{}l}{\textit{Compared to U-NO, mean}} \\
U-NO, mean & -- & -- & 7.14M & 0.567 & 0.510 & 27.1 & 20.1 \\
\KUNv{}, mean & -- & -- & 5.24M\frd{1.4} & 0.174\frd{3.3} & 0.161\frd{3.2} & 2.63\frd{10.3} & 7.13\frd{2.8} \\
\midrule
\multicolumn{8}{@{}l}{\textit{Compared to FNO, mean}} \\
FNO, mean & -- & -- & 6.69M & 0.350 & 0.241 & 12.3 & 15.8 \\
\KUNv{}, mean & -- & -- & 5.24M\frd{1.3} & 0.174\frd{2.0} & 0.161\frd{1.5} & 2.63\frd{4.7} & 7.13\frd{2.2} \\
\bottomrule
\end{tabular}
\end{table}

\providecommand{\frd}[1]{\,{\fontsize{6pt}{7pt}\selectfont\textcolor{gray}{$\downarrow$#1$\times$}}}
\providecommand{\fru}[1]{\,{\fontsize{6pt}{7pt}\selectfont\textcolor{gray}{$\uparrow$#1$\times$}}}
\begin{table}[!h]
\centering
\caption{Cost, validation error and test error of \KUNv{}, FNO and U-NO on the 4D ERA5 dataset, in the layout of Table~\ref{tab:cost_5d}.
Marks and number format as in Table~\ref{tab:cost_5d}.}
\label{tab:cost_era5}
\scriptsize
\setlength{\tabcolsep}{4pt}
\begin{tabular}{@{}llllllll@{}}
\toprule
Model & Spec & Kernel & Params & Val MSE & Test MSE & Time per epoch (s) & \begin{tabular}[b]{@{}l@{}}Peak memory,\\ data excluded (GB)\end{tabular} \\
\midrule
U-NO, $d_{\mathrm{hid}}{=}8$ & -- & -- & 0.40M & 0.225 & 0.228 & 2.84 & 2.00 \\
U-NO, $d_{\mathrm{hid}}{=}32$ & -- & -- & 6.36M & 0.214 & 0.217 & 8.58 & 6.62 \\
FNO, $d_{\mathrm{hid}}{=}8$ & -- & -- & 0.20M & 0.216 & 0.219 & 1.16 & 1.60 \\
\textbf{FNO, $\boldsymbol{d_{\mathrm{hid}}{=}32}$} & \textbf{--} & \textbf{--} & \textbf{3.16M} & \textbf{0.211} & \textbf{0.214} & \textbf{3.69} & \textbf{4.78} \\
\midrule
\multicolumn{8}{@{}l}{\textit{Compared to FNO, $d_{\mathrm{hid}}{=}32$}} \\
\KUNv{} & \texttt{x}$^{3}$\texttt{y}$^{3}$\texttt{z}$^{3}$\texttt{l}$^{3}$ & MLP & 3.77M\fru{1.2} & 0.210\frd{1.0} & 0.215\fru{1.0} & 2.55\frd{1.4} & 3.17\frd{1.5} \\
\KUNv{} & \texttt{x}$^{3}$\texttt{y}$^{3}$\texttt{z}$^{3}$\texttt{l}$^{3}$ & lin. & 2.58M\frd{1.2} & 0.201\frd{1.0} & 0.204\frd{1.0} & 1.29\frd{2.9} & 1.48\frd{3.2} \\
\KUNv{} & \llap{$^\ddagger$}\texttt{[xyz]}$^{3}$\texttt{l}$^{3}$ & MLP & 2.61M\frd{1.2} & 0.208\frd{1.0} & 0.211\frd{1.0} & 1.28\frd{2.9} & 0.39\frd{12.1} \\
\KUNv{} & \llap{$^\ddagger$}\texttt{[xyz]}$^{3}$\texttt{l}$^{3}$ & lin. & 2.02M\frd{1.6} & 0.205\frd{1.0} & 0.210\frd{1.0} & 0.70\frd{5.3} & 0.24\frd{19.5} \\
\KUNv{} & \texttt{l}$^{3}$\texttt{x}$^{3}$\texttt{y}$^{3}$\texttt{z}$^{3}$ & MLP & 4.65M\fru{1.5} & 0.168\frd{1.3} & 0.170\frd{1.3} & 2.46\frd{1.5} & 3.59\frd{1.3} \\
\KUNv{} & \texttt{l}$^{3}$\texttt{x}$^{3}$\texttt{y}$^{3}$\texttt{z}$^{3}$ & lin. & 3.46M\fru{1.1} & 0.167\frd{1.3} & 0.169\frd{1.3} & 1.28\frd{2.9} & 1.74\frd{2.7} \\
\KUNv{} & \llap{$^\S$}\texttt{l}$^{3}$\texttt{[xyz]}$^{3}$ & MLP & 7.31M\fru{2.3} & 0.166\frd{1.3} & 0.168\frd{1.3} & 1.47\frd{2.5} & 3.58\frd{1.3} \\
\KUNv{} & \texttt{l}$^{3}$\texttt{[xyz]}$^{3}$ & lin. & 6.72M\fru{2.1} & 0.179\frd{1.2} & 0.182\frd{1.2} & 0.83\frd{4.5} & 1.78\frd{2.7} \\
\midrule
\multicolumn{8}{@{}l}{\textit{Compared to U-NO, mean}} \\
U-NO, mean & -- & -- & 3.38M & 0.220 & 0.223 & 5.71 & 4.31 \\
\KUNv{}, mean & -- & -- & 4.14M\fru{1.2} & 0.188\frd{1.2} & 0.191\frd{1.2} & 1.48\frd{3.9} & 2.00\frd{2.2} \\
\midrule
\multicolumn{8}{@{}l}{\textit{Compared to FNO, mean}} \\
FNO, mean & -- & -- & 1.68M & 0.213 & 0.216 & 2.43 & 3.19 \\
\KUNv{}, mean & -- & -- & 4.14M\fru{2.5} & 0.188\frd{1.1} & 0.191\frd{1.1} & 1.48\frd{1.6} & 2.00\frd{1.6} \\
\bottomrule
\end{tabular}
\end{table}

\FloatBarrier
\section{Spec, Kernel, Depth and Width Ablations}\label{app:ablations}
\label{app:spec_ablation}\label{app:spec_families}\label{app:spec_search}

\paragraph*{Motivation.}
The spec string is the only argument that changes when \KUNv{} is retargeted to
a new rank. The question here is therefore how much it is worth next to the ordinary
capacity hyperparameters: at fixed data and budget, how far apart do two legal specs land,
and is the best one a property of the architecture or of the data?
We run the sweep on both synthetic families, the standing sine field and the
travelling wavelet bank of \apxsec{app:data}, because the two differ in
exactly one property, namely whether the pattern moves, and that property is what a
spec schedules against.
The spec family moves the error about as much as the width does, but no family leads at every rank; the best spec is therefore a property of the data.

\paragraph*{Setup.}
With $\bm m = (3, \ldots, 3)$ the encoder applies $M = 3\Ndim$ chunk reductions,
and a spec partitions and orders them.
Enumerating every legal spec is not affordable, since at $\Ndim = 3$ alone the $9$
reductions admit on the order of $10^4$ groupings. We therefore group specs into the
families of Table~\ref{tab:spec_families}, named by the shape of the partition
rather than by the axis letters, so that a family means the same thing at every rank.
Every family representative is crossed with width, depth and kernel
(Table~\ref{tab:spec_knobs}), and every combination is one cell, trained on the class-stratified folds of each synthetic
dataset.
The datasets are the two families at $\Ndim = 2$, $3$, $4$ and $5$, eight datasets in all.
Each cell is trained with one seed, batch size $16$, a constant learning rate and no early stopping: $4 \times 10^{-4}$ and $200$ epochs on the sine field, $5 \times 10^{-4}$ and $500$ epochs on the wavelet bank ($200$ epochs at $\Ndim = 5$, at most $30$ minutes per run).
The sine field has $N_{\mathrm{sample}} = 128$, $256$, $512$ and $1024$ samples at $\Ndim = 2$, $3$, $4$ and $5$, and the wavelet bank $60$, $180$, $420$ and $900$.
A sample is a field of $64 \times 8^{\Ndim - 1}$ elements on the sine field and $64 \times 16^{\Ndim - 1}$ on the wavelet bank, with $64$ steps along the masked time axis, and the samples are split into training, validation and test sets of about $70\%$, $10\%$ and $20\%$.
The cheapest tier ($d_{\mathrm{hid}} = 32$, depth $1$, linear kernel) additionally runs every spec the six family generators produce, with A and B restricted to moving the time axis at $\Ndim \geq 4$.
That gives $8$, $25$, $51$ and $119$ specs at $\Ndim = 2$, $3$, $4$ and $5$.
The sweep only shows how each hyperparameter changes the error; nothing in Tables~\ref{tab:bench_main} and~\ref{tab:extra_baselines} is selected from it.

\begin{table*}[!t]
\centering\small
\caption{The spec families. Examples are at $\Ndim = 4$ (axes \texttt{l}, \texttt{x}, \texttt{y}, \texttt{z}, where \texttt{l} is the masked axis). F needs $\Ndim \geq 4$.}
\label{tab:spec_families}
\begin{tabular}{@{}p{0.17\textwidth}p{0.40\textwidth}p{0.36\textwidth}@{}}
\toprule
Family & Structure & Examples \\
\midrule
A: single-axis sequential & Each axis is consumed to exhaustion before the next begins. The family member is the axis \emph{order}. & \texttt{lllxxxyyyzzz}, \texttt{xxxyyyzzzlll}, \texttt{zzzyyyxxxlll} \\
B: round-robin & One axis per layer, rotating. & \texttt{xlyzxlyzxlyz} \\
C: subset-joint & One bracket group over a proper subset $\mathcal{S}$ of the axes, with the remaining axes sequential. The group comes first (\texttt{front}), interleaved (\texttt{inter}) or last (\texttt{back}). & \texttt{[xy][xy][xy]lllzzz}, \texttt{[xy]lz[xy]lz[xy]lz}, \texttt{lllzzz[xy][xy][xy]} \\
D: fully joint & Every axis in every layer. & \texttt{[lxyz][lxyz][lxyz]} \\
E: bookend & Two fully joint layers and one sequential pass over the axes. The sequential pass comes last (\texttt{front}), between the joint layers (\texttt{mid}) or first (\texttt{back}). & \texttt{[lxyz][lxyz]lxyz}, \texttt{[lxyz]lxyz[lxyz]}, \texttt{lxyz[lxyz][lxyz]} \\
F: two-group joint & The axes split into two disjoint bracket groups of at least two axes each: first-then-second, second-then-first, or alternating. & \texttt{[lx][lx][lx][yz][yz][yz]}, \texttt{[lx][yz][lx][yz][lx][yz]} \\
\bottomrule
\end{tabular}
\end{table*}

\begin{table*}[!t]
\centering\small
\caption{The four hyperparameters of the \KUNv{} sweep of \apxsec{app:spec_search}.}
\label{tab:spec_knobs}
\begin{tabular}{@{}p{0.12\textwidth}p{0.32\textwidth}p{0.26\textwidth}p{0.2\textwidth}@{}}
\toprule
 Hyper-\newline parameter & What it controls & Values swept & Effect on the model \\
\midrule
spec & Order and grouping of the $3\Ndim$ chunk reductions of the encoder: which axes are mixed together in one layer, and in which order the axes are consumed (\apxsec{app:spec}). & families A--F (\apxsec{app:spec_families}); one representative per family, three for F: 4 at $\Ndim = 2$, 5 at $\Ndim = 3$, 8 at $\Ndim = 4$, 8 at $\Ndim = 5$ & which cross-axis interactions one layer can express \\
width $d_{\mathrm{hid}}$ & Channel width of the field and of every kernel (hidden $=$ latent $=$ kernel width). & $32$, $64$, $128$ & parameters grow $\approx$ quadratically with width \\
depth & Number of stacked \KUNv{} blocks (encoder--decoder pairs), chained without a residual connection in this sweep (the three-block \KUNv{} candidates of Table~\ref{tab:kun_pick} add one around each block). & $1$, $2$, $3$ & parameters grow linearly; more passes over the axes \\
kernel & Map applied inside each chunk reduction: a single linear layer (the whole model is then affine) or a two-layer MLP with ReLU. & linear, MLP & linear keeps \KUNv{} affine; MLP adds a nonlinearity per reduction \\
\bottomrule
\end{tabular}
\end{table*}

\begin{figure*}[!t]
\centering
\includegraphics[width=\textwidth]{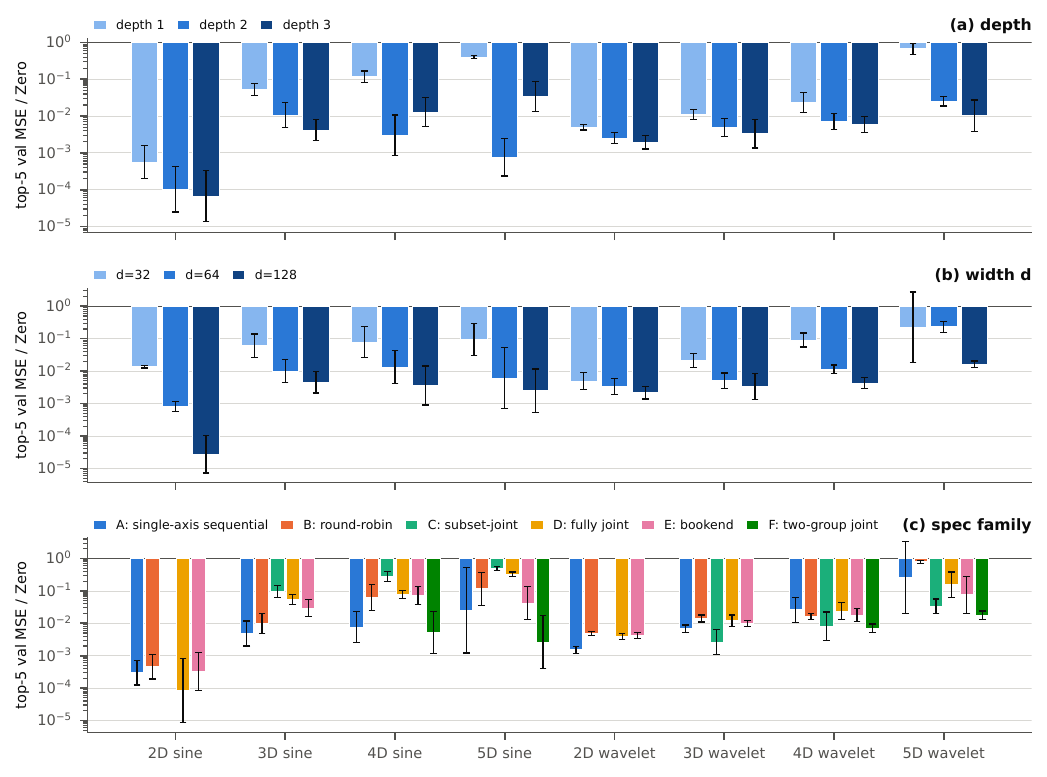}
\caption{Effect of each hyperparameter of \KUNv{} on the validation masked MSE, relative to the Zero predictor of the same dataset.
Panels: depth, width and spec family. Horizontal axis: the dataset.
Bar: geometric mean over the five best cells at that level.
Whisker: $\pm$ one standard deviation of $\log_{10}$ MSE.
Line at $1$: Zero.
Missing bar: the family does not exist at that rank.
Logarithmic axis, lower is better.}
\label{fig:spec_capacity}
\end{figure*}

\paragraph*{Results.}
Figure~\ref{fig:spec_capacity} shows how much each hyperparameter changes the error. It pins one hyperparameter at a time and reports the mean and spread of the five best cells that remain, so a bar is what \KUNv{} reaches reliably with that hyperparameter fixed and the others free, not its single luckiest cell. Each bar is the validation masked MSE relative to that of the Zero predictor of the same dataset, and both kernels are among the free hyperparameters.
Width and spec family move the error the most; depth helps but not monotonically.
Two points show the result.
From $d_{\mathrm{hid}} = 32$ to $128$ the width lowers the error by $14\times$ to $387\times$ on the sine field and by $2.4\times$ to $22\times$ on the wavelet bank, and the spec family moves it by $3\times$ to $309\times$ between the best and the worst family of a dataset.
No family leads at every rank: on the sine field D leads at $\Ndim = 2$ and B at $\Ndim = 3$, on the wavelet bank A and C lead at the same ranks, and F leads on both at $\Ndim = 4$ and $5$.
The best spec is therefore a property of the data rather than of the architecture.

\paragraph*{Cost of the spec.}
Theorem~\ref{thm:complexity} bounds the cost of every legal spec by the same $O(E)$, and the spec only changes the constant.
A run of the linear \KUNv{} of Table~\ref{tab:bench_main} with three residual blocks at $d_{\mathrm{hid}} = 128$ and $198$ specs on the sine field at $\Ndim = 2$ to $5$ shows this: while $E$ grows $512\times$, the median activation memory over the specs grows with a slope of $1.04$ on logarithmic axes, and at a fixed rank the most expensive spec needs $4.7\times$ the activation memory of the cheapest at $\Ndim = 2$ and $35\times$ at $\Ndim = 5$.
The cheapest spec is the fully joint one (fj), which reduces all axes together in every layer, for example $\texttt{[xyzl]}^3$ at $\Ndim = 4$.
The most expensive is the one that reduces one spatial axis at a time and the time axis last (sq), for example $\texttt{x}^3\texttt{y}^3\texttt{z}^3\texttt{l}^3$.

\end{document}